\IfFileExists{venue_preamble.tex}{\def\VenueMode{1}
  \input{venue_preamble}
}{\documentclass[11pt]{article}
  \usepackage[margin=1in]{geometry}
}

\usepackage[T1]{fontenc}
\usepackage{microtype}
\usepackage{amsmath}
\usepackage{amssymb}
\usepackage{amsthm}
\usepackage{aliascnt}
\usepackage{mathtools}
\usepackage{graphicx}
\usepackage{booktabs}
\usepackage{needspace}
\usepackage{xcolor}
\usepackage{tikz}
\definecolor{linkblue}{HTML}{004488}
\definecolor{tolblue}{HTML}{4477AA}
\definecolor{tolred}{HTML}{EE6677}
\definecolor{tolgreen}{HTML}{228833}
\definecolor{tolyellow}{HTML}{CCBB44}
\definecolor{tolcyan}{HTML}{66CCEE}
\definecolor{tolpurple}{HTML}{AA3377}
\definecolor{tolgrey}{HTML}{BBBBBB}
\colorlet{tolbluetint}{tolblue!18}
\colorlet{tolredtint}{tolred!18}
\usepackage{hyperref}
\usepackage[nameinlink,capitalize,noabbrev]{cleveref}

\ifdefined\VenueMode
\else
  \hypersetup{
    colorlinks=true,
    citecolor=linkblue,
    linkcolor=linkblue,
    urlcolor=linkblue
  }
\fi

\graphicspath{{figures/}}
\allowdisplaybreaks

\newcommand{\R}{\mathbb{R}}
\newcommand{\E}{\mathbb{E}}
\renewcommand{\P}{\mathbb{P}}
\newcommand{\F}{\mathbb{F}}
\newcommand{\ind}{\mathbf{1}}
\newcommand{\eps}{\varepsilon}

\DeclareMathOperator{\dist}{dist}
\DeclareMathOperator{\Var}{Var}
\DeclareMathOperator{\TV}{TV}
\DeclareMathOperator{\KL}{KL}
\DeclareMathOperator{\Exc}{Exc}
\DeclareMathOperator{\Sat}{Sat}

\theoremstyle{plain}
\newtheorem{theorem}{Theorem}[section]
\newaliascnt{lemma}{theorem}
\newtheorem{lemma}[lemma]{Lemma}
\aliascntresetthe{lemma}
\newaliascnt{proposition}{theorem}
\newtheorem{proposition}[proposition]{Proposition}
\aliascntresetthe{proposition}
\newaliascnt{openquestion}{theorem}
\newtheorem{openquestion}[openquestion]{Open Question}
\aliascntresetthe{openquestion}
\crefname{openquestion}{Open Question}{Open Questions}

\newcommand{\PaperTitle}{Optimal Rates for Learning $k$-Means}
\newcommand{\AuthorCao}{Yang Cao}
\newcommand{\AuthorQi}{Haoran Qi}
\newcommand{\AuthorWang}{Hanzhi Wang}
\newcommand{\PaperAuthors}{\AuthorCao\thanks{Pennsylvania State University. \texttt{yangcao@psu.edu}.} \and \AuthorQi\thanks{Jilin University.} \and \AuthorWang\thanks{Tsinghua University.}}
\newcommand{\PaperPdfAuthors}{\AuthorCao, \AuthorQi, \AuthorWang}
\newcommand{\PaperPdfTitle}{Optimal Rates for Learning k-Means}
\newcommand{\PaperDate}{}

\newif\ifPaperPrintReferences
\PaperPrintReferencestrue

\title{\PaperTitle}
\author{\PaperAuthors}
\date{\PaperDate}
\hypersetup{pdftitle={\PaperPdfTitle},pdfauthor={\PaperPdfAuthors}}

\providecommand{\PaperMakeTitle}{\maketitle}
\providecommand{\PaperPrintBibliography}{\ifPaperPrintReferences
    \bibliographystyle{alpha}
    \bibliography{references}
  \fi}
\providecommand{\PaperEndMatter}{}

\begin{document}

\PaperMakeTitle

\begin{abstract}
We determine the minimax expected excess risk of $k$-means clustering from $n$ independent
samples of an unknown distribution on the unit ball of $\R^d$. For all
$k\ge3$, $d\ge1$ and $n\ge1$ it is, up to absolute constants,
\[
 k^{-2/d}\min\Big\{1,\sqrt{\frac{k\min(d,1+\log k)}{n}}\Big\}.
\]
For fixed $d$ and small fixed $\eps>0$, we also show that
estimating the optimal cost up to $\eps k^{-2/d}$ takes $\Theta(k/\log k)$ samples, whereas
finding centers of this accuracy takes $\Theta(k)$.

\end{abstract}
\clearpage

\section{Introduction}\label{sec:intro}

How many samples does it take to find $k$ good cluster centers? Increasing
$k$ has two opposite effects. A learner must locate more points from the same
sample, but it can also cover the space more finely. The balance depends on
the dimension. On the line a few extra centers represent a short interval very
accurately, while in high dimension even doubling the number of centers may
have little effect on the covering radius. We determine the outcome of this
tradeoff in every dimension, including dimensions that grow with $k$ and with
the sample size.

Let $P$ be a probability law on the unit ball $B$ of $\R^d$, and let $c\subset B$
be a nonempty set of at most $k$ points, called centers. The $k$-means cost of
$c$, the optimal cost and the excess risk of $c$ are
\[
 P f_c=\E_{X\sim P}\,f_c(X),\quad f_c(x)=\dist(x,c)^2,\qquad
 V_k(P)=\min_{|c|\le k}P f_c,\qquad
 \Exc_P(c)=P f_c-V_k(P).
\]
We are given $n$ independent samples from an unknown $P$ and want to find
centers that are good for $P$ itself. The smallest excess risk that can be
guaranteed is the minimax risk
\[
 R(k,d,n)=\inf_{\widehat c}\;\sup_{P}\;\E\,\Exc_P(\widehat c),
\]
where $\widehat c$ ranges over all measurable rules based on the sample, with unlimited
computation and private randomness, and $P$ over all laws on $B$.

In information theory this is the problem of designing a vector quantizer from
training data. Bartlett, Linder, and Lugosi~\cite{bll98} studied $R(k,d,n)$ in
1998. In the normalization of the unit ball, their bounds are
\begin{equation}\label{eq:bll}
 c\,\sqrt{\frac{k^{1-4/d}}{n}}\;\le\;R(k,d,n)\;\le\;
 C\sqrt d\;\min\Big\{\sqrt{\frac{k^{1-2/d}\log n}{n}},\ \sqrt{\frac{k\log(kd)}{n}}\Big\},
\end{equation}
where the lower bound holds for $k\ge3$ and $n\ge Ck$, and the first upper
bound holds under further conditions on $n$. The bound $C\sqrt{kd/n}$ also
holds~\cite[(3)]{bdl08}. For fixed $k$ and $d$ this identifies the dependence
on $n$, but the powers of $k$ in the two sides of~\eqref{eq:bll} differ in every dimension.

Bartlett, Linder, and Lugosi~\cite[pp.~1804, 1810]{bll98} asked how the
rate depends jointly on $k$ and $d$. They suggested that increasing $k$
might help in dimensions up to four and hurt in large dimensions, and they
conjectured that the rate has the form
\begin{equation}\label{eq:conj}
 d^{a}\,\sqrt{\frac{k^{1-b/d}}n}\qquad\text{with some }a\in[0,\tfrac12],\ b\in[2,4]
\end{equation}
up to a constant factor~\cite[p.~1810]{bll98}. Here we have converted their exponents from the ball of radius $\sqrt d$ to the unit ball.

When the dimension is large, the factor $k^{-b/d}$ disappears and the question
is whether a logarithm of $k$ remains. Cohen-Addad, Lattanzi, and Schwiegelshohn~\cite[Theorem~6.2]{cls25} showed
in every dimension that one can output centers whose excess risk is, with probability at least $1-\delta$, at most
\begin{equation}\label{eq:cls}
 C\bigg(\sqrt{\frac{k\log k}n}+\sqrt{\frac{\log(1/\delta)}n}\bigg).
\end{equation}
This is the rate $\sqrt{k\log k/n}$, and they asked whether it can be improved to $\sqrt{k/n}$.

\subsection{Results}

We determine $R(k,d,n)$ up to constant factors for all $k\ge3$. Here and below $\log$
is the natural logarithm, and $a\asymp b$ means that $a/b$ lies between two
positive absolute constants.

\begin{theorem}[Finding centers]\label{thm:main}
For all $k\ge3$, $d\ge1$ and $n\ge1$,
\[
 R(k,d,n)\;\asymp\;k^{-2/d}\,\min\Big\{1,\ \sqrt{\frac{k\,\min(d,\,1+\log k)}{n}}\Big\}.
\]
\end{theorem}

The two factors have different origins. A cover of the ball by $k$ balls
of radius $3k^{-1/d}$ guarantees cost at most $9k^{-2/d}$ without seeing
a single sample. The minimum says how much data it takes to improve
on that scale. The threshold for $n$ grows like the number $kd$ of center
coordinates until $d$ reaches $\log k$, and from then on it stays of order $k\log k$.

\begin{table}[t]
\centering
\renewcommand{\arraystretch}{1.5}
\setlength{\tabcolsep}{14pt}
\begin{tabular}{llcc}
\toprule
 & & $d\le\log k$ & $d\ge\log k$\\
\midrule
Upper bounds & \cite[(3)]{bdl08} & $\sqrt d$ & $\sqrt d$\\
 & \cite{cls25} & $\sqrt{\log k}$ & $\sqrt{\log k}$\\
\midrule
{\bf Optimal rate} & \cref{thm:main} & $k^{-2/d}\sqrt d$ & $\sqrt{\log k}$\\
\midrule
Lower bound & \cite{bll98} & $k^{-2/d}$ & $1$\\
\bottomrule
\end{tabular}
\caption{Bounds for $R(k,d,n)$ divided by $\sqrt{k/n}$, up to absolute constant factors, for $k\ge3$ and all $n$ larger than a number that
depends on $k$ and $d$. For such $n$ the upper bounds in~\eqref{eq:bll} are not better than the one of~\cite{bdl08}.}
\label{tab:rates}
\end{table}

\Cref{tab:rates} compares the optimal rate with the earlier bounds. For bounded $d$ the lower bound already follows from the construction
of~\cite{bll98}, and the new part is the upper bound, which gains the full
factor $k^{-2/d}$. For $d\ge\log k$ the upper bound is due to~\cite{cls25},
and the new part is the lower bound, which shows that no learning rule avoids
the logarithm. If $d\to\infty$ and $d=o(\log k)$, both bounds are new.

\Cref{thm:main} answers both questions above.
\begin{itemize}
\item {\bf The dependence on $k$ and $d$.} Suppose $n\ge kd$ and $d\le\log k$. Then
\[
 R(k,d,n)\asymp\sqrt{\frac{d\,k^{1-4/d}}{n}} .
\]
This confirms~\eqref{eq:conj} in this range, with the exponents $a=\frac12$ and $b=4$.
The power of $k$ in this rate is $1/2-2/d$. It is negative for $d\le3$,
zero for $d=4$ and positive for $d\ge5$. The comparison is up to
constants and leaves open exact monotonicity in $k$.
\item {\bf High dimension.} For $d\ge\log k$ the theorem reads
\[
 R(k,d,n)\asymp\min\Big\{1,\sqrt{\frac{k\log k}{n}}\Big\},
\]
so the upper bound of~\cite{cls25} cannot be improved. The lower bound holds
as soon as $d\ge\log k$, and it applies to every estimator, not only to those that minimize the empirical cost.
\end{itemize}

The excess risk measures a set of centers
against $V_k(P)$, a number that the learner never observes. It is conceivable
that this number can be estimated long before one can find centers that attain it.
In high dimension this is not the case, and the two tasks have the same minimax
rate. In fixed dimension, at constant accuracy relative to the covering scale
$k^{-2/d}$, their sample complexities differ by a logarithmic factor.

\Needspace{10\baselineskip}
\begin{theorem}[Estimating the optimal cost]\label{thm:value}
There are absolute constants $c,C>0$ such that the following hold for estimators
$\widehat V$ computed from $n$ samples.
\begin{itemize}
\item {\bf Part 1.} For all $k\ge3$, $d\ge C\log k$ and $n\ge1$,
\[
 \inf_{\widehat V}\sup_P\E|\widehat V-V_k(P)|\asymp\min\Big\{1,\sqrt{\frac{k\log k}{n}}\Big\}.
\]
\item {\bf Part 2.} For every $d\ge1$ and $\eps\in(0,1)$ there are $C(\eps,d)$ and
$k(\eps,d)$ such that for $k\ge k(\eps,d)$ and $n\ge C(\eps,d)\,k/\log k$,
\[
 \inf_{\widehat V}\sup_P\E|\widehat V-V_k(P)|\le\eps\,k^{-2/d}.
\]
\item {\bf Part 3.} For every $d\ge1$, all $k\ge C$ and $n\le c\,k/\log k$,
\[
 \inf_{\widehat V}\sup_P\E|\widehat V-V_k(P)|\ge c\,k^{-2/d}.
\]
\end{itemize}
\end{theorem}

The upper bound in Part~1 is attained by $V_k(P_n)$, where $P_n$ is the empirical law of the sample. Its error is at most
the largest difference between the empirical and the true cost of any set of centers. So we need a bound for all sets of centers at once,
while~\eqref{eq:cls} concerns the one set that is output. We prove in \cref{prop:uniform} that
\[
 \E\sup_{|c|\le k}|(P_n-P)f_c|\le C\sqrt{\frac{k\log k}n}
\]
for all $k\ge2$ in every dimension. The rate is the one in~\eqref{eq:cls}. The proof in \cref{sec:highdim} does not use the result of~\cite{cls25}. It is based on
an estimate for maxima of linear functions, \cref{thm:maxima}. The uniform bound also gives the upper bound of \cref{thm:main} for $d\ge\log k$,
because the excess risk of a minimizer of the empirical cost is at most twice the supremum.

For fixed $d$, \cref{thm:main} says that centers with excess risk
$\eps k^{-2/d}$ require at least $c_dk/\eps^2$ samples once $\eps$ is below a
constant $\eps_d$. So there is a range in which $o(k)$ samples determine the
optimal cost up to $\eps k^{-2/d}$, while no method can output centers whose cost is within
$\eps k^{-2/d}$ of the optimum. \Cref{prop:quant} gives an explicit rate and shows that
the optimal cost remains easier to learn than the centers up to $n=k(\log k)^{c_d}$
for some $c_d>0$.

For larger samples this advantage is small. Let
\[
 R_{\rm val}(k,d,n)=\inf_{\widehat V}\;\sup_P\;\E|\widehat V-V_k(P)|
\]
be the minimax error in \cref{thm:value}, for the same class of rules and laws as in $R(k,d,n)$.

\Needspace{10\baselineskip}
\begin{theorem}[Cost versus centers]\label{thm:large}
There are absolute constants $c,C>0$ with the following properties.
\begin{itemize}
\item {\bf Part 1.} For all $k\ge3$, $d\ge1$ and $n\ge1$,
\[
 R_{\rm val}(k,d,n)\le C\,R(k,d,n).
\]
\item {\bf Part 2.} For all $k\ge3$, $d\ge1$ and $n\ge Ck\log k$,
\[
 R_{\rm val}(k,d,n)\ge c\,k^{-2/d}\sqrt{\frac k{n\log k}} .
\]
\item {\bf Part 3.} For $d=1$, $k\ge C$ and $n\ge Ck\log k$,
\[
 R_{\rm val}(k,1,n)\ge c\,k^{-2}\sqrt{\frac k{n\log(2+k^3/n)}} .
\]
In particular $R_{\rm val}(k,1,n)\asymp R(k,1,n)\asymp k^{-3/2}n^{-1/2}$ if $n\ge k^3$.
\end{itemize}
\end{theorem}

Let $d$ be fixed. By \cref{thm:main} and Parts~1 and~2, for $n\ge Ck\log k$ the two risks differ by at most a factor
$C_d\sqrt{\log k}$. This is the factor known from the estimation of the $\ell_1$ norm of a Gaussian mean~\cite[Theorem~1]{cailow11}, and our
instance leads to a similar sum of functions with a kink. On the line the two problems are equally hard, up to constants, once $n\ge k^3$. The reason is a rare
part of the law at constant distance from all centers. Its mass is of order $k^{-3}$, too small to deserve a center of its own, and the uncertainty about this mass alone gives an error of order $\sqrt{k^{-3}/n}$.
We do not know the exact order for $n\ge Ck\log k$ in fixed dimension $d\ge2$, or on the line for $n$ much smaller than $k^3$, see \cref{q:value}.

\subsection{Related work}

\paragraph{Rates for learning $k$-means.}
Linder, Lugosi, and Zeger~\cite{llz94} proved the rate $n^{-1/2}$ up to
logarithmic factors, and \cite{bll98} the lower bound in~\eqref{eq:bll}.
Antos~\cite{antos05} improved the constant and simplified the family of laws in
that lower bound. The dimension-dependent bound with $\log n$ in~\cite{bll98}
uses that the optimal cost is $O(k^{-2/d})$ and gains the factor $k^{-1/d}$ in
the risk. We gain $k^{-2/d}$.

Dimension-free upper bounds are due to Biau, Devroye, and
Lugosi~\cite{bdl08}, with a factor $k$ in place of $\sqrt k$. The rate
$\sqrt{k/n}$ up to logarithms of $n$ follows from Fefferman, Mitter, and
Narayanan~\cite{fmn16}. Klochkov, Kroshnin, and Zhivotovskiy~\cite{kkz21} prove
it with a factor $(\log n)^2$ for distributions with two moments, where the
bound also depends on the mass of the lightest cluster. Appert and
Catoni~\cite{ac21} prove it with the factor $\log(n/k)\sqrt{\log k}$ for $n\ge2k$, and only
$\sqrt{\log k}$ remains in~\cite{cls25}. Bucarelli, Larsen, Schwiegelshohn, and
Toftrup~\cite{blst23} study clustering with $k$ subspaces of dimension $j$ in place of $k$ points and prove
a lower bound of order $\sqrt{kj/n}$ for this problem in high dimension.

For a fixed law, or under conditions that separate the clusters, the excess
risk can decay faster than $n^{-1/2}$~\cite{agg05,levrard15}. We consider the
worst case for given $n$.

\paragraph{Uniform deviations and excess risk.}
Chen~\cite[Theorem~1.1]{chen26} shows that for sufficiently small
$\gamma>0$ the fat-shattering dimension of maxima of $k$ linear
functionals of norm at most one on the unit ball, maximized over the
ambient dimension, is of order $k\log k/\gamma^2$ for large $k$.
In particular, for $n\ge Ck\log k$ there are samples of unit vectors
on which the Rademacher complexity of the $k$-means losses with unit
centers is at least $c\sqrt{k\log k/n}$~\cite[Corollary~H.1]{chen26}.
The constructions in~\cite{chen26} use systems of blocks, obtained from polynomials and from function fields. Two blocks share
at most one point, and each block is separated from all other points by a constant margin. The edges in \cref{prop:code} form a similar system.

A lower bound on the Rademacher complexity does not by itself give a lower bound on the excess risk, since a large
deviation on a sample can come from centers that no learner would choose.
Our lower bound has to control every near-minimizer of the population cost.
For this we assign prices to the centers and to the data points in \cref{sec:prices}.

\paragraph{Estimating a value from few samples.}
Many symmetric functionals of a distribution on $k$ atoms can be estimated from
$O(k/\log k)$ samples, a theory that starts with the work of Valiant and
Valiant~\cite{vv17}. See also Wu and Yang~\cite{wuyang19}, Han, Jiao, and
Weissman~\cite{hjw18} and Charikar, Shiragur, and Sidford~\cite{css19}. In \cref{sec:value}
we reduce $V_k(P)$ in a fixed dimension to such a functional and then use
the polynomial approximation that is standard in this area. The lower bound of
Part~3 of \cref{thm:value} is derived from the support-size bound of~\cite{wuyang19}, and for \cref{thm:large} we match moments directly, as in~\cite{cailow11,wuyang19}. Goldreich and
Ron~\cite{goldreichron} use the same embedding of a support-size instance into
separated points for testing in the earth mover distance. Kong and
Valiant~\cite{kongvaliant} show that the error of the best linear predictor can
be estimated from fewer samples than are needed to find a predictor.

\section{Technical overview}\label{sec:overview}

We write $\rho=k^{-1/d}$ throughout. The unit ball has a cover by $k$ balls of
radius $3\rho$, so $V_k(P)\le9\rho^2$ for every $P$.

\subsection{Finding centers in low dimension}\label{sec:ov-upper}

Let $d\le\log k$ and $n\ge kd$. The target is $\rho^2\sqrt{kd/n}$. The usual route bounds
the uniform deviation $\sup_c|(P_n-P)f_c|$ of the empirical law $P_n$. Suppose for a
moment that $f_c\le C\rho^2$ held for all $c$ and all points of the ball. A net of
the ball of width $\eta\rho$ has $k(C/\eta)^d$ points. Moving the centers to the net
changes $f_c$ by $O(\eta\rho^2)$, and a set of centers is an unordered subset of the ball.
Up to this precision the number of functions $f_c$ is therefore at most
\[
 \binom{k(C/\eta)^d}{\le k}\le\big(e(C/\eta)^d\big)^k=\exp\big(O(kd\log(C/\eta))\big).
\]
Ordered $k$-tuples would cost an additional $k\log k$ in the exponent. Chaining gives
\[
 \E\sup_c|(P_n-P)f_c|\le C\rho^2\int_0^1\sqrt{\frac{kd\log(C/\eta)}{n}}\,d\eta
 \le C\rho^2\sqrt{\frac{kd}{n}} ,
\]
which is the claimed rate. The difficulty is that $f_c$ can be of constant order at
points that are far from all centers. For arbitrary $c$ such points need not even be
rare. It suffices, however, to control the centers that are computed from the sample.

\paragraph{Good sets have few far points.}
Let $c$ be optimal for a law $Q$, which may be $P$ or $P_n$. For a number $t$ larger than a constant let
\[
 E=\{x\in B:\dist(x,c)\ge t\rho\},\qquad m=k\Big(\frac6t\Big)^d .
\]
The set $E$ can be covered by at most $m$ balls of radius $t\rho/2$. Suppose that we free $m$
centers and place them at the centers of these balls. On $E$ the cost drops from at
least $t^2\rho^2$ to at most $t^2\rho^2/4$. Freeing $m$ centers costs at most $C\frac mk\rho^2$,
since there are at least $k/8$ disjoint pairs of centers at distance $O(\rho)$, and we can
delete one center from each of the $m$ pairs where this is cheapest. As $c$ is optimal, the gain is at most the loss,
\begin{equation}\label{eq:ov-tail}
 \frac34\,t^2\rho^2\,Q(E)\le C\,\frac mk\,\rho^2\quad\Longrightarrow\quad
 Q\{\dist(x,c)\ge t\rho\}\le\frac C{t^2}\Big(\frac6t\Big)^d .
\end{equation}
With $Q=P_n$ this applies to the centers $\widehat c$ that we compute.
We cut $f_c$ at the levels $u\rho$ with $u=T,2T,4T,\ldots$ and chain each level
separately. At the level $u$ only the positions of the centers up to a precision of
order $u\rho$ matter, and a net of this width has only $k(C/u)^d$ points. There are so few rough positions, which we call patterns, that
the bound~\eqref{eq:ov-tail} passes from the sample to the population,
\[
 \E\,P\{\dist(x,\widehat c)\ge u\rho\}\le\frac C{u^2}\Big(\frac Cu\Big)^d .
\]
The chaining bound holds for all patterns at once, and in it each pattern pays for the probability of its own far points. The last display says that the pattern of
$\widehat c$ pays little on average. For $d\ge2$ the levels then sum up to the
order of the first one.

\paragraph{The empirical minimizer has to be modified.}
Let $d=1$ and $k\le n=o(k^3)$, and let $P$ have an atom of mass $1/n$ at the point $1$ and
be uniform on $[0,\frac12]$ otherwise. With probability tending to $1/e$ the
sample misses the atom. Then the empirical minimizer has all its $k$ centers in $[0,\frac12]$, because
the sample contains at least $k$ distinct points there. The missed atom alone costs at least $1/(4n)$.
The uniform law on $[0,\frac12]$ has the optimal cost $1/(48j^2)$ with $j$ centers, so moving one center to the
atom would have cost at most
\[
 \frac1{48(k-1)^2}-\frac1{48k^2}=O(k^{-3})=o\Big(\frac1n\Big).
\]
The expected excess is thus at least of order $1/n$, and this exceeds the target
\[
 \rho^2\sqrt{\frac kn}=\frac1{k^2}\sqrt{\frac kn}=\frac1n\sqrt{\frac n{k^3}}=o\Big(\frac1n\Big).
\]

The sketch above ignored the range of the functions, which enters the bound for the deviation through
Bernstein's inequality. At the level $u$ this adds a term of order $\rho^2u\,kd/n$. If the levels go up to
$u=1/\rho$, then the last term alone exceeds the target $\rho^2\sqrt{kd/n}$ unless $n\ge dk^{1+2/d}$.

Our estimator therefore minimizes the empirical cost over the sets that contain a fixed
coarse net of $O(k\sqrt{k/n})$ points. Every point of the ball is then at distance at
most $C(n/k)^{1/(2d)}\rho$ from the centers, and the levels stop at $u_0=C(n/k)^{1/(2d)}$. Up to there the additional terms sum to at most
\[
 C\rho^2\,\frac{kd}n\,u_0\le C\rho^2\sqrt{\frac{kd}n} .
\] By the exchange argument above, the
net costs at most $C\rho^2\sqrt{k/n}$, which is at most of the order of the target. We omit the net once
its prescribed covering radius exceeds one or $n\ge k^3$. We do not claim that it is necessary for $d\ge2$.

\paragraph{One dimension.}
For $d=1$ the sum over the levels still loses a logarithm. To avoid this, divide the line at the level $u$ into
intervals of length $u\rho/8$. An interval at distance at least $u\rho/2$ from an optimal set has mass
$O(1/(u^2k))$, since otherwise one would move a center there. Its error, per unit length, is
at most $Cu\rho\sqrt{\mathrm{mass}/n}$. Fix a point $x$ and let $u^*$ be the largest level at which
the interval around $x$ is so light. The smaller intervals around $x$ are contained in this one and have at most
its mass. So all levels together contribute at $x$ at most
\[
 \sum_{u\le u^*}Cu\rho\,\sqrt{\frac{1}{(u^*)^2k}\cdot\frac1n}
 =\frac{C\rho}{\sqrt{kn}}\sum_{u\le u^*}\frac u{u^*}\le\frac{2C\rho}{\sqrt{kn}},
\]
which is the target $\rho^2\sqrt{k/n}$, as $\rho=1/k$. The proof is in \cref{sec:line}.

\subsection{A lower bound with the logarithm}\label{sec:ov-lower}

A packing with one binary choice for each group of three centers gives
the familiar factor $\sqrt{k/n}$ (\cref{lem:pair-lower}). To obtain
$\sqrt{k\log k/n}$ in the same way, each center has to make
about $\log k$ choices. We will hide the information about the right choices in small changes of
the weights of the data points, which we call the \emph{tilt}. For large $n$ the tilt must be tiny,
since otherwise the sample would reveal it. Hence all choices must be exactly equally good before the tilt.

\paragraph{Many choices for one center.}
In dimension $O(\log k)$ we construct $\ell\asymp\log k$ groups of
$M\asymp k$ vectors each. Call a position in a group an \emph{address}, and
let $X_i$ be the vector at the address $i$. We also construct a family of \emph{edges}. An edge consists of one address from each group and
describes the choices of one center. The center serves the $\ell$ chosen vectors and lies at their mean $P_0$. In the first coordinates of the
construction this mean satisfies
\[
 2\langle X_i,P_0\rangle-|P_0|^2
 \begin{cases}
 =\theta & \text{if the address $i$ is on the edge},\\
 \le\theta-\gamma & \text{otherwise}
 \end{cases}
\]
for absolute constants $\theta,\gamma>0$. The left side is the saving
in squared distance compared with a center at the origin. We call it the
\emph{score} of $X_i$ at $P_0$. The final centers have additional coordinates.

Two edges share at most one address, yet every address belongs to
$k^{\Omega(1)}$ edges. We obtain this incidence pattern and the score gap
together from a function field in \cref{sec:code}.

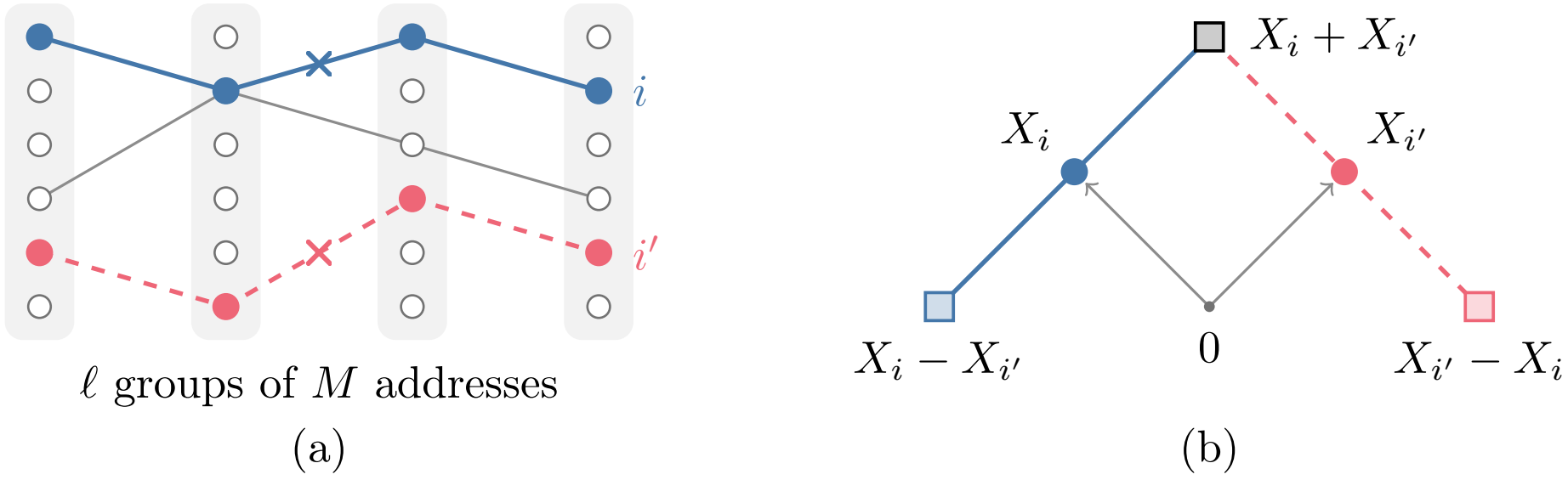
\begin{figure}[tb]
\centering
\begin{tikzpicture}[x=1cm,y=1cm,font=\small,
 addr/.style={circle,draw=black!55,fill=white,line width=.5pt,inner sep=0pt,minimum size=5pt},
 selA/.style={circle,draw=tolblue,fill=tolblue,inner sep=0pt,minimum size=5.6pt},
 selB/.style={circle,draw=tolred,fill=tolred,inner sep=0pt,minimum size=5.6pt},
 rec/.style={rectangle,draw,line width=.7pt,inner sep=0pt,minimum size=6.2pt},
 cent/.style={inner sep=0pt,minimum size=5.5pt,path picture={\draw[line width=1.1pt] (path picture bounding box.south west)--(path picture bounding box.north east) (path picture bounding box.north west)--(path picture bounding box.south east);}}]
\begin{scope}
\foreach \g in {0,1,2,3}{
 \fill[black!5,rounded corners=4pt] (1.45*\g-.27,-.26) rectangle (1.45*\g+.27,2.36);
}
\draw[black!45,line width=.6pt] (0,.84)--(1.45,1.68)--(2.9,1.26)--(4.35,.84);
\draw[tolblue,line width=1pt] (0,2.1)--(1.45,1.68)--(2.9,2.1)--(4.35,1.68);
\draw[tolred,line width=1pt,dashed] (0,.42)--(1.45,0)--(2.9,.84)--(4.35,.42);
\foreach \g in {0,1,2,3}{\foreach \j in {0,...,5}{\node[addr] at (1.45*\g,.42*\j) {};}}
\foreach \g/\j in {0/5,1/4,2/5,3/4}{\node[selA] at (1.45*\g,.42*\j) {};}
\foreach \g/\j in {0/1,1/0,2/2,3/1}{\node[selB] at (1.45*\g,.42*\j) {};}
\node[cent,draw=none,tolblue] at (2.175,1.89) {};
\node[cent,draw=none,tolred] at (2.175,.42) {};
\node[tolblue,anchor=west] at (4.42,1.68) {\,$i$};
\node[tolred,anchor=west] at (4.42,.42) {\,$i'$};
\node at (2.175,-.62) {$\ell$ groups of $M$ addresses};
\node at (2.175,-1.12) {(a)};
\end{scope}
\begin{scope}[shift={(9.1,0)}]
\coordinate (O) at (0,0);
\coordinate (A) at (-2.1,0); \coordinate (B) at (2.1,0); \coordinate (S) at (0,2.1);
\coordinate (X) at (-1.05,1.05); \coordinate (Y) at (1.05,1.05);
\draw[tolblue,line width=1pt] (A)--(S);
\draw[tolred,line width=1pt,dashed] (S)--(B);
\draw[->,black!45,line width=.6pt,shorten >=3.5pt] (O)--(X);
\draw[->,black!45,line width=.6pt,shorten >=3.5pt] (O)--(Y);
\fill[black!55] (O) circle (1.2pt) node[below=2pt,black] {$0$};
\node[rec,tolblue,fill=tolblue!25] at (A) {}; \node[rec,tolred,fill=tolred!25] at (B) {};
\node[rec,fill=black!20] at (S) {};
\node[selA] at (X) {}; \node[selB] at (Y) {};
\node[below=4pt] at (A) {$X_i-X_{i'}$};
\node[below=4pt] at (B) {$X_{i'}-X_i$};
\node[right=5pt] at (S) {$X_i+X_{i'}$};
\node[above left=1pt] at (X) {$X_i$};
\node[above right=1pt] at (Y) {$X_{i'}$};
\node at (0,-1.12) {(b)};
\end{scope}
\end{tikzpicture}
\caption{(a) An edge takes one address from each group. Its center (cross) is the mean of the chosen vectors. The blue
and the dashed red edge form a matching, which selects the filled addresses. The gray edge shares one address with the blue one. (b) The records (squares) of two conflicting addresses
$i$ and $i'$. The vectors $X_i$ and $X_{i'}$ are the midpoints of the two lines.
If both addresses are selected, two centers need the points of the shared record $X_i+X_{i'}$, but each point is assigned only once.}
\label{fig:conflict}
\end{figure}

Several centers together correspond to a \emph{matching}, a set of disjoint edges. We say that it
\emph{selects} the addresses on its edges, see \cref{fig:conflict}(a). The hidden information will prescribe
which addresses should be selected, so we need many possible selections. A random greedy matching
argument and the Sauer--Shelah lemma give a set of $\Omega(k\log k)$
addresses such that every subset of it is selected by some matching of a fixed size, up to addresses outside the set (\cref{sec:matching}).

\paragraph{The hidden constraints.}
We use $r\asymp k\log k$ constraints on signs $z_v$ of the form
\[
 z_{v_1}z_{v_2}z_{v_3}=b_e,\qquad e=(v_1,v_2,v_3),\qquad b_e\in\{\pm1\}.
\]
Each triple $e$ gets eight addresses from this set, one for each local assignment $a\in\{\pm1\}^3$.
We denote them by $(e,a)$. Selecting the address $(e,a)$ stands for the decision that $z=a$ on $e$.
For each address we form a small list of vectors called \emph{records}, and
each record gives two data points with opposite extra coordinates. One of the
records of the address $i$ is its \emph{bonus record} $X_i$. The hidden signs enter
only through the tilt of the two points of the bonus record,
\[
 \text{weight at the address }(e,a)=
 \begin{cases}(1+\beta)w&\text{if }a_1a_2a_3=b_e,\\ w&\text{otherwise.}\end{cases}
\]

\paragraph{Conflicts.}
A learner could try to collect all four bonuses for a triple, or give
the same variable different signs in different triples. We make each
such conflict expensive by giving the two addresses a shared record.
Either address can use it. If both are selected, at least one center
must give up a point that it needs. A private record for each of the two addresses preserves the means,
as shown in \cref{fig:conflict}(b). An address can have several conflicts, and for each of them it gets one shared and one private record.
The two sum to $2X_i$ every time, so the mean of all records of the address $i$ is still $X_i$.

\paragraph{Prices.}
It remains to show that good centers have to respect this design.
We add two kinds of heavy points. Every edge also contains a constant number of
\emph{anchors}, which determine the location of its center. The \emph{pins} have centers of their own,
and these serve the data points of the addresses that are not selected. The intended solutions thus have two kinds of centers,
one at the mean of each edge of a matching and one close to each pin.

The position of the pins is ours to choose. We choose it such that a data point has the score $\theta-\delta$ at its pin, with $\delta=\gamma/3$. This lies
between the score $\theta$ of a selected address and the bound $\theta-\gamma$ for an edge that does not
contain the address. A point of a bonus record therefore gains $\delta$ if its address is selected.

We assign
a price to each point and a common price $C_*$ to each center, such that before
the tilt every center $y$ serving a set $S$ satisfies
\begin{equation}\label{eq:ov-price}
 \sum_{x\in S}w(x)\big(2\langle x,y\rangle-|y|^2\big)
 \le C_*+\sum_{x\in S}\mathrm{price}(x).
\end{equation}
The intended solutions attain equality. We call the difference of the two
sides the \emph{slack} of $y$. Summing over all centers shows that the total slack is a lower bound for what a solution loses
against the intended ones. Each pair of conflicting addresses that are both selected
costs a slack of at least $w\gamma/5$, and every center that is of neither intended kind costs at least a constant.

Now consider the tilt. If we delete one address from each conflicting pair, the
remaining local assignments extend to a single assignment $z$. A deleted address
could have earned an extra bonus of $\beta w\delta$ for each of the two points of its bonus record. The slack is larger, since for $0<\beta\le\frac14$
\[
 2\beta w\delta=\frac23\,\beta w\gamma\le\frac{w\gamma}6<\frac{w\gamma}5 .
\]
So inconsistent choices do not pay. To state the result, consider the total
score of a set $c$ of $k$ centers under the tilted weights. Subtract the optimal score before the tilt and the
contribution $\beta w(\theta-\delta)$ of the tilt at each of the $8r$ tilted points, which a center at a pin would also earn.
Let $G(c)$ be the remaining gain divided by $\beta w$. Then
\begin{equation}\label{eq:ov-gain}
 G(c)\le2\delta\,\#\{e:\ z\text{ satisfies }e\}+\frac{\omega\delta}8\,r,\qquad
 \max_cG(c)\ge2\delta r-\frac{\omega\delta}8\,r,
\end{equation}
where $\omega=\frac1{32}$, the assignment $z$ depends on $c$ but not on $b$, and the second bound holds if
all constraints can be satisfied. The error terms arise because the scores in the full
construction agree with $\theta$ and $\theta-\delta$ only up to a small constant. \Cref{prop:instance} states the precise inequalities.

\paragraph{Estimating the optimum in high dimension.}
We choose the signs $b_e$ in one of two ways. Either we plant a uniformly random assignment
and let $b_e$ be its products, or the $b_e$ are independent fair signs. In the
second case, with high probability no assignment satisfies more than $(1-\omega)r$
constraints. By~\eqref{eq:ov-gain} the two optimal costs then differ, after normalization, by an amount of
order $\beta$. Yet the triples can be chosen so that under both laws every nonempty product
of at most $\zeta_0r$ distinct signs $b_e$ has mean zero, where $\zeta_0>0$ is an absolute constant. Let $h$ be the difference of the densities of the two sample laws
relative to a common reference law. In $\int h^2$ the terms of degree $j\le\zeta_0r$ cancel, and
\[
 \int h^2\le4\sum_{j>\zeta_0r}\Big(\frac{Cn\beta^2}j\Big)^j,
\]
which is exponentially small in $r$ if $n\beta^2\le cr$. With $\beta\asymp\sqrt{r/n}\asymp\sqrt{k\log k/n}$ this
proves the lower bound for the optimal cost if $d\ge C\log k$.

\paragraph{Finding centers in lower dimensions.}
Take $K$ of order $\min(k,e^{d/C})$, so that an instance with $K$ centers fits into
dimension $d$. Place $N=\lfloor k/K\rfloor$ copies, scaled by $s\asymp N^{-1/d}$, in the ball with
independent planted assignments. Suppose for simplicity that $k=NK$. A learner can move centers between the copies. If the copy $j$ receives
$k_j$ centers, then summing~\eqref{eq:ov-price} over all centers produces the terms
\[
 \sum_{j=1}^NC_*(k_j-K)=C_*\Big(\sum_{j=1}^Nk_j-k\Big)\le0 .
\]
They have the right sign, however the learner distributes the centers.

It remains to bound the recovery of the signs in a single copy. Let $A$ be the event that the
assignment decoded from the output satisfies all but $\omega r/2$ constraints of this copy, where now
$r\asymp K\log K$. If the weights of the copy are averaged over the signs, then the
decoded assignment is independent of the planted one and makes independent fair errors on $\Omega(r)$
disjoint triples. So the corresponding law $\P_0$ has $\P_0(A)\le e^{-2c r}$. Restoring
the original weights costs a likelihood ratio with a second moment of at most $\exp(Cn\beta^2/N)$, and the
Cauchy--Schwarz inequality gives
\[
 \P(A)\le\exp\Big(\frac{Cn\beta^2}{2N}\Big)\,\P_0(A)^{1/2}\le\exp\Big(\frac{Cn\beta^2}{2N}-cr\Big)
\]
(\cref{lem:onecopy}). We choose $\beta=c'\min(1,\sqrt{NK\log K/n})$ with a small constant $c'$. Then a constant
fraction of errors remains in expectation, and by the price bound these
errors cost an excess risk of order at least $s^2\beta$. For $d\le\log k$ above a fixed constant we have
$\log K\asymp d$ and $K^{2/d}\asymp1$. Hence
\[
 s^2\beta\asymp\Big(\frac Kk\Big)^{2/d}\min\Big(1,\sqrt{\frac{k\log K}n}\Big)
 \asymp k^{-2/d}\min\Big(1,\sqrt{\frac{kd}n}\Big) .
\]

\subsection{The optimal cost in fixed dimension}\label{sec:ov-value}

To find good centers we had to decide where to spend each of the $k$
centers. To estimate the optimum it is enough to know what one more center
is worth. We divide space into cubes and give each cube free centers
along its boundary. Their total number can be kept below $\eta k$, while
a point served from outside its cube can now be served almost as well
from the boundary. We discretize the interior of each cube into $m$ cells.

At a price $\lambda$ per paid center, let $W_Q(\lambda)$ be the least
cost in the cube $Q$ including the price of the centers it uses. The cubes
can now be optimized separately, and
\[
 \max_{\lambda\ge0}\Big\{\sum_Q W_Q(\lambda)-\lambda k\Big\}
\]
is a lower bound for the discretized optimum. It need not be exact. But at a maximizing price
we can switch between tied local solutions one cube at a time until we are
within $m$ of the budget. This costs at most $m$ times the price, which
is $O_d(\rho^2/k)$ per center.

For fixed accuracy and dimension, $m$ and the number of prices we need to
consider are constants. Each price leaves a sum over $O(k)$ cubes of functions of
$m$ cell masses. A cell of sufficiently large mass necessarily gets
a center, so $W_Q$ is constant in each mass $p$ beyond a threshold of order $1/k$, and masses above
$M'\asymp\log k/n$ can be recognized from the sample.

Consider $W_Q$ as a function of the mass $p$ of one cell. Its derivative is the squared distance $D^2$ from the cell to the nearest center.
Since one could buy a center in the cell at the price $\lambda$, an optimal solution has $pD^2\le\lambda$. The free centers give $D^2\le C\rho^2$ with a constant that depends on $d$ and the accuracy. Together the derivative is at most
$C\min(\rho^2,\lambda/p)$. On $[0,M']$ a polynomial of degree $L\asymp\log k$ approximates such a function up to
$\frac CL\sqrt{\rho^2\lambda M'}$, and its monomials have unbiased estimators of small variance. With $\lambda\asymp\rho^2/k$ the
total bias is at most of order
\[
 k\cdot\frac1{\log k}\sqrt{\rho^2\cdot\frac{\rho^2}k\cdot\frac{\log k}n}=\rho^2\sqrt{\frac k{n\log k}} ,
\]
which is small compared with $\rho^2$ as soon as $n$ is large compared with $k/\log k$. The details are in \cref{sec:value}.

\paragraph{Larger samples.}
For $n\ge Ck\log k$ little can be gained by estimating only the cost, and three atoms on a line show why. Let them have distance $s$ and the masses $a$, $b$ and $b$, where $a$ is close to $b$. With two
centers one of the outer atoms has to be merged with the middle one, and the cost is
\[
 s^2\min\big(h(a),h(b)\big),\qquad h(x)=\frac{xb}{x+b} .
\]
We place $J$ such gadgets far from each other and give them $2J$ centers. A third center saves at most $s^2h(b)$ in one gadget, and with only one
center a gadget pays at least $s^2h(b)$ more than with two. So two centers for each gadget are optimal,
and the optimal cost is exactly
\begin{equation}\label{eq:ov-kinks}
 s^2\sum_{i=1}^J\min\big(h(a_i),h(b)\big)
\end{equation}
(\cref{lem:exact}). Every summand has a kink at $a_i=b$. We draw the masses $a_i$ from one of two laws on an interval of width $w\asymp\sqrt{b\log J/n}$ around $b$ that have the same first $O(\log J)$ moments.
The sample does not tell the two laws apart. But the means of a function with a kink can differ by $w/\log J$, since polynomials of degree $O(\log J)$ approximate it only up to this
error. The optimal cost remains uncertain by
\[
 s^2J\cdot\frac w{\log J}\asymp s^2J\sqrt{\frac b{n\log J}} .
\]
With $J\asymp k$, $b\asymp\frac1k$ and $s\asymp\rho$ this is $\rho^2\sqrt{k/(n\log k)}$.

On the line we can also use few gadgets of length $s\asymp1/J$. The other centers serve a fine grid, where every missing center costs an amount of order $k^{-3}$. A gadget does not attract a third center if $s^2b$ is at most of this order, and then the uncertainty is
\[
 sJ\sqrt{\frac{s^2b}{n\log J}}\asymp\frac1{\sqrt{k^3n\log J}} .
\]
It depends on $J$ only through the logarithm. The method requires $nb\ge2\log J$, which means that $J^2$ is at least of order $\frac{k^3}n\log J$. For $n\ge k^3$ a constant number of gadgets is enough,
and the logarithm disappears. The details are in \cref{sec:large}.

\paragraph{Organization.}
\Cref{sec:upper} proves the upper bound of \cref{thm:main} for $2\le d\le\log k$ and
\cref{sec:line} for $d=1$. \Cref{sec:highdim} bounds the uniform deviation over all sets of centers, which gives the upper bound of
\cref{thm:main} for $d\ge\log k$, with the rate of~\cite{cls25}, and the upper bound in Part~1 of \cref{thm:value}. \Cref{sec:lower} states the
properties of the hard instance and derives the lower bounds from them.
\Cref{sec:instance} constructs the instance. \Cref{sec:value} treats the optimal cost in
fixed dimension, \cref{sec:large} compares it with the risk of finding centers for larger samples, and \cref{sec:open} lists open questions. In all proofs $c,C>0$
are absolute constants whose value may change from line to line.

\section{Finding centers in dimensions \texorpdfstring{$2\le d\le\log k$}{2 <= d <= log k}}\label{sec:upper}

This section proves the upper bound of \cref{thm:main} for $2\le d\le\log k$. We first dispose of high
dimension and of small samples. For all $k\ge2$, $d\ge1$ and $n\ge1$
\begin{equation}\label{eq:highd}
 R(k,d,n)\le C\sqrt{\frac{k\log k}{n}} .
\end{equation}
This is the rate of~\cite[Theorem~6.2]{cls25}. It follows from \cref{prop:uniform}, which we prove in \cref{sec:highdim} without using that theorem. The single center $0$ also gives
$R(k,d,n)\le1$. Together these prove the upper bound of
\cref{thm:main} if $d\ge\log k$, since then $k^{-2/d}\ge e^{-2}$, and also if $k<16$. In the rest of
\cref{sec:upper,sec:line} we assume that
\[
 k\ge16,\qquad 1\le d\le\log k,\qquad \rho=k^{-1/d}\le e^{-1}.
\]
For every $\eps\in(0,1]$ the ball $B$ has a cover by at most $(3/\eps)^d$ balls of
radius $\eps$ with centers in $B$, and for $\eps\ge1$ a single ball suffices. The centers of such a cover form an $\eps$-net.
With $\eps=\min(3\rho,1)$ we obtain at most $k$ centers of cost at most $9\rho^2$, without any data. This
proves the upper bound for $n<kd$. From now on let $n\ge kd$. We have to show
\begin{equation}\label{eq:target}
 R(k,d,n)\le C\rho^2\sqrt{\frac{kd}{n}} .
\end{equation}

\subsection{The estimator}\label{sec:estimator}

The estimator minimizes the empirical cost over the sets that contain a coarse net $A$. The net guarantees that no point
of the ball is too far from the centers, and it is so small that its centers can be spared.
If $n<k^3$, put $u_0=3\max(16,\sqrt{n/k})^{1/d}$. If moreover $u_0\rho\le1$, let $A$ be
a $u_0\rho$-net of $B$ with
\begin{equation}\label{eq:sizeA}
 |A|\le\Big(\frac3{u_0\rho}\Big)^d=k\min\Big(\frac1{16},\sqrt{\frac kn}\Big).
\end{equation}
In the remaining cases, $n\ge k^3$ or $u_0\rho>1$, let $A=\emptyset$ and redefine $u_0=2/\rho$. Let
\[
 \mathcal C=\{c\subset B:\ A\subset c,\ 1\le|c|\le k\}.
\]
The estimator $\widehat c$ minimizes the empirical cost $P_nf_c$ over $c\in\mathcal C$, where $P_n$
is the empirical law. A minimizer exists by compactness. One can pad with repeated centers and
take the lexicographically first minimizing tuple to fix a measurable rule. In all cases
\begin{equation}\label{eq:u0}
 \dist(x,c)\le u_0\rho\quad(x\in B,\ c\in\mathcal C),\qquad\qquad
 u_0\le C\Big(\frac nk\Big)^{1/(2d)} .
\end{equation}
The second bound is the definition of $u_0$ if $A\ne\emptyset$. If $n\ge k^3$, it
follows from $(n/k)^{1/(2d)}\ge k^{1/d}=1/\rho$. If $n<k^3$ and the original $u_0$ satisfies $u_0\rho>1$, then
$1/\rho$ is smaller than the original $u_0$. Since $n\ge k$ and $d\ge1$, \eqref{eq:u0} also gives $u_0^2\le Cn/k$.

\subsection{Exchange lemmas}

We now compare the cost of a set of centers with the cost after some centers have been moved. In this subsection $Q$ is any law on $B$. It will be $P$ or $P_n$.

\begin{lemma}[Deletion]\label{lem:delete}
Let $A'\subset B$ with $|A'|\le k/16$, and let $c\supset A'$ be a finite set of at least $3k/4$ points of $B$ with $Qf_c\le C_1\rho^2$. For every integer $1\le m\le k/8$ one can delete $m$ points of
$c\setminus A'$ such that the cost increases by at most $C'\frac mk\rho^2$, where $C'$ depends only on $C_1$.
\end{lemma}

\begin{proof}
A cover of $B$ with radius $\min(1,3\cdot4^{1/d}\rho)$ gives a partition of $B$ into at most $k/4$ cells of diameter at most
$24\rho$. Inside each cell
pair up the points of $c\setminus A'$ as far as possible. At most one
point per cell remains, so the number of disjoint pairs $(a,b)$ with $|a-b|\le24\rho$ is at least
\[
 \frac12\Big(|c\setminus A'|-\frac k4\Big)\ge\frac12\Big(\frac{11}{16}k-\frac k4\Big)=\frac7{32}k\ge\frac k8 .
\]

Let the Voronoi region $V_a$ be the set of points of $B$ whose nearest center is $a$, with a fixed rule for
ties. If $a$ is deleted, the points of $V_a$ can use $b$. The cost increases by at most
\[
 I_a=Q\big[(|x-a|+24\rho)^2\ind_{V_a}-|x-a|^2\ind_{V_a}\big]
 =Q\big[(48\rho|x-a|+576\rho^2)\ind_{V_a}\big].
\]
The regions $V_a$ are disjoint, hence
\[
 \sum_{(a,b)}I_a\le48\rho\,Q\sqrt{f_c}+576\rho^2\le48\rho\sqrt{Qf_c}+576\rho^2\le\big(48\sqrt{C_1}+576\big)\rho^2 .
\]
Delete the points $a$ of the $m$ pairs with the smallest $I_a$. Their partners remain, so the increase
is at most the sum of these $I_a$, which is at most $\frac{8m}k\big(48\sqrt{C_1}+576\big)\rho^2$.
\end{proof}

\begin{lemma}[Far points]\label{lem:tail}
Let $c$ minimize $Qf_c$ over $\mathcal C$. For every $t\ge48$
\[
 Q\{x:\dist(x,c)\ge t\rho\}\le\frac C{t^2}\Big(\frac6t\Big)^d .
\]
\end{lemma}

\begin{proof}
By~\eqref{eq:u0} we may assume $t\le u_0$. Then $t\rho/2\le1$, because $u_0\rho\le2$. Let $N$ be a
$t\rho/2$-net of $B$ with
\[
 m=|N|\le k\Big(\frac6t\Big)^d\le\frac k8 .
\]
The set $c$ satisfies $Qf_c\le C\rho^2$, since the union of $A$ and the centers of a cover by
at most $\frac{15}{16}k$ balls of radius $O(\rho)$ belongs to $\mathcal C$.

If $|c|>k-m$, first delete $m$ points of $c\setminus A$ by \cref{lem:delete}. In both cases
add $N$ and call the result $c'\in\mathcal C$. Let $E=\{\dist(x,c)\ge t\rho\}$. On $E$ we have
$f_{c'}\le t^2\rho^2/4$ and $f_c\ge t^2\rho^2$. Off $E$ only the deletion can increase the cost. As
$c$ is optimal in $\mathcal C$,
\[
 0\le Qf_{c'}-Qf_c\le C\frac mk\rho^2-\frac34t^2\rho^2\,Q(E).\qedhere
\]
\end{proof}

\begin{lemma}[The price of the net]\label{lem:price}
We have
$\displaystyle\min_{c\in\mathcal C}Pf_c\le V_k(P)+C\rho^2\sqrt{k/n}.$
\end{lemma}

\begin{proof}
If $A=\emptyset$, then $\mathcal C$ contains all nonempty sets of at most $k$ centers, and there is nothing to prove. Let $A\ne\emptyset$, and let $c$ be optimal among all sets of at most $k$
points. Then $Pf_c=V_k(P)\le9\rho^2$. If $|c|+|A|\le k$, then $c\cup A\in\mathcal C$. Otherwise $|c|\ge\frac{15}{16}k$. We
delete $|A|$ points of $c$ by \cref{lem:delete} with $A'=\emptyset$ and then add $A$. By~\eqref{eq:sizeA} this costs at
most $C\frac{|A|}k\rho^2\le C\rho^2\sqrt{k/n}$.
\end{proof}

\subsection{A maximal inequality}

The next lemma is chaining for a class of functions with small support. The class
consists of $M$ patterns, and all functions of one pattern live on
one set. In \cref{sec:levels} a pattern records the approximate position of the centers. The pattern of the computed centers
is random. So we need one inequality that holds for all patterns at once, and in which each pattern pays for the probability of its own set.

\begin{lemma}[All patterns at once]\label{lem:chain}
Let $\mathcal G$ be a class of functions with values in $[0,b]$ that is the union of
$M\ge1$ subclasses, called patterns. Suppose that the functions of a pattern $\pi$ vanish outside a set $S_\pi$, and that for each $s\ge1$ they contain a $2^{-s}b$-net in the supremum
norm with at most $e^{h_s}$ elements, where $0\le h_1\le h_2\le\cdots$. Put
\[
 H=\sqrt{1+\log M}+\sum_{s\ge1}2^{-s}\sqrt{h_s},\qquad
 H'=1+\log M+\sum_{s\ge1}2^{-s}h_s .
\]
There is a random variable $Z\ge0$ with $\E Z^2\le C$ such that for every pattern $\pi$ and every $g$ in $\pi$
\begin{equation}\label{eq:chain}
 |(P_n-P)g|\le Z\,b\Big(\sqrt{\frac{P(S_\pi)}n}\,H+\frac{H'}n\Big).
\end{equation}
\end{lemma}

\begin{proof}
Fix one function $g_\pi$ for each pattern. For $g$ in the pattern $\pi$ let $g_s$ be a nearest element of
the net at scale $s$, and put $g_0=g_\pi$. Then
\[
 g=g_\pi+\sum_{s\ge1}(g_s-g_{s-1}),\qquad |g_s-g_{s-1}|\le3\cdot2^{-s}b\,\ind_{S_\pi}.
\]
At step $s$ there are at most $Me^{2h_s}$ differences in all patterns together. A difference that belongs to $\pi$ has supremum at most $3\cdot2^{-s}b$
and variance at most $9\cdot4^{-s}b^2P(S_\pi)$. We count the functions $g_\pi$ as step $0$, with $h_0=0$.

For a function $\phi$ with supremum at most $\alpha$ and variance at most
$\sigma^2$, Bernstein's inequality gives
\[
 \P\Big\{|(P_n-P)\phi|>C\Big(\sigma\sqrt{\frac vn}+\frac{\alpha v}n\Big)\Big\}\le2e^{-v}\qquad(v\ge0).
\]
For $x\ge1$ we use this at step $s$ with
\[
 v_s=\log M+2h_s+s+x .
\]
A union bound over all steps and patterns shows that all these inequalities hold together, except with probability at most
\[
 \sum_{s\ge0}Me^{2h_s}\cdot2e^{-v_s}=\sum_{s\ge0}2e^{-s-x}\le4e^{-x}.
\]
If they hold, we add them along the chain of $g$ and obtain
\begin{align*}
 |(P_n-P)g|
 &\le Cb\Big(\sqrt{\frac{P(S_\pi)}n}\,\sum_{s\ge0}2^{-s}\sqrt{v_s}+\frac1n\sum_{s\ge0}2^{-s}v_s\Big)\\
 &\le C'x\,b\Big(\sqrt{\frac{P(S_\pi)}n}\,H+\frac{H'}n\Big).
\end{align*}
Let $X$ be the infimum of the numbers $x\ge1$ for which the inequalities hold for all of these countably many functions. Then $\P\{X>x\}\le4e^{-x}$ for $x\ge1$, and $Z=C'X$ has the
required properties.
\end{proof}

\subsection{Dividing the cost into levels}\label{sec:levels}

Let $c^\circ$ minimize $Pf_c$ over $\mathcal C$. Since $\widehat c$ minimizes the empirical cost over $\mathcal C$,
\[
 Pf_{\widehat c}-Pf_{c^\circ}\le(P-P_n)f_{\widehat c}+(P_n-P)f_{c^\circ}.
\]
The set $c^\circ$ does not depend on the sample, so the last term has mean zero, and
\begin{equation}\label{eq:reduce}
 \E\big[Pf_{\widehat c}-Pf_{c^\circ}\big]\le\E(P-P_n)f_{\widehat c}.
\end{equation}
By \cref{lem:price} it remains to bound the right side by $C\rho^2\sqrt{kd/n}$.

Let $T\ge96$ be a sufficiently large absolute constant. Let $u$ run
through the levels $T,2T,4T,\ldots$ that are at most $u_0$. By~\eqref{eq:u0}, for $c\in\mathcal C$
\begin{equation}\label{eq:levels}
 f_c=\min(f_c,T^2\rho^2)+\sum_ug_{u,c},\qquad
 g_{u,c}=\min(f_c,4u^2\rho^2)-\min(f_c,u^2\rho^2).
\end{equation}
The first term is the main one. We can bound it for all $c$ together.

\begin{lemma}[The core]\label{lem:core}
We have
$\displaystyle\E\sup_{c\in\mathcal C}\big|(P_n-P)\min(f_c,T^2\rho^2)\big|\le C\rho^2\sqrt{\frac{kd}n},$
where $C$ depends only on $T$.
\end{lemma}

\begin{proof}
If every center moves by at most $\eps$, then $\dist(x,c)$ changes by at most $\eps$. The
function $\min(\dist,T\rho)^2$ of the distance has slope at most $2T\rho$. Rounding all centers to a net of radius
$\frac14\eta T\rho$ therefore changes $\min(f_c,T^2\rho^2)$ by at most $\eta T^2\rho^2$. The net has at most
$\max(1,k(12/(\eta T))^d)$ points, and the logarithm of the number of its subsets with at most $k$
elements is at most
\begin{equation}\label{eq:count}
 k\Big(2+d\log\frac{C}{\eta}\Big).
\end{equation}
For $\eta=2^{-s-1}$ choose one original function for each distinct
rounding. Two functions with the same rounding differ by at most $2\eta T^2\rho^2$.
Thus \cref{lem:chain} applies with one pattern, $S_\pi=B$, $b=T^2\rho^2$ and
$h_s=Ckd(1+s)$. Here $H\le C\sqrt{kd}$ and $H'\le Ckd$, so the expected supremum is at most
\[
 C\rho^2\Big(\sqrt{\frac{kd}n}+\frac{kd}n\Big)\le C'\rho^2\sqrt{\frac{kd}n},
\]
since $n\ge kd$.
\end{proof}

Counting ordered tuples in~\eqref{eq:count} would give the upper bound
$k\log k+O(kd\log(C/\eta))$. Counting subsets removes the extra $k\log k$.

We turn to a level $u$. For the number of rounded sets that matter there we use
\[
 \psi(s)=\begin{cases}s^d&(0<s\le1),\\2+d\log s&(s>1).\end{cases}
\]

\begin{lemma}[Patterns at one level]\label{lem:cover}
Let $u$ be a level and $b=3u^2\rho^2$. The sets $c\in\mathcal C$ can be divided into $M$ patterns with
$\log M\le k(24/u)^d$ such that the functions $g_{u,c}$ satisfy the assumptions of \cref{lem:chain} with
$h_s=k\,\psi(24\cdot2^s/u)$ and with sets $S_\pi$ for which
\begin{equation}\label{eq:Spi}
 \{x\in B:\dist(x,c)\ge u\rho\}\ \subset\ S_\pi\ \subset\ \{x\in B:\dist(x,c)\ge\tfrac34u\rho\}
\end{equation}
whenever $c$ belongs to $\pi$. If $d\ge2$, then
\[
 \sum_{s\ge1}2^{-s}\sqrt{h_s}\le\frac{C\sqrt{kd}}u(1+\log u),\qquad
 \sum_{s\ge1}2^{-s}h_s\le\frac{Ckd}u .
\]
\end{lemma}

\begin{proof}
{\bf The patterns.} The pattern of $c$ is the set $\widetilde c$ of its centers rounded to a net of radius $\frac18u\rho$, which has
at most $k(24/u)^d$ points. Put
\[
 S_\pi=\{x\in B:\dist(x,\widetilde c)\ge\tfrac78u\rho\}.
\]
The distances to $c$ and $\widetilde c$ differ by at most $\frac18u\rho$. This gives both inclusions in~\eqref{eq:Spi}. The function
$g_{u,c}$ vanishes where $\dist(x,c)\le u\rho$, and hence outside $S_\pi$.

{\bf The nets.} As a function of $\dist(x,c)$, the function $g_{u,c}$ has slope at most $4u\rho$. Rounding the centers
to a net of radius $\frac14\eta u\rho$ changes it by at most $\eta b$. The net has at most $k\Lambda$ points with
$\Lambda=(12/(\eta u))^d$. The logarithm of the number of its subsets with at most $k$ elements is at most $k\Lambda$ if $\Lambda\le1$, where
we count all subsets, and at most $k(1+\log\Lambda)$ if $\Lambda>1$. In both cases it is at most $k\,\psi(12/(\eta u))$.
This cover may contain functions that do not belong to a given pattern. We take it at half the
scale and choose one function of the pattern from each nonempty ball of the cover. This gives the stated $h_s$.

{\bf The sums.} The function $\psi$ is nondecreasing. Comparison with integrals and the substitution
$x=\eta u$ give
\[
 \sum_s2^{-s}\sqrt{h_s}\le\frac{C\sqrt k}u\int_0^u\sqrt{\psi(24/x)}\,dx,\qquad
 \sum_s2^{-s}h_s\le\frac{Ck}u\int_0^u\psi(24/x)\,dx .
\]
On $x\le24$ the integrals are at most $C\sqrt d$ and $Cd$. On $x>24$ the integrands are $(24/x)^{d/2}$ and
$(24/x)^d$. As $d\ge2$, their integrals up to $u$ are at most $C(1+\log u)$ and $C$.
\end{proof}

\subsection{The computed centers have few far points}

In~\eqref{eq:chain} a pattern pays for the probability of its set $S_\pi$. For a general $c\in\mathcal C$ this probability need not be small.
For the computed centers $\widehat c$ it is small on average. To see this, let $\widehat\pi_u$ be the pattern of $\widehat c$ at the level $u$. The set $S_{\widehat\pi_u}$ has a small
empirical mass by \cref{lem:tail}, and there are so few patterns that the empirical mass is reliable for all of them.

\begin{lemma}[Far points of the computed centers]\label{lem:local}
There is an absolute constant $C_2$ such that at every level $u$
\[
 \E\,P(S_{\widehat\pi_u})\le\frac{C_2}{u^2}\Big(\frac{C_2}u\Big)^d .
\]
\end{lemma}

\begin{proof}
{\bf All patterns.} Let $\pi$ run through the $M$ patterns at the level $u$. By Chernoff's bound, a fixed set $S$ satisfies
\[
 \P\Big\{P(S)>2P_n(S)+\frac{8v}n\Big\}\le e^{-v}\qquad(v\ge0).
\]
We take the union over all $S_\pi$ with $v=\log M+x$ and integrate over $x\ge0$. This gives
\begin{equation}\label{eq:reliable}
 \E\max_\pi\big(P(S_\pi)-2P_n(S_\pi)\big)_+\le\frac8n(\log M+1)\le\frac{16k}n\Big(\frac{24}u\Big)^d .
\end{equation}
The last inequality uses $\log M\le k(24/u)^d$ and $k(24/u)^d=(24/(u\rho))^d\ge1$, since $u\rho\le2$.

{\bf The pattern of $\widehat c$.} The centers $\widehat c$ minimize $P_nf_c$ over $\mathcal C$. So~\eqref{eq:Spi} and \cref{lem:tail} with $Q=P_n$ and $t=\frac34u\ge48$ give
\[
 P_n(S_{\widehat\pi_u})\le P_n\big\{\dist(x,\widehat c)\ge\tfrac34u\rho\big\}\le\frac C{u^2}\Big(\frac8u\Big)^d .
\]
We combine this with~\eqref{eq:reliable} and get
\begin{align*}
 \E\,P(S_{\widehat\pi_u})
 &\le2\,\E\,P_n(S_{\widehat\pi_u})+\frac{16k}n\Big(\frac{24}u\Big)^d\\
 &\le C\Big(\frac1{u^2}+\frac kn\Big)\Big(\frac{24}u\Big)^d .
\end{align*}
By~\eqref{eq:u0}, $u^2\le u_0^2\le Cn/k$, so $k/n$ is at most $C/u^2$.
\end{proof}

\subsection{Summing over the levels}

\begin{lemma}[The levels above the core]\label{lem:levels}
For $d\ge2$ we have
$\displaystyle\sum_u\E\,|(P_n-P)g_{u,\widehat c}|\le C\rho^2\sqrt{\frac{kd}n}.$
\end{lemma}

\begin{proof}
{\bf One level.} We apply \cref{lem:chain} with the patterns of \cref{lem:cover}. The inequality~\eqref{eq:chain} holds for all patterns, and hence for the random pattern $\widehat\pi_u$.
By the Cauchy--Schwarz inequality
\begin{align*}
 \E\,|(P_n-P)g_{u,\widehat c}|
 &\le b\,\E\Big[Z\Big(\sqrt{\frac{P(S_{\widehat\pi_u})}n}\,H+\frac{H'}n\Big)\Big]\\
 &\le Cb\Big(\sqrt{\frac{\E\,P(S_{\widehat\pi_u})}n}\,H+\frac{H'}n\Big).
\end{align*}
Here $b=3u^2\rho^2$. Since $1+\log M\le2k(24/u)^d$, \cref{lem:cover} gives
\[
 H\le C\sqrt k\,\Big[\Big(\frac{24}u\Big)^{d/2}+\frac{\sqrt d}u(1+\log u)\Big],\qquad
 H'\le Ck\Big[\Big(\frac{24}u\Big)^d+\frac du\Big].
\]
We insert these bounds and \cref{lem:local}. With a constant $C_3\ge C_2$ that does not depend on $T$, the level $u$ contributes at most
$C\rho^2$ times
\begin{equation}\label{eq:four}
 \sqrt{\frac kn}\,u\Big(\frac{C_3}u\Big)^{d}
 +\sqrt{\frac{kd}n}\Big(\frac{C_3}u\Big)^{d/2}(1+\log u)
 +\frac kn\,u^2\Big(\frac{24}u\Big)^d
 +\frac{kd}n\,u .
\end{equation}
The first and third terms come from the number of patterns, the other two from the nets.

{\bf The sum.} Let $T\ge2C_3$. As $d\ge2$ and $u\ge T$, the sums of the first two terms over $u=T,2T,4T,\ldots$ are at most
$C\sqrt{k/n}$ and $C\sqrt{kd/n}$. Each third term is at most $576\,k/n$, and there are at most
$C(1+\log(n/k))$ levels by~\eqref{eq:u0}. Hence their sum is at most
\[
 C\,\frac kn\Big(1+\log\frac nk\Big)\le C\sqrt{\frac kn} .
\]
The fourth terms add up to at most $2\frac{kd}nu_0$. By~\eqref{eq:u0} and $n\ge kd$,
\[
 \sqrt{\frac{kd}n}\;u_0\le C\sqrt d\,\Big(\frac kn\Big)^{\frac12-\frac1{2d}}\le C\sqrt d\;d^{-\frac12+\frac1{2d}}=C\,d^{\frac1{2d}}\le C .
\]
So this sum is at most $C\sqrt{kd/n}$ as well.
\end{proof}

\begin{proof}[Proof of the upper bound in \cref{thm:main} for $2\le d\le\log k$]
By~\eqref{eq:reduce} and~\eqref{eq:levels},
\[
 \E\big[Pf_{\widehat c}-Pf_{c^\circ}\big]
 \le\E\sup_{c\in\mathcal C}\big|(P_n-P)\min(f_c,T^2\rho^2)\big|+\sum_u\E\,|(P_n-P)g_{u,\widehat c}| .
\]
Both terms are at most $C\rho^2\sqrt{kd/n}$ by \cref{lem:core,lem:levels}. By \cref{lem:price}, $Pf_{c^\circ}\le V_k(P)+C\rho^2\sqrt{k/n}$. This proves~\eqref{eq:target}.
\end{proof}

\section{Finding centers on the line}\label{sec:line}

We turn to the upper bound for $d=1$, where $B=[-1,1]$, $\rho=1/k$ and
$n\ge k$. The target is
\begin{equation}\label{eq:target1}
 \rho^2\sqrt{\frac kn}=\frac\rho{\sqrt{kn}} .
\end{equation}
The estimator $\widehat c$, the set $\mathcal C$ and the constant $T$ are those of
\cref{sec:upper}. Everything proved there before \cref{lem:levels} also holds for $d=1$, except the two bounds for the sums over $s$ in \cref{lem:cover}.

The sum over the levels in \cref{lem:levels} does not work here. If we repeat the calculation that leads to~\eqref{eq:four} in dimension one, the cover sum
$\sum_{s\ge1}2^{-s}\sqrt{h_s}$ is of order $\sqrt{k/u}$, and each of the two square-root terms
is $\sqrt{k/n}$ up to a constant, at every level $u$. Without any decay in $u$ the sum
loses a logarithm. We therefore treat the part
\[
 r_c=(f_c-T^2\rho^2)_+
\]
of the cost above the core in a different way.

\subsection{Cells}

For a level $u\in\{T,2T,4T,\ldots\}$ with $u\le u_0$ divide $[-1,\infty)$ into half-open intervals of length
$\frac18u\rho$, starting at $-1$. We call those that meet $B$ the \emph{$u$-cells}. Since $u\rho\le2$, there are at most
$32k/u$ of them, and they lie in $[-1,3)$. The cells are nested, that is, every $u$-cell is contained in a $2u$-cell.

A $u$-cell $I$ is \emph{active} for $c$ if $\dist(x,c)\ge\frac12u\rho$ for all $x\in I$. Let
\[
 r_{c,I}=r_c\;\ind_I\;\ind\{u\rho\le\dist(x,c)<2u\rho\}
\]
for a $u$-cell $I$. If this function is not zero, then $I$ is active, because $I$ has length $\frac18u\rho$.
By~\eqref{eq:u0}, $r_c$ is the sum of all $r_{c,I}$ over all levels and cells.

\begin{lemma}[Mass of an active cell under the optimizing law]\label{lem:active}
There is an absolute constant $C_0$ such that the following holds. Let $Q$ be a law on $B$ and let $c$ minimize $Qf_c$ over $\mathcal C$. If a $u$-cell $I$ is active for $c$, then
\[
 Q(I)\le\frac{C_0}{u^2k} .
\]
\end{lemma}

\begin{proof}
Add the midpoint of $I\cap B$ to $c$. The cost on $I$ drops from at least $\frac14u^2\rho^2$ to at most
$\frac1{256}u^2\rho^2$. As in the proof of \cref{lem:tail}, $Qf_c\le C\rho^2$. If $|c|=k$, first delete one point of $c\setminus A$ by \cref{lem:delete}, which
costs at most $C\rho^2/k$. As $c$ is optimal, $\frac18u^2\rho^2Q(I)\le C\rho^2/k$.
\end{proof}

Accordingly we call a $u$-cell \emph{light} if $P(I)\le4C_0/(u^2k)$ and \emph{heavy} otherwise. By~\eqref{eq:reduce}, \cref{lem:core} and the decomposition of $r_c$ above,
\begin{equation}\label{eq:line-split}
 \E\big[Pf_{\widehat c}-Pf_{c^\circ}\big]
 \le\E(P-P_n)f_{\widehat c}
 \le C\rho^2\sqrt{\frac kn}+\E\sum_{u}\sum_{I}(P-P_n)r_{\widehat c,I} .
\end{equation}
\subsection{Light cells}

For a light cell we bound the supremum over all $c\in\mathcal C$. We may take outer expectations of the suprema in the next two lemmas.
The proof bounds each supremum pointwise by a measurable function of
the cell count and the empirical distribution function in the cell.

\begin{lemma}\label{lem:light-one}
Let $I$ be a $u$-cell. Then
$\displaystyle\E\sup_{c\in\mathcal C}|(P_n-P)r_{c,I}|\le Cu^2\rho^2\sqrt{\frac{P(I)}n}.$
\end{lemma}

\begin{proof}
If $P(I)=0$ the claim holds almost surely. Assume $P(I)>0$.
Consider $r_{c,I}\ne0$. Then no center lies in $I$, and on $I$ the nearest center is the nearest one to the left of $I$ or the nearest one
to the right of $I$. Hence $r_{c,I}$ is the sum of at most two functions $q\,\ind_J$, where $J\subset I$ is an interval and
$q(x)=(x-a)^2-T^2\rho^2$ with $|x-a|\le3u\rho$ on $I$. Each function $q$ has supremum and total variation at most $Cu^2\rho^2$ on $I$.
Restricting to $J$ adds at most two endpoint jumps of this same order.

Let $N_I$ be the number of sample points in $I$. Given $N_I=N\geq1$, these are $N$ independent points with the law $P_I=P(\,\cdot\mid I)$. Let $P_{I,N}$ be their empirical law. For $N\ge1$ we have
\[
 (P_n-P)(q\ind_J)=\frac Nn\,(P_{I,N}-P_I)(q\ind_J)+\Big(\frac Nn-P(I)\Big)P_I(q\ind_J).
\]
If $N=0$, only the second term is present. An integration by parts bounds the first difference by $Cu^2\rho^2$ times the uniform distance of the distribution functions. By the
Dvoretzky--Kiefer--Wolfowitz inequality~\cite{massart90} this distance has mean at most $C/\sqrt N$. So
\[
 \E\sup_{q,J}|(P_n-P)(q\ind_J)|\le Cu^2\rho^2\,\E\Big[\frac{\sqrt{N_I}}n+\Big|\frac{N_I}n-P(I)\Big|\Big]\le Cu^2\rho^2\sqrt{\frac{P(I)}n}.\qedhere
\]
\end{proof}

\begin{lemma}[All light cells together]\label{lem:light}
We have
$\displaystyle\sum_u\ \sum_{I\text{ light}}\E\sup_{c\in\mathcal C}|(P_n-P)r_{c,I}|\le C\rho^2\sqrt{\frac kn}.$
\end{lemma}

\begin{proof}
For $x\in[-1,3)$ let $I_u(x)$ be the interval of length $\frac18u\rho$ that contains $x$. We write the sum over the cells as an integral, using that $|I|=\frac18u\rho$. By \cref{lem:light-one} the left side is at most
\begin{equation}\label{eq:integral}
 C\sum_u\sum_{I\text{ light}}u^2\rho^2\sqrt{\frac{P(I)}n}
 \le C\int_{-1}^{3}\ \sum_{u:\,I_u(x)\text{ light}}u\rho\,\sqrt{\frac{P(I_u(x))}n}\;dx .
\end{equation}
Intervals missing $B$ do not enter the sum. If no light cell contains $x$,
the integrand is zero. Otherwise let $u^*$ be the largest level for which $I_u(x)$ is light. For $u\le u^*$ the cells are nested, so
\[
 P(I_u(x))\le P(I_{u^*}(x))\le\frac{4C_0}{(u^*)^2k},\qquad
 \sum_{u\le u^*}u\rho\,\sqrt{\frac{P(I_u(x))}n}\le\frac{C\rho}{\sqrt{kn}}\sum_{u\le u^*}\frac u{u^*}\le\frac{C\rho}{\sqrt{kn}} .
\]
By~\eqref{eq:target1} this is the claimed bound.
\end{proof}

\subsection{Heavy cells}

By \cref{lem:active} a cell that is active for $\widehat c$ has a small empirical mass. For a heavy cell this is a large deviation.

\begin{lemma}\label{lem:heavy}
We have
$\displaystyle\E\sum_u\ \sum_{I\text{ heavy}}(P-P_n)r_{\widehat c,I}\le C\rho^2\sqrt{\frac kn}.$
\end{lemma}

\begin{proof}
Let $I$ be a heavy $u$-cell. The function $r_{\widehat c,I}$ vanishes unless $I$ is active for $\widehat c$. In that case
\cref{lem:active} with $Q=P_n$ gives $P_n(I)\le C_0/(u^2k)\le\frac14P(I)$. By Chernoff's bound this has probability at most
$e^{-c\,nP(I)}$. Since $0\le r_{\widehat c,I}\le4u^2\rho^2\ind_I$,
\[
 \E(P-P_n)r_{\widehat c,I}\le4u^2\rho^2\,P(I)\,e^{-c\,nP(I)} .
\]
Put $\Lambda_u=n/(u^2k)$, which is at least an absolute constant by~\eqref{eq:u0}. For a heavy cell $nP(I)\ge4C_0\Lambda_u$. Hence
\[
 P(I)\,e^{-c\,nP(I)}\le\frac1n\,\sup_{q\ge4C_0\Lambda_u}q\,e^{-cq}\le\frac{C\Lambda_u}n\,e^{-c'\Lambda_u}=\frac C{u^2k}\,e^{-c'\Lambda_u} .
\]
There are at most $32k/u$ cells at the level $u$. Their contribution is at most
\[
 \frac{32k}u\cdot4u^2\rho^2\cdot\frac C{u^2k}e^{-c'\Lambda_u}=\frac{C\rho^2}u\,e^{-c'\Lambda_u}
 =C\rho^2\sqrt{\frac kn}\;\sqrt{\Lambda_u}\,e^{-c'\Lambda_u} .
\]
From one level to the next $\Lambda_u$ changes by the factor $4$, so the sum of $\sqrt{\Lambda_u}\,e^{-c'\Lambda_u}$ over all levels is bounded.
\end{proof}

\begin{proof}[Proof of the upper bound in \cref{thm:main} for $d=1$]
Insert \cref{lem:light,lem:heavy} into~\eqref{eq:line-split}. The bound for $\E[Pf_{\widehat c}-Pf_{c^\circ}]$
and \cref{lem:price} give~\eqref{eq:target} for $d=1$.
\end{proof}

\section{The upper bound in high dimension}\label{sec:highdim}

This section completes the upper bound of \cref{thm:main} and prepares the upper bound in Part~1 of \cref{thm:value}. We compare the
empirical and the true cost for all sets of centers at once. Let $P_n$ be the empirical law of $n$ independent samples from a law $P$ on $B$.

\begin{proposition}[Uniform deviation]\label{prop:uniform}
For all $k\ge2$, $d\ge1$ and $n\ge1$,
\[
 \E\sup_{|c|\le k}|(P_n-P)f_c|\le C\sqrt{\frac{k\log k}n} .
\]
\end{proposition}

The empirical minimizer has an excess risk of at most twice this supremum, which gives~\eqref{eq:highd}.

The rate is the one that~\cite[Theorem~6.2]{cls25} obtained for the excess risk of one computed set of centers, see~\eqref{eq:cls}. \Cref{prop:uniform}
concerns the supremum over all sets of centers, in expectation. A bound with high probability follows. Since $0\le f_c\le4$ on $B$, a change of one sample changes the supremum by at most $4/n$.
By the bounded differences inequality it exceeds its mean by more than $\sqrt{8\log(1/\delta)/n}$ with probability at most $\delta$.

Up to a term that does not depend on the centers, the cost of a point is minus a maximum of $k$ functions that are linear in the centers and their squared norms.
We deduce \cref{prop:uniform} from a bound for such maxima, which we prove by approximating the maximizing set of centers in several steps.

\begin{theorem}[Maxima of linear functions]\label{thm:maxima}
Let $r\ge2$, and let $y_{ij}$, $i\le m$, $j\le r$, be vectors of norm at most one in a Euclidean space. Let $G_1,\ldots,G_m$ be independent uniform signs. Then
\[
 \E\sup_{|v|\le1}\Big|\sum_{i=1}^mG_i\varphi_i(v)\Big|\le C\sqrt{m\log r},\qquad\varphi_i(v)=\max_{j\le r}\langle v,y_{ij}\rangle .
\]
\end{theorem}

\begin{proof}[Proof of \cref{prop:uniform}]
We may repeat centers and assume $c=\{v_1,\ldots,v_k\}$. For $x\in B$
\[
 f_c(x)=|x|^2-\max_{j\le k}\big(2\langle x,v_j\rangle-|v_j|^2\big).
\]
The first term does not depend on $c$ and contributes at most $n^{-1/2}$ to the expectation. We write the second term with vectors in the sum of $k$ copies of $\R^{d+1}$. Let $v$ have the components $(v_j,|v_j|^2)$, and let $y_j(x)$ have the $j$th component $(2x,-1)$ and all others zero. Then
\[
 2\langle x,v_j\rangle-|v_j|^2=\langle v,y_j(x)\rangle,\qquad|v|\le\sqrt{2k},\qquad|y_j(x)|\le\sqrt5 .
\]
By symmetrization, the expected supremum of $|(P_n-P)(|x|^2-f_c)|$ is at most $\frac2n$ times the expectation in \cref{thm:maxima} with $m=n$, $r=k$, after multiplication by $\sqrt{2k}\,\sqrt5$.
\end{proof}

\subsection{Successive approximation of the maximizer}

Approximate the unit ball by increasing finite sets $\mathcal V$ with
dense union, each containing $0$. Both one-sided suprema are nonnegative
and have the same expectation by sign symmetry. Thus it suffices to bound
the expected maximum without the absolute value, uniformly over such
finite sets. Continuity then gives the result on the ball.
Let $V\in\mathcal V$ be the maximizer of $\sum_iG_i\varphi_i(v)$, with a fixed rule for ties. This is a random vector with finitely many
values and $|V|\le1$. Let $J_i$ be the least index $j$ with $\varphi_i(V)=\langle V,y_{ij}\rangle$.

We approximate $V$ by its conditional means on finer and finer partitions of $\mathcal V$. For a partition $\mathcal F$ let $H(\mathcal F)$ be the entropy, in nats, of the cell that contains $V$. Let
\[
 \Sigma=\frac1m\sum_{i,j}y_{ij}y_{ij}^\top,\qquad\operatorname{tr}\Sigma\le r .
\]
For integers $s\ge-L_0:=-\lceil\log_2r\rceil$ let $\Pi_s$ be the projection to the span of the eigenvectors of $\Sigma$ with eigenvalues in $(2^{-s-1},2^{-s}]$, and $d_s$ its rank. In the rest of this section $n$ is the index of a partition, and the number of samples does not occur any more. We have
\begin{equation}\label{eq:trace}
 \sum_s2^{-s}d_s\le2r .
\end{equation}
All $y_{ij}$ lie in the sum of the images of the $\Pi_s$. Let $h_0=\lceil4\log_2(2r)\rceil$ and $\sigma_n=2^{-n/2}$.

\begin{lemma}[Partitions]\label{lem:partitions}
There are partitions $\mathcal F_0,\mathcal F_1,\ldots$ of $\mathcal V$, each finer than the previous one, with $\sum_n2^{-n}H(\mathcal F_n)\le C$ and the following properties of $V^n=\E[V\mid\mathcal F_n]$.
\begin{itemize}
\item {\bf Part 1.} For $s<n-h_0$ we have $\E|\Pi_s(V-V^n)|^2\le2\cdot4^{s-n}\,\E|\Pi_sV|^2+2\cdot4^{-n}$.
\item {\bf Part 2.} For every unit vector $u$ we have $\displaystyle\E\Big[\exp\Big(\frac{\langle u,V-V^n\rangle^2}{128\,\sigma_n^2}\Big)\,\Big|\,\mathcal F_n\Big]\le2.$
\end{itemize}
\end{lemma}

\begin{proof}
We construct $\mathcal F_n$ from $\mathcal F_{n-1}$ in two steps, where $\mathcal F_{-1}$ is the trivial partition.

{\bf Recording the large eigenvalues.} For each $s<n-h_0$ record the length $|\Pi_sV|$, rounded down to a multiple of $2^{-n}$, and the direction of $\Pi_sV$ with an error of at most $2^{s-n}$. From these data one can reconstruct $\Pi_sV$ up to an error of $2^{-n}+2^{s-n}|\Pi_sV|$. This gives Part~1 for every later refinement too, since
the conditional mean is the best approximation in the mean square. There are at most $n$ values of $s$, because $h_0\ge L_0$. The records have at most
\[
 C(n+1)^2+C\sum_{s<n-h_0}d_s(1+n-s)
\]
nats. Multiplied by $2^{-n}$ and summed over $n$, this is by~\eqref{eq:trace} at most
\[
 C+C\sum_sd_s2^{-s}\,h_0\,2^{-h_0}\le C+C\,r\,h_0\,2^{-h_0}\le C .
\]

{\bf Cutting off tails.} Whenever there exist a cell with conditional mean $\overline v$, a unit vector $u$ and a number $t\ge\sqrt8\,\sigma_n$ with
\begin{equation}\label{eq:cut}
 p=\P\big\{\langle u,V-\overline v\rangle>t\mid\text{cell}\big\}>\exp\Big(-\frac{t^2}{8\sigma_n^2}\Big),
\end{equation}
divide the cell by this event. This increases the conditional expectation of $|\E[V\mid\text{partition}]|^2$ by at least $pt^2$. The conditional entropy grows by at most
\[
 p\log\frac ep\le p\Big(1+\frac{t^2}{8\sigma_n^2}\Big)\le\frac{pt^2}{4\sigma_n^2} .
\]
Since $2^{-n}=\sigma_n^2$, all these entropy increments together, weighted by $2^{-n}$, are at most $\frac14\E|V|^2\le\frac14$. The procedure ends because $\mathcal V$ is finite. If $I_n$ is the total entropy added at the step $n$, then
\[
 \sum_n2^{-n}H(\mathcal F_n)\le\sum_n2^{-n}\sum_{n'\le n}I_{n'}\le2\sum_n2^{-n}I_n\le C .
\]
At the end of the step $n$, \eqref{eq:cut} fails for all $u$ and $t$. So $|\langle u,V-V^n\rangle|$ exceeds $t\ge\sqrt8\,\sigma_n$ with conditional probability at most $2\exp(-t^2/(8\sigma_n^2))$. Integration over $t$ gives Part~2.
\end{proof}

Part~2 implies $\E[\langle u,V-V^n\rangle^2\mid\mathcal F_n]\le128\,\sigma_n^2$ for all unit vectors $u$. Since $V$ has finitely many values, for large $n$ no cell contains two of them that have positive probability. So $V^n=V$ almost surely from some $n$ on.

\subsection{Only the selected vectors matter}

Given $\mathcal F_n$, let $V_n'$ be a conditionally independent copy of $V$. We bound the inner products of $V-V_n'$ with the selected vectors
$y_{iJ_i}$. The main step concerns a single vector and the eigenvalues of $\Sigma$ in a window of $h_0$ scales.

\begin{lemma}[One selected vector]\label{lem:one-vector}
Fix $i,j$ with $\alpha_{ij}=\P\{J_i=j\}>0$, and let $\mathbb Q$ be the conditional law given $J_i=j$. Let $u_n=\sum_{n-h_0\le s<n}\Pi_sy_{ij}$. Then
\[
 \sum_{n\ge0}2^n\,\E_{\mathbb Q}\langle u_n,V-V_n'\rangle^2\le C\Big(h_0+\log\frac1{\alpha_{ij}}\Big).
\]
\end{lemma}

\begin{proof}
We have $|u_n|\le|y_{ij}|\le1$. Each $\Pi_s$ occurs in at most $h_0$ of the vectors $u_n$, so $\sum_n|u_n|^2\le h_0$.

{\bf The information in the event.} The divergence of $\mathbb Q$ from $\P$ is $\log(1/\alpha_{ij})$. Write $\mathbb Q_l,\P_l$ for the restrictions of the two laws to $\mathcal F_l$.
By the chain rule, the increment
\[
 \Delta_l=\KL(\mathbb Q_{l+1}\Vert\P_{l+1})-\KL(\mathbb Q_l\Vert\P_l)
\]
is the conditional divergence of the child cell given its parent, averaged
over parents under $\mathbb Q$. In particular
\[
 \Delta_l\ge0,\qquad\sum_l\Delta_l\le\log\frac1{\alpha_{ij}} .
\]

{\bf One increment of the mean.} Let $D_l=V^{l+1}-V^l$. By Part~2 of \cref{lem:partitions} and Jensen's inequality, $\E[\exp(\langle u,D_l\rangle^2/(128\sigma_l^2))\mid\mathcal F_l]\le2$ for unit vectors $u$. The variational formula for the divergence, applied in every cell of $\mathcal F_l$, gives
\[
 \E_{\mathbb Q}\langle u_n,D_l\rangle^2\le128\,\sigma_l^2|u_n|^2(\log2+\Delta_l) .
\]

{\bf Summation.} We have $V-V^n=\sum_{l\ge n}D_l$. By the Cauchy--Schwarz inequality with geometric weights
\begin{equation}\label{eq:middle}
 2^n\,\E_{\mathbb Q}\langle u_n,V-V^n\rangle^2\le C2^n\sum_{l\ge n}2^{(l-n)/2}\,\E_{\mathbb Q}\langle u_n,D_l\rangle^2
 \le C|u_n|^2\sum_{l\ge n}2^{-(l-n)/2}(1+\Delta_l) .
\end{equation}
Sum this over $n$. The terms without $\Delta_l$ add up to at most $C\sum_n|u_n|^2\le Ch_0$. For the others we use $|u_n|\le1$ and sum over $n\le l$ first, which gives at most $C\sum_l\Delta_l$. Hence
\[
 \sum_{n\ge0}2^n\,\E_{\mathbb Q}\langle u_n,V-V^n\rangle^2\le C\Big(h_0+\log\frac1{\alpha_{ij}}\Big).
\]
The copy $V_n'$ has the same conditional law given $\mathcal F_n$ under $\mathbb Q$ as under $\P$, so by Part~2 of \cref{lem:partitions} the sum of $2^n\E_{\mathbb Q}\langle u_n,V'_n-V^n\rangle^2$ is at most $Ch_0$.
\end{proof}

In~\eqref{eq:middle} the event $J_i=j$ pays for its small probability only once, through $\sum_l\Delta_l$, and not at every level $n$. This is what makes the bound $\log r$ possible.

\begin{lemma}[All selected vectors]\label{lem:selected}
We have
$\displaystyle\sum_{n\ge0}2^n\,\E\,\frac1m\sum_{i=1}^m\big\langle y_{iJ_i},V-V_n'\big\rangle^2\le C\log r .$
\end{lemma}

\begin{proof}
We decompose $y_{iJ_i}$ by the projections $\Pi_s$ into three parts, with $s\ge n$, $s<n-h_0$ and $n-h_0\le s<n$.

{\bf The first two parts.} For a set $\mathcal S$ of indices $s$ we replace the sum over the selected vectors by the sum over all vectors and obtain
\begin{equation}\label{eq:allvectors}
 \E\,\frac1m\sum_{i,j}\Big\langle\sum_{s\in\mathcal S}\Pi_sy_{ij},V-V_n'\Big\rangle^2\le\sum_{s\in\mathcal S}2^{-s}\,\E|\Pi_s(V-V_n')|^2
 =2\sum_{s\in\mathcal S}2^{-s}\,\E|\Pi_s(V-V^n)|^2 .
\end{equation}
For $s\ge n$ we use $\E|\Pi_s(V-V^n)|^2\le\E|\Pi_sV|^2$. The sum over $n$ is at most
\[
 2\sum_s\E|\Pi_sV|^2\sum_{0\le n\le s}2^{n-s}\le4 .
\]
For $s<n-h_0$ we use Part~1 of \cref{lem:partitions}. The sum over $n$ is at most
\[
 4\sum_s\E|\Pi_sV|^2\sum_{n>s+h_0}2^{s-n}+4\sum_{s\ge-L_0}2^{-s}\sum_{n>s+h_0}2^{-n}\le4+C\,4^{L_0}2^{-h_0}\le C .
\]

{\bf The third part.} We multiply the bound of \cref{lem:one-vector} by $\alpha_{ij}$ and sum over $j$. The third part contributes at most
\[
 \frac Cm\sum_i\sum_j\alpha_{ij}\Big(h_0+\log\frac1{\alpha_{ij}}\Big)\le C(h_0+\log r)\le C\log r,
\]
because $\sum_j\alpha_{ij}=1$ and the entropy of $J_i$ is at most $\log r$.
\end{proof}

\begin{proof}[Proof of \cref{thm:maxima}]
Let $\Phi=(\varphi_1(V),\ldots,\varphi_m(V))$, $\Phi_n=\E[\Phi\mid\mathcal F_n]$ and $\Phi_{-1}=0$. As $\varphi_i$ is a maximum,
\[
 \varphi_i(V)-\varphi_i(V_n')\le\langle y_{iJ_i},V-V_n'\rangle .
\]
The pair $(V,V_n')$ is exchangeable. So the expected square of the positive part of the left side is half the expected square, which is $\E(\varphi_i(V)-\E[\varphi_i(V)\mid\mathcal F_n])^2$. With \cref{lem:selected}
\[
 \sum_{n\ge0}2^n\,\E|\Phi-\Phi_n|^2\le C\,m\log r .
\]
The same bound holds for the increments. The term $n=0$ is at most $\E|\Phi|^2\le m$, and for $n\ge1$ we have $\E|\Phi_n-\Phi_{n-1}|^2\le\E|\Phi-\Phi_{n-1}|^2$, so
\[
 \sum_{n\ge0}2^n\,\E|\Phi_n-\Phi_{n-1}|^2\le C\,m\log r .
\]

Let $u$ be a unit vector in $\R^m$. The variable $\langle u,G\rangle$ is subgaussian with variance proxy one, so its conditional mean on an event of probability $p$ is at most $\sqrt{2\log(1/p)}$. Hence
\[
 \E\big|\E[G\mid\mathcal F_n]\big|^2\le2H(\mathcal F_n) .
\]
Since $\Phi_n=\Phi$ almost surely for large $n$ and $\Phi_n-\Phi_{n-1}$ is determined by $\mathcal F_n$, the Cauchy--Schwarz inequality gives
\begin{align*}
 \E\langle G,\Phi\rangle&=\sum_{n\ge0}\E\big\langle\E[G\mid\mathcal F_n],\Phi_n-\Phi_{n-1}\big\rangle\\
 &\le\Big(\sum_{n\ge0}2^{-n}\cdot2H(\mathcal F_n)\Big)^{1/2}\Big(\sum_{n\ge0}2^n\,\E|\Phi_n-\Phi_{n-1}|^2\Big)^{1/2}\le C\sqrt{m\log r} .
\end{align*}
The left side is the expected maximum of $\sum_iG_i\varphi_i(v)$ over $v\in\mathcal V$.
\end{proof}

\section{The lower bounds}\label{sec:lower}

We prove the lower bounds of \cref{thm:main} and of Part~1 of \cref{thm:value}, and
separate the geometric problem from the statistical one.
The geometry gives a family of point sets on which a good choice of
centers reveals many hidden signs. It is stated in \cref{prop:instance} and proved in
\cref{sec:instance}. For the lower bound on estimating the optimal cost
the signs need a second property. They must affect the optimum even when
the observations give almost no information about whether they are
mutually consistent. We begin with the choice of the signs.

\subsection{Constraints}\label{sec:constraints}

The data will encode the right-hand sides of a system of parity constraints.
We take $3t$ variables in three disjoint groups of size $t$ and a list
$\mathcal T$ of
\[
 r=6t
\]
triples $e$, each with one variable from every group, such that every variable occurs in
exactly six triples. For $b\in\{\pm1\}^{\mathcal T}$ and $z\in\{\pm1\}^{3t}$ let
\[
 \Sat_b(z)=\#\Big\{e\in\mathcal T:\ \prod_{v\in e}z_v=b_e\Big\} .
\]
Two random choices of $b$ matter. In the \emph{planted} law, $b_e=\prod_{v\in e}z^*_v$ for a uniformly random $z^*\in\{\pm1\}^{3t}$. In the
\emph{uniform} law, $b$ is uniform on $\{\pm1\}^{\mathcal T}$. Let $\omega=\frac1{32}$.

\begin{lemma}[The constraint system]\label{lem:parity}
There is an absolute constant $\zeta_0>0$ such that for all large $t$ a system $\mathcal T$ as above exists with
the following properties.
\begin{itemize}
\item {\bf Part 1.} For distinct $e_1,\ldots,e_j\in\mathcal T$ with $1\le j\le\zeta_0r$ we have
$\E[b_{e_1}\cdots b_{e_j}]=0$ under both laws.
\item {\bf Part 2.} Under the planted law $\max_z\Sat_b(z)=r$. With probability at least $1-2^{-r/4}$ under the uniform
law, $\max_z\Sat_b(z)\le(1-\omega)r$.
\end{itemize}
\end{lemma}

\begin{proof}
{\bf Part 1.} Let $\mathcal T$ consist of six random perfect matchings between the three groups. In each matching the groups are ordered by
independent uniform permutations. Call a nonempty set of triples \emph{even} if every variable lies in
an even number of its triples. Under the planted law $\E[b_{e_1}\cdots b_{e_j}]=0$ unless $\{e_1,\ldots,e_j\}$ is even. So we need that no
even set has at most $\zeta_0r$ elements.

An even set of $j$ triples touches at most $j/2$ variables of each group, and $j$ is even. Fix the positions of the
$j$ triples in the matchings and a set of $j/2$ variables in each group. The probability that all $j$
triples use only these variables is at most $(j/(2t))^{3j}$, since the triples of one matching choose their
variables without replacement. The expected number of even sets with $j$ elements is therefore at most
\[
 \binom{6t}j\binom t{j/2}^3\Big(\frac j{2t}\Big)^{3j}
 \le\Big(\frac{6et}j\Big)^j\Big(\frac{2et}j\Big)^{3j/2}\Big(\frac j{2t}\Big)^{3j}
 \le\Big(C\sqrt{\frac jt}\Big)^j .
\]
The sum over the even $j$ with $2\le j\le\zeta_0r$ tends to $0$ as $t\to\infty$ if $\zeta_0$ is small enough.

{\bf Part 2.} The planted assignment satisfies all constraints. Let $b$ be uniform. For a fixed $z$ the number of violated constraints is binomial
with parameters $r$ and $\frac12$. There are $2^{3t}=2^{r/2}$ assignments, so
\[
 \P\{\text{some $z$ violates at most $\omega r$ constraints}\}\le2^{r/2}\cdot2^{(H_2(\omega)-1)r}\le2^{-r/4},
\]
where $H_2$ is the binary entropy and $H_2(\frac1{32})<\frac14$.
\end{proof}

\subsection{The instance}\label{sec:inst-statement}

For points $x,z$ in a Euclidean space we use the score
\begin{equation}\label{eq:score}
 L_z(x)=|x|^2-|x-z|^2=2\langle x,z\rangle-|z|^2 .
\end{equation}
For a nonempty set $c$ the score corresponding to the actual cost is
$M_c(x)=\max_{z\in c}L_z(x)$. Then $f_c(x)=|x|^2-M_c(x)$.
In an upper bound on the score we allow the origin as a free extra center and use
\[
 L_c(x)=\max\{0,M_c(x)\},\qquad L_\varnothing(x)=0 .
\]
This convention will let us treat a region to which the learner sends no centers.

\begin{proposition}[The hard instance]\label{prop:instance}
There are absolute constants $K_0,C_1,R\ge1$ and $c_1,\delta>0$ such that the
following holds for every integer $K\ge K_0$. There are
\begin{itemize}
\item a constraint system $\mathcal T$ as in \cref{lem:parity} with $c_1K\log K\le r\le C_1K\log K$,
\item a finite family $(x_i)_{i\in\mathcal I}$ of points with $|x_i|\le R$ in dimension at most $C_1\log K$, with
weights $w_i>0$ of total mass between $c_1K$ and $C_1K$,
\item indices $(e,a,\pm)\in\mathcal I$ for $e\in\mathcal T$, $a\in\{\pm1\}^3$, whose points have a common norm and a common weight $w$ with $c_1K\le wr\le C_1K$,
\item numbers $\tau\in(0,1)$, $C_*\in[\frac12,2]$ and $U>0$,
\end{itemize}
with the two properties below. For $b\in\{\pm1\}^{\mathcal T}$ and $0\le\beta\le\frac14$ let $w_i^b=(1+\beta)w$ if
$i=(e,a,\pm)$ with $a_1a_2a_3=b_e$, and $w_i^b=w_i$ for all other $i$.
\begin{itemize}
\item {\bf Part 1.} For every finite set $c$ of centers, of any size, there is an assignment $z_c\in\{\pm1\}^{3t}$ that does not
depend on $b$ or $\beta$, such that for all $b$ and $\beta$
\[
 \sum_iw_i^bL_c(x_i)\le U+C_*(|c|-K)+\beta w\Big[8r\tau+2\delta\,\Sat_b(z_c)+\frac{\omega\delta}8r\Big].
\]
\item {\bf Part 2.} If all constraints of $b$ can be satisfied, there is a set $c$ of $K$ centers with
\[
 \sum_iw_i^b M_c(x_i)\ge U+\beta w\Big[8r\tau+2\delta r-\frac{\omega\delta}8r\Big].
\]
\end{itemize}
\end{proposition}

Part~1 bounds the score of every set of centers by the number of constraints that its assignment satisfies, and Part~2 says that
satisfying all of them is possible up to a small loss. The two bounds agree at $\beta=0$ for $K$ centers. Thus the perturbation can
be arbitrarily small without having to overcome any error in the unperturbed
optimum. The bound in Part~1 is affine in the number of centers, and its
slope $C_*$ will cancel when we sum over regions with a common budget.

The centers in Part~1 may lie in any Euclidean space that contains the points, since projecting them onto the span of the points does not decrease
the scores. Part~1 holds for all $b$ and $\beta$ with the same assignment. We always take $z_c$ to be the first such assignment in a fixed order, so that it is a measurable function of~$c$.

Let $Z=\sum_iw_i$. For every $b$ exactly $8r$ of the indices $(e,a,\pm)$ are tilted, so the total mass
\begin{equation}\label{eq:Zbeta}
 Z_\beta=Z+8\beta wr
\end{equation}
and the second moment $q_\beta=\sum_iw_i^b|x_i|^2$ are independent of $b$, the latter by the common norm of the tilted points. Let $\mu_b$ be the law on $\mathcal I$ with masses $w_i^b/Z_\beta$.

\subsection{Samples do not tell the two laws apart}

We compare two mixtures of product laws. The same hidden vector $b$ governs all observations in a sample. Let $\nu_0$ be a probability law, and let $(f_e)_{e\in\mathcal T}$ be functions with values in $\{-1,0,1\}$ and disjoint supports,
such that
\[
 \nu_0(f_e)=0,\qquad\nu_0(|f_e|)=p\qquad(e\in\mathcal T).
\]
For $0\leq\eps\leq\frac12$ let $\nu_b$ be the law with density $1+\eps\sum_eb_ef_e$ with respect to $\nu_0$. Let $\overline\nu^N_{\rm pl}$ and
$\overline\nu^N_{\rm un}$ be the laws of $N$ samples if first $b$ is drawn from the planted or the uniform law
and then $N$ independent samples are drawn from $\nu_b$.

\begin{lemma}[Indistinguishability]\label{lem:tv}
There is an absolute constant $c_3>0$ such that $N\eps^2p\le c_3$ implies
$\TV(\overline\nu^N_{\rm pl},\overline\nu^N_{\rm un})\le C2^{-\zeta_0r/2}.$
\end{lemma}

\begin{proof}
For $b,b'\in\{\pm1\}^{\mathcal T}$ the densities $g_b$ and $g_{b'}$ of $N$ samples with respect to $\nu_0^N$ satisfy
\[
 \int g_bg_{b'}\,d\nu_0^N=\Big(1+\eps^2p\sum_eb_eb'_e\Big)^N=\sum_{j=0}^N\binom Nj(\eps^2p)^j\sum_{e_1,\ldots,e_j}\ \prod_{i=1}^jb_{e_i}\ \prod_{i=1}^jb'_{e_i}.
\]
Let $h$ be the difference of the densities of $\overline\nu^N_{\rm pl}$ and $\overline\nu^N_{\rm un}$. Taking expectations over independent $b,b'$ gives
\[
 \int h^2\,d\nu_0^N=\sum_{j=0}^N\binom Nj(\eps^2p)^j\sum_{e_1,\ldots,e_j}\Big(\E_{\rm pl}\prod_ib_{e_i}-\E_{\rm un}\prod_ib_{e_i}\Big)^2 .
\]
Since $b_e^2=1$, a product with repeated indices equals a product over distinct ones. By \cref{lem:parity} the terms with
$j\le\zeta_0r$ vanish. In the others the square is at most $4$, and there are $r^j$ index tuples. Hence
\[
 \int h^2\,d\nu_0^N\le4\sum_{j>\zeta_0r}\Big(\frac{eN\eps^2pr}j\Big)^j\le4\sum_{j>\zeta_0r}\Big(\frac{ec_3}{\zeta_0}\Big)^j\le8\cdot2^{-\zeta_0r}
\]
for $c_3\le\zeta_0/(2e)$. The total variation distance is at most $\frac12(\int h^2d\nu_0^N)^{1/2}$.
\end{proof}

For the instance, let $\nu_0$ be the law on $\mathcal I$ in which all indices $(e,a,\pm)$ have weight
$(1+\frac\beta2)w$, with the same total mass $Z_\beta$. Let
\begin{equation}\label{eq:fe}
 f_e(e,a,\pm)=a_1a_2a_3,\qquad f_e=0\ \text{at all other indices},\qquad\eps=\frac\beta{2+\beta}.
\end{equation}
Then $\nu_b=\mu_b$, since $(1+\frac\beta2)(1\pm\eps)$ equals $1+\beta$ or $1$. Here
\begin{equation}\label{eq:p}
 p=\frac{16w(1+\beta/2)}{Z_\beta}\le\frac Cr .
\end{equation}

\subsection{The optimal cost in high dimension}\label{sec:value-high}

We construct the instance only for large $K$. For bounded $k$ two laws on $k+1$ points suffice.

\begin{lemma}[Bounded number of centers]\label{lem:bounded-k}
For every $k_0\ge3$ there is a constant $c>0$, depending only on $k_0$, such that for $3\le k\le k_0$, $d\ge1$ and $n\ge1$
\[
 \inf_{\widehat V}\sup_P\E|\widehat V-V_k(P)|\ge c\,n^{-1/2}.
\]
\end{lemma}

\begin{proof}
Choose $k+1$ points $x_0,\ldots,x_k$ in $B$ such that $|x_0-x_1|=c_4$ and all other distances
are at least $c_4^{1/2}$. Give $x_0$ the mass $a$, and each of the other points the mass $u=(1-a)/k$. We compare the two laws with
\[
 a=\frac1{2k}\qquad\text{and}\qquad a=\frac{1+\beta}{2k}.
\]
Some pair of points must share a center. The minimum cost of merging two points with masses $a$ and $u$ is
$\frac{au}{a+u}$ times their squared distance, attained at their weighted mean. If $c_4$ is small in terms of $k_0$,
the cheapest pair is therefore $x_0,x_1$. Giving every other point its own center attains this bound, so
\[
 V_k=c_4^2\,\frac{au}{a+u},\qquad
 \frac{d}{da}\,\frac{au}{a+u}=\frac{u^2-a^2/k}{(a+u)^2}>0\quad\text{at }a=\frac1{2k}.
\]
For small $\beta$ the two optimal costs thus differ by at least $c\beta$. The Kullback--Leibler divergence of the two laws is at most
$C\beta^2$ for each sample. For $\beta=c\,n^{-1/2}$ with a small constant $c$, Pinsker's inequality shows that no test based on $n$ samples
separates the two laws with small error probabilities. An estimator with expected error much smaller than $\beta$ would give such a test.
\end{proof}

\begin{proof}[Proof of Part~1 of \cref{thm:value}]
{\bf Upper bound.} The estimate $V_k(P_n)$ has error at most $\sup_c|(P_n-P)f_c|$, whose mean is at most
$C\sqrt{k\log k/n}$ by \cref{prop:uniform}. The error is also at most $4$, as $f_c\le4$ on $B$.

{\bf Lower bound.} We may increase $K_0$. For $3\le k<K_0$ the claimed bound is of order $n^{-1/2}$, and
\cref{lem:bounded-k} proves it. Let $k\ge K_0$ and $d\ge C_1\log k$. We use the instance with $K=k$, scaled by the factor
$1/R$ into the unit ball. The minimax error does not increase with $n$, so we may
assume $n\ge C r$. We choose
\[
 \beta=c\sqrt{\frac rn}\le\frac14
\]
such that $n\eps^2p\le c_3$, which is possible by~\eqref{eq:p}. We may even give the estimator the indices of the
sampled points, since the map from indices to points is fixed.

{\bf The gap.} Let $G_b=\max_{1\le |c|\le k}\sum_iw_i^b M_c(x_i)$ in the original coordinates.
Projecting centers onto the data ball can only help, so the optimal cost
after scaling is $(q_\beta-G_b)/(R^2Z_\beta)$. Here only $G_b$ depends on $b$. Put
\[
 A_\beta=U+8\beta wr\tau,\qquad H_\beta=2\beta w\delta r .
\]
Since $M_c\le L_c$, the two parts of \cref{prop:instance} give
\begin{align}
 \max_z\Sat_b(z)=r &\quad\Longrightarrow\quad G_b\ge A_\beta+\Big(1-\frac\omega{16}\Big)H_\beta,\label{eq:gap-planted}\\
 \max_z\Sat_b(z)\le(1-\omega)r &\quad\Longrightarrow\quad G_b\le A_\beta+\Big(1-\frac{15\omega}{16}\Big)H_\beta .\label{eq:gap-uniform}
\end{align}
The corresponding optimal costs are separated by a gap of
\[
 \frac{14\omega}{16}\cdot\frac{H_\beta}{R^2Z_\beta}\asymp\beta .
\]

{\bf The test.} By \cref{lem:parity}, a planted $b$ is always in the case~\eqref{eq:gap-planted}, and a uniform $b$ is in the case~\eqref{eq:gap-uniform}
except with probability at most $2^{-r/4}$. Let $a$ be the worst expected absolute error of the estimator. We compare the
estimate with the midpoint of the gap. By Markov's inequality the sum of the two error probabilities
of this test is at most $2^{-r/4}+Ca/\beta$. It is at least one minus the total variation distance in \cref{lem:tv}. Hence
\[
 \frac{Ca}\beta\ge1-2^{-r/4}-C2^{-\zeta_0r/2}\ge\frac12
\]
if $K_0$ is large, and $a\ge c\beta\ge c\sqrt{k\log k/n}$.
\end{proof}

\subsection{Tiling}\label{sec:tiling}

The statistical difficulty already appears when the learner has to decide
which of two locations deserves a second center. We record this argument
first. It handles the bounded parameters and shows why a common price
for centers is useful. The construction is a version of the one of Bartlett, Linder, and
Lugosi~\cite[Theorem~1]{bll98} that allows arbitrary remainders and randomized
estimators.

Let $k\ge3$ and write
\[
 k=3t+h,\quad 0\le h<3,\qquad Z=2t+h,\qquad s=\tfrac1{10}k^{-1/d}.
\]
Take $Z$ locations at mutual distances greater than $4s$ in the ball of radius $\frac12$. They exist, because a maximal
set of such locations has at least $(8s)^{-d}\ge k$ elements. Group $2t$ of them into $t$ pairs. At each
location of a pair put two points at the offsets $\pm se_1/2$. In each pair one location is \emph{heavy} and has the
mass $(1+a)/Z$, and the other one is \emph{light} and has the mass $(1-a)/Z$, where $0<a\le\frac12$. The mass is split evenly over the
two points. Each of the $h$ remaining locations is a single atom of mass $1/Z$. Call this law $P$.

For a set $c$ of centers and a location $o$, let $j_o$ be the number of centers within distance $2s$ of $o$, and let $F_o$ be the
contribution of $o$ to the cost $Pf_c$, multiplied by $4Z/s^2$. If every center has the price one, then two
centers are the best choice for a heavy location, and one center is the best choice for a light one.

\begin{lemma}[Cost and price at one location]\label{lem:pair-cost}
For every finite set $c$ of centers
\[
 F_o+j_o\ \ge\
 \begin{cases}
  2+a\ind_{\{j_o\ne2\}} & \text{if $o$ is heavy},\\
  2-a+a\ind_{\{j_o\ne1\}} & \text{if $o$ is light},\\
  1 & \text{if $o$ is a single atom}.
 \end{cases}
\]
\end{lemma}

\begin{proof}
A single atom with $j_o=0$ has $F_o\ge16$. Let $o$ be a location of mass $u/Z$ with two points, where $u=1\pm a$. A point that is served by a center at
distance more than $2s$ from $o$ has distance at least $\frac32s$ from it, and one center that serves both points does best at the midpoint. Hence
\[
 F_o\ge9u\quad(j_o=0),\qquad F_o\ge\min\Big(u,\frac92u\Big)=u\quad(j_o=1),\qquad F_o\ge0\quad(j_o\ge2).
\]
Add $j_o$ and insert $u=1+a$ or $u=1-a$ with $a\le\frac12$.
\end{proof}

\begin{lemma}[Two locations per bit]\label{lem:pair-lower}
For every $k\ge3$, $d\ge1$ and $n\ge k$,
$R(k,d,n)\ge c\,k^{-2/d}\sqrt{k/n}$.
\end{lemma}

\begin{proof}
Let independent fair bits decide which location of each pair is heavy.

{\bf Excess risk.} Let $c$ have at most $k$ centers. The locations have distances greater than $4s$, so $\sum_oj_o\le k$. If we use two centers at each heavy location and
one at every other location, all inequalities in \cref{lem:pair-cost} are equalities and $\sum_oj_o=k$. In every pair guess that the location with the larger number
$j_o$ is heavy, breaking ties by a fixed rule. If the guess is wrong, then $j_o\ne2$ at the heavy location or $j_o\ne1$ at the light one. Summing \cref{lem:pair-cost} over all locations gives
\[
 \Exc_P(c)\ge\frac{as^2}{4Z}\,\#\{\text{pairs with a wrong guess}\}.
\]

{\bf Wrong guesses.} Conditional on all other bits, flipping one bit changes the law of the sample by
a Kullback--Leibler divergence of
\[
 \frac{2na}Z\log\frac{1+a}{1-a}\le\frac{8na^2}Z .
\]
Let $a=c\sqrt{k/n}$ with $c$ small. By Pinsker's inequality every guess is wrong with probability at least $\frac14$, also for estimators that use an independent random
seed. The expected number of wrong guesses is at least $t/4$, and $t\asymp Z\asymp k$. Since the worst risk dominates
the average,
\[
 R(k,d,n)\ge\frac{as^2}{4Z}\cdot\frac t4\ge c\,k^{-2/d}\sqrt{\frac kn}.\qedhere
\]
\end{proof}

\paragraph{Many choices per center.}
Let $d_0$ be an absolute constant with $e^{d_0/C_1}\ge K_0+1$. We may
increase $K_0$ and then $d_0$ at the end. If $d<d_0$ or $k<K_0$, then
$\min(d,1+\log k)$ is bounded, so \cref{lem:pair-lower} and monotonicity
in $n$ give the lower bound of \cref{thm:main}. Let from now on
\[
 d\ge d_0,\qquad k\ge K_0,\qquad K=\min\big(k,\lfloor e^{d/C_1}\rfloor\big),\qquad N=\lfloor k/K\rfloor .
\]
Then $\log K\asymp\min(d,\log k)$, and the instance of \cref{prop:instance} for $K$ fits into $\R^d$.

\paragraph{The law.}
We place $N$ copies of the instance and fill up the remaining budget with single atoms.
Let $s=c_2N^{-1/d}$ with a small absolute constant $c_2$. Choose $N$ points $o_1,\ldots,o_N$ for the copies
and $k-NK<K$ further points, called \emph{atoms}, in the ball of radius $\frac12$ such that
all mutual distances exceed $4Rs$. This is possible, since a maximal set of points with these distances has at least
\[
 \Big(\frac1{8Rs}\Big)^d=N\Big(\frac1{8Rc_2}\Big)^d\ge N\big(2e^{1/C_1}\big)^d\ge2NK\ge N+K
\]
elements if $c_2$ is small. We also take $c_2\le1/(2R)$, so that everything stays in $B$. The copy $j$ consists of the points $o_j+sx_i$, $i\in\mathcal I$, with the weights $w_i^{b^{(j)}}$, where
$b^{(1)},\ldots,b^{(N)}\in\{\pm1\}^{\mathcal T}$. Each atom has weight $C_*/(4R^2)$. After division by the total mass
\begin{equation}\label{eq:Ztot}
 Z_{\rm tot}=NZ_\beta+(k-NK)\frac{C_*}{4R^2}\asymp NK\asymp k
\end{equation}
we obtain a law $P$ on the unit ball, where $b=(b^{(1)},\ldots,b^{(N)})$ is the unknown parameter.

\begin{lemma}[Excess risk of a set of centers]\label{lem:tile}
Suppose that all constraints of each $b^{(j)}$ can be satisfied. For every set $c$ of at most $k$ centers there are assignments
$z_c^{(1)},\ldots,z_c^{(N)}$, independent of $b$ and $\beta$, such that
\[
 \Exc_P(c)\ge\frac{s^2\beta w}{Z_{\rm tot}}\sum_{j=1}^N\Big[2\delta\big(r-\Sat_{b^{(j)}}(z_c^{(j)})\big)-\frac{\omega\delta}4r\Big].
\]
\end{lemma}

\begin{proof}
For $j\le N$ let $c^{(j)}=\{(z-o_j)/s:z\in c,\ |z-o_j|\le2Rs\}$ and $k_j=|c^{(j)}|$. For an atom $o$ let $k_o$ be the number of $z\in c$ with
$|z-o|\le2Rs$. As the mutual distances exceed $4Rs$, every center is counted at most once, and
\begin{equation}\label{eq:budget-tiles}
 \sum_{j}(k_j-K)+\sum_o(k_o-1)\le k-NK-(k-NK)=0 .
\end{equation}
Let $x=o_j+sx_i$. A center $z$ with $|z-o_j|>2Rs$ has distance at least $Rs\ge s|x_i|$ from $x$. Hence
\[
 \dist(x,c)^2\ge s^2\big(|x_i|^2-L_{c^{(j)}}(x_i)\big).
\]
An atom $o$ with $k_o=0$ has cost at least $4R^2s^2$, and after multiplication with its weight at least $C_*s^2$. Therefore its weighted cost is always at least $C_*s^2(1-k_o)$. Applying Part~1 of \cref{prop:instance} with
$z_c^{(j)}=z_{c^{(j)}}$ gives
\begin{align*}
 \frac{Z_{\rm tot}}{s^2}\,Pf_c
 &\ge\sum_j\Big(q_\beta-U-C_*(k_j-K)-\beta w\Big[8r\tau+2\delta\Sat_{b^{(j)}}(z_c^{(j)})+\frac{\omega\delta}8r\Big]\Big)+\sum_oC_*(1-k_o)\\
 &\ge\sum_j\Big(q_\beta-U-\beta w\Big[8r\tau+2\delta\Sat_{b^{(j)}}(z_c^{(j)})+\frac{\omega\delta}8r\Big]\Big),
\end{align*}
where the terms with $C_*$ together are nonnegative by~\eqref{eq:budget-tiles}. On the other hand, use the $K$ centers of Part~2 in every copy and one center at every atom. Projecting these centers onto $B$ does not increase the cost. This gives
\[
 \frac{Z_{\rm tot}}{s^2}\,V_k(P)\le\sum_j\Big(q_\beta-U-\beta w\Big[8r\tau+2\delta r-\frac{\omega\delta}8r\Big]\Big).
\]
Subtract the two bounds.
\end{proof}

\Cref{lem:tile} says nothing about a single copy, since a copy may profit from additional centers. Only the sum over all copies is a lower bound.

\paragraph{The assignments are far from satisfying.}
We draw $b^{(1)},\ldots,b^{(N)}$ independently from the planted law. We may assume $n\ge C\,NK\log K$, since the risk does not increase with $n$ and $NK\log K\asymp k\min(d,1+\log k)$. Let
\begin{equation}\label{eq:beta}
 \beta=c_5\sqrt{\frac{rN}n}\le\frac14
\end{equation}
with a small absolute constant $c_5$. Let $\widehat c$ be any estimator, and write $\widehat z^{(j)}=z^{(j)}_{\widehat c}$. We may reveal the index of each sample
point, that is, its copy $j$ and $i\in\mathcal I$, or the atom. This only helps the estimator.

\begin{lemma}[Recovery in one copy]\label{lem:onecopy}
For every $j$ and every estimator,
\[
 \P\{\Sat_{b^{(j)}}(\widehat z^{(j)})\ge(1-\tfrac\omega2)r\}\le e^{-r/512}
\]
if the constant $c_5$ in~\eqref{eq:beta} is sufficiently small.
\end{lemma}

\begin{proof}
Call this event $A$. We compare the joint law $\P$ of the signs, the sample and the
estimator's random seed with a law $\P_0$ under which the copy $j$ reveals nothing.
Under $\P_0$ the planted signs and the seed are as before, but in the copy $j$ every index
$(e,a,\pm)$ has the weight $(1+\beta/2)w$. All other weights are unchanged.
This preserves $Z_{\rm tot}$ and makes $\widehat z^{(j)}$ independent of $b^{(j)}$.

{\bf Chance agreement.}
Each triple meets at most $15$ other triples. Greedily selecting a triple
and discarding it and all its neighbors gives $m\ge r/16$ disjoint triples.
Their planted signs are independent fair signs. Under $\P_0$, conditional on
$\widehat z^{(j)}$, the number of errors among these triples is binomial
with parameters $m$ and $1/2$. On $A$ there are at most $\omega r/2=r/64\le m/4$
errors. By Hoeffding's inequality
\[
 \P_0(A)\le e^{-m/8}\le e^{-r/128}.
\]

{\bf The information in the sample.}
Let $D=d\P/d\P_0$. Conditional on all signs, the likelihood ratio of one
observation is $1+\eps\sum_e b^{(j)}_e f_e$, with $f_e$ from~\eqref{eq:fe}
extended by zero outside copy $j$. The supports are disjoint and each has
probability $p_j=16w(1+\beta/2)/Z_{\rm tot}\le C/(Nr)$ under $\P_0$. Thus
\[
 \E_0[D^2\mid b]=(1+\eps^2 r p_j)^n
 \le \exp(Cn\beta^2/N)=\exp(Cc_5^2r).
\]
Let $Cc_5^2\le\frac1{256}$. By the Cauchy--Schwarz inequality
\[
 \P(A)^2=\E_0[D\ind_A]^2\le\E_0[D^2]\,\P_0(A)\le e^{r/256}\,e^{-r/128}=e^{-r/256},
\]
uniformly in the number of copies.
\end{proof}

\begin{proof}[Proof of the lower bound in \cref{thm:main}]
We take $K_0$ so large that the probability in \cref{lem:onecopy} is at most $\frac12$ for all $K\ge K_0$. Then $\E[r-\Sat_{b^{(j)}}(\widehat z^{(j)})]\ge\frac\omega4r$ for every $j$.
By \cref{lem:tile},
\[
 \E\,\Exc_P(\widehat c)\ge\frac{s^2\beta w}{Z_{\rm tot}}\,N\Big[\frac{\omega\delta}2r-\frac{\omega\delta}4r\Big]
 \ge c\,s^2\beta .
\]
Here we used $wrN\asymp NK\asymp Z_{\rm tot}$. Finally $s^2\ge c\,N^{-2/d}\ge c\,k^{-2/d}$, and by~\eqref{eq:beta}
\[
 \beta=c_5\sqrt{\frac{rN}n}\ge c\sqrt{\frac{NK\log K}n}\ge c\sqrt{\frac{k\min(d,1+\log k)}n} .\qedhere
\]
\end{proof}

\section{Construction of the instance}\label{sec:instance}

In this section we prove \cref{prop:instance}. A center can choose the signs of a few constraints without regard to the
choices of the other centers. The construction has to make consistent choices worthwhile, and for this it has to achieve two
things at once. Any consistent assignment must have an optimal realization
before the tilt, and an arbitrary set of centers must pay for each conflict
it creates.

We first build a family of choices for a single center. The geometric
properties we need are collected in \cref{prop:code}. Its proof is the only
place where we use function fields. Starting from that proposition,
\cref{sec:matching} makes many choices simultaneously,
\cref{sec:records,sec:extras} turn them into weighted points, and
\cref{sec:prices} assigns the prices and bounds the loss of an arbitrary center.
\Cref{sec:proof-instance} combines these bounds.

\subsection{Points from a function field}\label{sec:code}

The first step is a finite family of vectors in which certain tuples, the \emph{edges},
have a mean that is closer to each of their members than to any other vector of the same role. We
collect the properties in a proposition. The rest of the construction uses only these properties.

Let $q$ be a prime power and let
\[
 \gamma=\frac{10^{-3}}{\log q},\qquad\theta=\frac12\Big(1-\frac1q\Big),\qquad\kappa=\frac1{q(q-1)},\qquad\chi=\frac{1+(q-1)\kappa}q .
\]
There will be $q$ \emph{anchor roles}, which are the elements $s\in\F_q$, and $\ell$ \emph{data roles}. For a data role $s$ and a label
$L\in\mathcal L$ there is one vector $X_s(L)$. For an anchor role there are two, $X_s(L)$ and $V_s(L)$. For a number
$\eta\in(0,1)$ put
\[
 Y_s(L)=\big(X_s(L),\sqrt\eta\,V_s(L)\big)\quad(s\in\F_q),\qquad\iota=\frac12-\frac1q+\eta\kappa .
\]

\begin{proposition}[Edges and their means]\label{prop:code}
There are a constant $q$ and arbitrarily large $m$, with bounded ratios between consecutive values, such that the following
objects exist. There are a finite set $\mathcal L$ with $e^{cm}\le|\mathcal L|\le q^m$, a set $\Sigma$ of $\ell=q\lfloor10^{-5}m/q\rfloor$ data roles, a set
$\mathcal E$ of edges, which are tuples $(L_s)_{s\in\F_q\cup\Sigma}$ of labels, vectors
\[
 X_s(L)=\big(X_{s,1}(L),\ldots,X_{s,m}(L)\big)\in(\R^q)^m,\qquad|X_{s,j}(L)|\le m^{-1/2},\qquad|X_s(L)|^2=2\theta,
\]
and unit vectors $V_s(L)\in\R^{Cm}$ for $s\in\F_q$. For every $0<\eta\leq\gamma/4$ there is a constant $b_*=b_*(\eta)>0$. The following hold.
\begin{itemize}
\item {\bf Property 1 (Incidence).} Every pair $(s,L)$ lies in the same number $D_0$ of edges, where $e^{m/10}\le D_0\le|\mathcal L|$.
Two different edges have at most one pair $(s,L)$ in common.
\item {\bf Property 2 (One role).} For $s\in\Sigma$ and $L\ne L'$ we have $-\frac1q\le\langle X_s(L),X_s(L')\rangle\le\theta-\frac8{10}\gamma$.
\item {\bf Property 3 (Anchors).} For different anchors $(s,L)\ne(s',L')$ we have $\langle Y_s(L),Y_{s'}(L')\rangle\le\iota$. We
call the pair \emph{good} if the inner product is larger than $\iota-b_*$. Two anchors of the same role are never good.
\item {\bf Property 4 (Good tuples).} Let $q$ anchors be pairwise good. Then there are vectors $P_0\in(\R^q)^m$ and $\overline V$ with
\[
 \frac1q\sum Y_s(L_s)=\big(P_0,\sqrt\eta\,\overline V\big),\qquad\theta-\frac\gamma{50}\le|P_0|^2\le\theta,\qquad|\overline V|^2=\chi .
\]
For each $s\in\Sigma$ at most one label, called the \emph{hit}, satisfies $\langle X_s(L),P_0\rangle=|P_0|^2$. All other labels satisfy
\[
 -\frac1q\le\langle X_s(L),P_0\rangle\le|P_0|^2-\frac7{10}\gamma .
\]
Moreover, there are vectors $X_s^*$, $s\in\Sigma$, with $|X_s^*|^2=2\theta$, $\frac1\ell\sum_sX_s^*=P_0$ and $\langle X_s^*,P_0\rangle=|P_0|^2$, where
$X_s^*=X_s(L)$ if $L$ is the hit of $s$.
\item {\bf Property 5 (Edges).} The $q$ anchors of an edge $(L_s)$ are pairwise good, with inner products equal to $\iota$. In this case $|P_0|^2=\theta$, and for every $s\in\Sigma$ the hit is the label $L_s$ of the edge.
\end{itemize}
\end{proposition}

\paragraph{How the construction works.}
Think of each label as a word of length $m$. We encode letters by centered
simplex vectors, so the inner product of two encoded words is their
fraction of agreements minus $1/q$. In an edge, all roles will agree on
exactly half the positions. On the others the letters will average to
zero after encoding. This explains both the value of $\theta$ and the
form of the mean $P_0$.

An edge will have labels of the form $L_s=a_0+sa$. Agreement between two
roles is then determined by the zeros of a function associated with the
shift $a$. We need exponentially many shifts with exactly $m/2$ zeros,
but no shift with more. Moreover, almost maximal pairwise agreement must
force a whole tuple of anchors to use a single shift. The first requirement
leads to the choice of a divisor, the second to the filter below.

\paragraph{The function field.}
Let $q=b^2$ for a prime power $b$ so large that $\frac1{b-1}\le\frac\gamma{1000}$. Garcia and Stichtenoth~\cite{gs96} constructed a tower of
function fields over $\F_q$ with many rational places. We use it in the form of~\cite[Section~6.1]{gx12}. For every $j\ge2$ there is a function field with full constant field $\F_q$ and
with $m+1$ different rational places $T_1,\ldots,T_m,O$, where
\[
 m=(b-1)b^j,\qquad\text{genus}\quad g\le b^j\le\frac{\gamma m}{1000} .
\]
The number $m$ is even. For a divisor $D$ let $\mathcal L(D)$ be the space of functions $f$ with $f=0$ or $(f)+D\ge0$. All divisors in this section are sums of rational places. By the Riemann--Roch theorem~\cite[Section~1.5]{stich09},
see also~\cite[Sections~2.4--2.7]{hvp98},
\begin{equation}\label{eq:rr}
 \dim\mathcal L(D)\le\max(0,\deg D+1),\qquad\dim\mathcal L(D)=\deg D+1-g\quad\text{if }\deg D>2g-2 .
\end{equation}
Let $f_0=\lfloor\gamma m/10\rfloor$. We write $\mathcal L_i=\mathcal L(G-i f_0O)$ for a divisor $G$ of degree $\frac m2$ that is chosen next, and
$\mathcal S=\mathcal L(f_0O)$. We have $f_0>2g$ for large $m$.

\paragraph{Functions with exactly $m/2$ zeros.}
For $S\subset\{1,\ldots,m\}$ let $T_S=\sum_{j\in S}T_j$. The number of divisor classes of degree $\frac m2$ equals the class number, which is at most
$(1+\sqrt q)^{2g}$ by the Hasse--Weil theorem~\cite[Chapter~5]{stich09}. So there is a set $S_0$ of size $\frac m2$ such that at least $\binom m{m/2}(1+\sqrt q)^{-2g}$ sets $S$ of the
same size satisfy $T_S\sim T_{S_0}$. Put $G=T_{S_0}$. For each of these sets let $F_S$ be a function with
\begin{equation}\label{eq:FS}
 (F_S)=T_S-G .
\end{equation}
Then $F_S\in\mathcal L(G)$, and $F_S$ has neither a zero nor a pole at $O$.

To evaluate a function of $\mathcal L(G+iO)$ at $T_j$ we fix a local parameter $\pi_j$ at $T_j$ and put
\[
 E_j(f)=\big(\pi_j^{\,G(T_j)}f\big)(T_j)\in\F_q,
\]
where $G(T_j)\in\{0,1\}$ is the coefficient of $T_j$ in $G$. This is linear in $f$, and $E_j(\sigma f)=\sigma(T_j)E_j(f)$ for functions $\sigma$ that are regular at $T_j$. If
$f\ne0$ belongs to $\mathcal L(G-iO)$, where $i$ is an integer, and $E_j(f)=0$ for all $j\in S$, then $f\in\mathcal L(G-iO-T_S)$. Hence
\begin{equation}\label{eq:zeros}
 \#\{j:E_j(f)=0\}\le\frac m2-i\qquad(0\ne f\in\mathcal L(G-iO)) .
\end{equation}

\paragraph{Labels and shifts.}
The quotient $\mathcal L(G)/\mathcal L_{10}$ has dimension at most $10f_0\le\gamma m$. Hence some coset of $\mathcal L_{10}$ contains a large part of the
functions $F_S$. Fix one function $t_0=F_S$ in this coset, and let $\mathcal A\subset\mathcal L_{10}$ be the set of all $a$ for which $t_0+a$ is another function $F_{S'}$ of the coset, or $t_0$ itself. For large $m$
\begin{equation}\label{eq:A}
 |\mathcal A|\ge\binom m{m/2}(1+\sqrt q)^{-2g}q^{-\gamma m}\ge e^{0.69m},
\end{equation}
since $\gamma\log q=10^{-3}$. For $a\in\mathcal A$ exactly $\frac m2$ of the values $E_j(t_0+a)$ are zero. The labels are
\[
 \mathcal L=\mathcal L_9\supset\mathcal L_{10}.
\]
Let $a\in\mathcal L_9$. As $a$ vanishes at $O$ and $t_0$ does not, $t_0+a\ne0$. By~\eqref{eq:zeros} at most $\frac m2$ of the values $E_j(t_0+a)$ are
zero. We call $a$ a \emph{near shift} if at least $\frac m2-\frac{\gamma m}{100}$ of them are zero. By~\eqref{eq:rr}, at most $q^{\gamma m/100+1}$ functions $t_0+a$ vanish on a given set of
$\lceil\frac m2-\frac{\gamma m}{100}\rceil$ places. So the number of near shifts is at most
\begin{equation}\label{eq:near}
 2^mq^{\gamma m/100+1}\le e^{0.695m} .
\end{equation}

\paragraph{A filter.}
A tuple of anchors should be good only if it comes from a single shift. The shifts of a tuple are related by affine
combinations, so it suffices to select shifts among which no three lie on a line. A parabola has this property. We select the shifts that a random affine map sends to a parabola, and the map
will be injective on the near shifts. Let $l=\lfloor0.29\,m/\log q\rfloor$ and
\[
 \mathcal W=\mathcal L(lO)\times\mathcal L(2lO),\qquad\Gamma_0=\{(v,v^2):v\in\mathcal L(lO)\}\subset\mathcal W .
\]

\begin{lemma}[Filter]\label{lem:filter}
For large $m$ there is an affine $\F_q$-linear map $\pi:\mathcal L_9\to\mathcal W$ such that the set $\mathcal N$ of near shifts $a$ with $\pi(a)\in\Gamma_0$
contains no three different points of an affine line, and
$\mathcal H=\{a\in\mathcal A:\pi(a)\in\Gamma_0\}$ has at least $e^{m/10}$ elements.
\end{lemma}

\begin{proof}
An affine line through two different points $(v,v^2)$ and $(v',v'^2)$ of $\Gamma_0$ contains no third point of $\Gamma_0$, because for $\alpha\in\F_q$
\[
 (1-\alpha)v^2+\alpha v'^2-\big((1-\alpha)v+\alpha v'\big)^2=\alpha(1-\alpha)(v-v')^2\ne0\qquad(\alpha\ne0,1).
\]
Let $\pi$ be a uniformly random affine map. The images of two different points are independent and uniform in $\mathcal W$. By~\eqref{eq:rr} and $g\log q\le10^{-6}m$,
\[
 0.289\,m\le\log|\Gamma_0|\le0.291\,m,\qquad0.869\,m\le\log|\mathcal W|\le0.871\,m .
\]
By~\eqref{eq:near} the expected number of pairs of near shifts with the same image in $\Gamma_0$ is at most
\[
 e^{(2\cdot0.695+0.291-2\cdot0.869)m}=o(1).
\]
The size of $\mathcal H$ has expectation at least $e^{(0.69+0.289-0.871)m}=e^{0.108m}$ and a variance that is at most its expectation. So there is a map $\pi$ that is injective on
$\mathcal N$ and has $|\mathcal H|\ge e^{m/10}$. For such a $\pi$, three different points of $\mathcal N$ on a line would have three different images on a line in $\Gamma_0$.
\end{proof}

\paragraph{Roles, edges and vectors.}
The anchor roles are the constant functions $s\in\F_q$. The set $\Sigma$ of data roles consists of $\ell$ nonconstant functions in $\mathcal S$. It is a union of cosets of the constants, so for each $j$ the
values $s(T_j)$, $s\in\Sigma$, are equally distributed on $\F_q$. There are enough cosets, since $\dim\mathcal S\ge f_0+1-g$. The edges are the tuples
\begin{equation}\label{eq:edge}
 L_s=a_0+s\,a\qquad(s\in\F_q\cup\Sigma),\qquad a_0\in\mathcal L_9,\ a\in\mathcal H .
\end{equation}
Here $sa\in\mathcal L_9$, because $\mathcal S\cdot\mathcal L_{10}\subset\mathcal L_9$. For $x\in\F_q$ let $\mathbf e_x\in\R^{\F_q}$ be the unit vector of $x$ and $\bar{\mathbf e}_x=\mathbf e_x-\frac1q\mathbf 1$. The vectors are
\begin{equation}\label{eq:X}
 X_{s,j}(L)=\frac1{\sqrt m}\,\bar{\mathbf e}_{x},\qquad x=E_j(L)+s(T_j)E_j(t_0).
\end{equation}
Thus $\langle X_s(L),X_{s'}(L')\rangle$ is the fraction of positions $j$ at which the two symbols agree, minus $\frac1q$. In an edge the symbol at the position $j$ is
\begin{equation}\label{eq:symbol}
 E_j(a_0)+s(T_j)\,E_j(t_0+a).
\end{equation}
At the zeros of $E_j(t_0+a)$ all roles have the same symbol, and at the other positions the $q$ anchors have $q$ different symbols.

\begin{lemma}[Private vectors]\label{lem:private}
There are unit vectors $V_s(L)\in\R^{Cm}$, $s\in\F_q$, $L\in\mathcal L$, such that for $s\ne s'$ and $a=\frac{L'-L}{s'-s}$
\[
 \langle V_s(L),V_{s'}(L')\rangle=\kappa\ \text{ if }\pi(a)\in\Gamma_0,\qquad
 \langle V_s(L),V_{s'}(L')\rangle\le\frac\kappa2\ \text{ otherwise}.
\]
\end{lemma}

\begin{proof}
Use a separate block of coordinates for each unordered pair $\{s,s'\}$ of roles, and let $V_s(L)$ be $\frac1{\sqrt{q-1}}$ times the concatenation of unit vectors in the $q-1$
blocks that contain $s$. We describe the block of $\{s,s'\}$. Write $\pi=(\pi_1,\pi_2)$. Then $\pi(a)\in\Gamma_0$ means that $\pi_2(a)-\pi_1(a)^2\in\mathcal L(2lO)$ is zero, that is, that it vanishes at all $T_j$. If it is not zero,
it vanishes at no more than $2l$ of them.

Write $\pi(v)=Av+b_0$. At $T_j$ the value of $\pi(a)$ is determined by
$\sigma=(AL)(T_j)$ and $\sigma'=(AL')(T_j)$ in $\F_q^2$, since
\[
 \pi(a)(T_j)=\frac{\sigma'-\sigma}{s'-s}+b_0(T_j).
\]
Let $B_j(\sigma,\sigma')$ be $+1$ if the displayed pair lies on the
parabola and $-1$ otherwise. For a fixed ordering of the two roles,
give the first role the vector $\mathbf e_\sigma/\sqrt m$ at position
$j$ and the second the vector
$(B_j(u,\sigma'))_{u\in\F_q^2}/(q\sqrt m)$. Each concatenation over
$j$ has norm one. The inner product in this block is
\[
 \frac1{qm}\sum_j B_j(\sigma_j,\sigma'_j)
 \begin{cases}
 =1/q & \text{if }\pi(a)\in\Gamma_0,\\
 \le (4l/m-1)/q<0 & \text{otherwise}.
 \end{cases}
\]
Only this block is common to the two roles. Its contribution to the final
inner product is multiplied by $1/(q-1)$, giving the claim.
\end{proof}

\begin{lemma}[Good tuples come from one shift]\label{lem:oneshift}
Let $L_s$, $s\in\F_q$, be labels such that $\frac{L_{s'}-L_s}{s'-s}\in\mathcal N$ for all $s\ne s'$. Then there is an $a\in\mathcal N$ with $L_s=L_0+sa$ for all $s\in\F_q$.
\end{lemma}

\begin{proof}
Let $a_{ss'}=\frac{L_{s'}-L_s}{s'-s}$. For three different roles
\[
 a_{ss''}=\frac{s'-s}{s''-s}\,a_{ss'}+\frac{s''-s'}{s''-s}\,a_{s's''} .
\]
The coefficients have the sum one and are different from $0$ and $1$. So the three shifts are equal, or they are three different points of an affine line, which \cref{lem:filter} excludes. Hence all $a_{ss'}$ are equal.
\end{proof}

\begin{proof}[Proof of \cref{prop:code}]
{\bf Sizes and Property 1.} The degree of $G-9f_0O$ is between $\frac m2-\gamma m$ and $\frac m2$, so $e^{cm}\le|\mathcal L|\le q^m$ by~\eqref{eq:rr}. Given $(s,L)$ and $a\in\mathcal H$ there is exactly one $a_0=L-sa$. So $D_0=|\mathcal H|$. Two pairs with
roles $s\ne s'$ determine $a$ by $(s'-s)a=L'-L$, and then $a_0$. Two pairs with the same role lie on no common edge.

{\bf Property 2.} The symbols of $X_s(L)$ and $X_s(L')$ agree at $j$ if and only if $E_j(L-L')=0$. By~\eqref{eq:zeros} this happens at most $\frac m2-9f_0$ times, and $9f_0\ge\frac9{10}\gamma m-9$. So the inner product is at most
$\frac12-\frac9{10}\gamma+\frac9m-\frac1q\le\theta-\frac8{10}\gamma$.

{\bf Property 3.} Let $s\ne s'$ be anchor roles and $a=\frac{L'-L}{s'-s}\in\mathcal L_9$. The symbols agree at $j$ if and only if
\[
 E_j(L)+s E_j(t_0)=E_j(L')+s'E_j(t_0)\quad\Longleftrightarrow\quad E_j(t_0+a)=0 .
\]
This holds for at most $\frac m2$ positions, and if $a$ is not a near shift, for at most $\frac m2-\frac{\gamma m}{100}$. With \cref{lem:private},
\[
 \langle Y_s(L),Y_{s'}(L')\rangle\le\frac12-\frac1q+\eta\kappa-\min\Big(\frac\gamma{100},\frac{\eta\kappa}2\Big)\,\ind\{a\notin\mathcal N\}.
\]
For equal roles the computation for Property~2 gives at most $\frac12-\frac1q-\frac8{10}\gamma+\eta\le\iota-\frac\gamma2$. So Property~3 holds with $b_*=\min(\frac\gamma{100},\frac{\eta\kappa}2)$, and a pair of anchors with different roles can be good only if $a\in\mathcal N$.

{\bf Property 4, the mean of the anchors.} Let $q$ anchors be pairwise good. Their roles are different, so there is one label $L_s$ for each $s\in\F_q$, and the shifts belong to $\mathcal N$. By \cref{lem:oneshift} we have $L_s=a_0+sa$ with $a_0=L_0$ and $a\in\mathcal N$.

Let $\mathcal Z$ be the set of zeros of $E_j(t_0+a)$, and $\varrho=|\mathcal Z|/m\in[\frac12-\frac\gamma{100},\frac12]$. By~\eqref{eq:symbol} the mean of the anchors has the main part
\begin{equation}\label{eq:P0}
 P_{0,j}=\frac1{\sqrt m}\,\bar{\mathbf e}_{E_j(a_0)}\quad(j\in\mathcal Z),\qquad P_{0,j}=0\quad(j\notin\mathcal Z),\qquad|P_0|^2=\varrho\Big(1-\frac1q\Big)=2\varrho\theta .
\end{equation}
The private parts have mutual inner products $\kappa$, since $\pi(a)\in\Gamma_0$, so $|\overline V|^2=\frac{q+q(q-1)\kappa}{q^2}=\chi$.

{\bf Property 4, the data roles.} Let $s\in\Sigma$. For $j\in\mathcal Z$ we have $E_j(t_0)=-E_j(a)$. So the symbol of $X_s(L)$ is $E_j(a_0)$ if and only if $E_j(L-a_0-sa)=0$. The function $L-a_0-sa$ belongs to $\mathcal L_8$. If it is zero, then $L$ is the hit and $\langle X_s(L),P_0\rangle=|P_0|^2$. Otherwise it has at most
$\frac m2-8f_0$ zeros, and
\[
 \langle X_s(L),P_0\rangle\le\frac12-\frac8{10}\gamma+\frac8m-\frac\varrho q\le\varrho-\frac\varrho q+\frac\gamma{100}-\frac8{10}\gamma+\frac8m\le|P_0|^2-\frac7{10}\gamma .
\]
The lower bound $-\frac1q$ is clear.

{\bf Property 4, the vectors $X_s^*$.} Let $X_s^*$ be defined by~\eqref{eq:X} with the symbols~\eqref{eq:symbol}. Every symbol has the same norm, so $|X_s^*|^2=2\theta$. If $s$ has a hit $L=a_0+sa$, this is $X_s(L)$. On $\mathcal Z$ the vectors $X^*_s$ agree with $P_0$. At a position $j\notin\mathcal Z$ the
symbols~\eqref{eq:symbol} are equally distributed on $\F_q$ as $s$ runs through $\Sigma$, so the mean of the $X_{s,j}^*$ is $0$. Therefore $\frac1\ell\sum_sX_s^*=P_0$.

{\bf Property 5.} In an edge $a\in\mathcal H\subset\mathcal A$, so $\varrho=\frac12$ and $\pi(a)\in\Gamma_0$. All inequalities above for the anchors are then equalities. For $s\in\Sigma$ the label $L_s=a_0+sa\in\mathcal L$ is the hit.
\end{proof}

\subsection{Matchings with many different unions}\label{sec:matching}

So far each center can make $\ell$ choices. We now show that $\Theta(K)$ centers can make their choices almost independently. This
is a statement about hypergraphs. A \emph{linear} hypergraph is one in which two different edges share at most one vertex.

\begin{lemma}[Matchings among random vertices]\label{lem:nibble}
Let $\eps>0$ be fixed. Consider a linear hypergraph whose vertices are divided into $p$ parts of size $M$, such that every edge has one vertex in each part and every vertex lies in exactly
$D$ edges, where $M^{\eps}\le D\le M$ and $p\le\frac1{100}\log D$. Mark every vertex independently with probability $\frac12$. With probability $1-o(1)$ as $M\to\infty$
there is a matching of $\lfloor M/100\rfloor$ edges that consist of marked vertices.
\end{lemma}

We find the matching greedily and show that all degrees stay close to a deterministic curve. First we fix the marking. Let
\[
 D'=D2^{-(p-1)}\ge D^{0.99}.
\]
Given that $v$ is marked, the number of edges through $v$ with only marked vertices is binomial with mean $D'$, because the edges through $v$ are disjoint outside $v$. By Chernoff's bound, with probability $1-o(1)$ all these degrees
differ from $D'$ by at most $D'^{2/3}$, and the total number of marked vertices is $pM'$ with $0.49M\le M'\le0.51M$. We fix such a marking and consider only marked vertices and their edges.

\paragraph{The process.}
Repeatedly choose a uniformly random remaining edge and delete its vertices. After $i$ steps let $D_v(i)$ be the degree of a remaining vertex $v$, and let
\[
 M_i=M'-i,\qquad D_i=D'\Big(\frac{M_i}{M'}\Big)^{p-1},\qquad B_i=\max_v|D_v(i)-D_i| .
\]
We stop after $\lfloor M/100\rfloor$ steps, or earlier if $B_i>D_i/2$. Let $X_v$ be the number of edges through $v$ that are destroyed in the step $i+1$, if $v$ itself is not deleted,
and $X_v=0$ otherwise.

\begin{lemma}[One step of the process]\label{lem:drift}
Suppose that the process has not stopped after $i<\lfloor M/100\rfloor$ steps. For every remaining vertex $v$ we have $0\le X_v\le p$ and
\begin{equation}\label{eq:drift}
 \Big|\E[X_v\mid\text{past}]-(D_i-D_{i+1})\Big|\le\frac{20p(B_i+1)}M+\frac{3p^2D'}{M^2},\qquad\E[X_v\mid\text{past}]\le\frac{10pD'}M .
\end{equation}
\end{lemma}

\begin{proof}
If $v$ survives, then by linearity the chosen edge meets each edge through $v$ in at most one vertex, and each chosen vertex destroys at most one edge through $v$. So $0\le X_v\le p$.

Let $\overline D_i$ be the average degree of the remaining vertices. There are $M_i\overline D_i$ remaining edges, since each of them has $p$ vertices and $pM_i$ vertices remain. Hence
\[
 \E[X_v\mid\text{past}]=\frac1{M_i}\sum_{e\ni v}\ \sum_{u\in e\setminus\{v\}}\frac{D_u(i)-1}{\overline D_i}.
\]
All degrees and their average differ from $D_i$ by at most $B_i\le D_i/2$, and $M_i\ge0.48M$. So each of the ratios on the right is at most $3$ and differs from $1$ by at most $(4B_i+2)/D_i$.
If all of them are replaced by $1$, the right side becomes $(p-1)D_v(i)/M_i$. On the other hand
\[
 \Big|(D_i-D_{i+1})-\frac{(p-1)D_i}{M_i}\Big|=D_i\Big|1-\Big(1-\frac1{M_i}\Big)^{p-1}-\frac{p-1}{M_i}\Big|\le\frac{p^2D_i}{2M_i^2} .
\]
With $D_v(i)\le\frac32D_i$ and $D_i\le D'$ these three estimates give~\eqref{eq:drift}.
\end{proof}

\begin{proof}[Proof of \cref{lem:nibble}]
It suffices to show that with probability $1-o(1)$ the process does not stop early. For each $v$ set $X_v=0$ in all steps after its
deletion or after the process stops. This uses only the past.

{\bf Concentration.} By \cref{lem:drift} the centered variables $X_v-\E[X_v\mid\text{past}]$ are at most $p$ in absolute value, and the sum of their conditional variances over all steps is at most
\[
 \frac M{100}\cdot p\cdot\frac{10pD'}M\le p^2D'.
\]
By Freedman's inequality~\cite{freedman75} the
probability that a partial sum exceeds $D'^{2/3}$ in absolute value is at most $2\exp(-cD'^{1/3}/p^2)$. We take the union over the at most $pM$ vertices. Since $D'\ge M^{0.99\eps}$ and $p=O(\log M)$, with probability $1-o(1)$ all partial sums for all $v$ are at most $D'^{2/3}$.

{\bf The degrees.} For every vertex still present after $i$ steps, the sum of its first $i$
decrements is exactly $D_v(0)-D_v(i)$. On the event above, summing~\eqref{eq:drift}
up to and including the stopping step gives
\[
 B_i\le2D'^{2/3}+p+3p^2+\frac{20p}M\sum_{i'<i}B_{i'} .
\]
For large $M$ this recursion implies
\[
 B_i\le3D'^{2/3}e^{20pi/M}\le3D'^{2/3}e^{p/5} .
\]
On the other hand $D_i\ge D'e^{-p/20}$ for $i\le M/100$. As $p\le\frac1{99}\log D'$, we obtain $B_i<D_i/2$ for large $M$, and the process does not stop early.
\end{proof}

A random half of the vertices thus contains a large matching, so the matchings cover very many different sets of vertices.
A set $\mathcal U$ of vertices is \emph{shattered} by a family of sets if every subset of $\mathcal U$ is the intersection of $\mathcal U$ with a member of the family.

\begin{lemma}[Flexible selections]\label{lem:shatter}
In the situation of \cref{lem:nibble} suppose that $q$ of the parts are called anchor parts and the other $\ell=p-q$ parts data parts, where $q$ is fixed and $\ell\to\infty$. Let $0.008M\le h\le0.01M$. Then one can choose $h$ vertices in each anchor part such that the following holds. Consider all matchings of $h$ edges that cover exactly these anchors. The sets of data vertices that they cover shatter a set of at least $c\,\ell M$ vertices.
\end{lemma}

\begin{proof}
Call a set of data vertices a \emph{union} if it is the set of data vertices of a matching of $h$ edges. It has $\ell h$ elements. By \cref{lem:nibble} a random set of marked vertices contains a union with probability $1-o(1)$. A given union is marked with
probability $2^{-\ell h}$, so there are at least $\frac12\,2^{\ell h}$ unions. Choose one matching for each. There are at most $2^{qM}$ choices for its anchors, so for one choice there are at least
\[
 \tfrac12\,2^{\ell h-qM}\ge2^{0.007\,\ell M}
\]
unions for large $\ell$. By the Sauer--Shelah lemma~\cite{sauer72,shelah72}, a family of subsets of a set of $\ell M$ elements that shatters no set of size $c\ell M$ has at most $2^{H_2(c)\ell M}$ members. For a small constant $c$ this is a contradiction.
\end{proof}

\subsection{Addresses and records}\label{sec:records}

Let $K$ be large. Let $m$ be the largest value in \cref{prop:code} with $|\mathcal L|\le K^{1/4}$. Then $m\asymp\ell\asymp\log K$. We take $\lceil100K/|\mathcal L|\rceil$ copies of the structure of \cref{prop:code}, called \emph{blocks}. In each role there are then
\[
 M=\Big\lceil\frac{100K}{|\mathcal L|}\Big\rceil\,|\mathcal L|\in[100K,101K]
\]
pairs of a block and a label.

An \emph{address} is a triple $i=(s,\mathfrak b,L)$ of a data role $s\in\Sigma$, a block $\mathfrak b$ and a label $L$. There are $\ell M$ addresses.

We place the blocks in space such that vectors of different blocks are nearly orthogonal. To each block $\mathfrak b$ we assign
a word $\lambda_1(\mathfrak b),\ldots,\lambda_m(\mathfrak b)$ over a finite alphabet such that the words of two blocks agree in at most $\frac{\gamma m}{1000}$ positions. Random words over a large constant alphabet have this property, since $\log K=O(m)$. We also assign to it
signs $\varsigma_1(\mathfrak b),\ldots,\varsigma_m(\mathfrak b)\in\{\pm1\}$, which we fix
in \cref{lem:colors}. In the block $\mathfrak b$ the vector $X_s(L)$ is replaced by
\[
 \sum_{j=1}^m\varsigma_j(\mathfrak b)\,X_{s,j}(L)\otimes\mathbf e_{j,\lambda_j(\mathfrak b)} ,
\]
where the $\mathbf e_{j,\lambda}$ are orthonormal vectors, one for each position and letter. This applies to addresses and to anchors, and we write $X_i$ for the resulting vector of the address $i$. The dimension is still $O(m)$. Inner products within a block do
not change, and
\begin{equation}\label{eq:cross}
 |\langle X,X'\rangle|\le\frac\gamma{1000}\qquad\text{for vectors $X,X'$ of different blocks,}
\end{equation}
since each common position contributes at most $\frac1m$. The private vectors of the anchors remain as they are. For $\eta\le\gamma/4$ two anchors in different blocks have inner product at most $\frac\gamma{1000}+\eta\le\iota-b_*$, so they are not good.

\paragraph{Matchings.}
The pairs of a role and a labeled block form the vertices of a hypergraph whose edges are the edges of all blocks. It satisfies the hypotheses of \cref{lem:shatter} by Property~1, because $q+\ell\le10^{-3}m\le\frac1{100}\log D_0$ for large $m$ and $M\le101K\le D_0^{C}$. Let
\begin{equation}\label{eq:gh}
 J=257,\qquad S=4000J,\qquad g=\Big\lceil\frac{2JM}S\Big\rceil,\qquad h=K-2g .
\end{equation}
Then $2g\approx K/10$ and $0.008M\le h\le0.01M$. Therefore \cref{lem:shatter} gives a set $\mathcal Q$ of $qh$ anchors and a set $\mathcal U$ of at least $c\,\ell M$ addresses such that every subset of $\mathcal U$ is realized by a matching of $h$ edges that covers exactly the anchors $\mathcal Q$. Here a subset is realized if it consists
of the addresses in $\mathcal U$ that the matching covers. Only
the anchors in $\mathcal Q$ will be used.

\paragraph{The conflict graph.}
Let $t=\lfloor c'\ell M\rfloor$ for a small constant $c'$, and let $\mathcal T$ be the constraint system of \cref{lem:parity} with $r=6t$ triples. The vertices of the \emph{conflict graph} are the $8r$ pairs $(e,a)$ with $e\in\mathcal T$ and $a\in\{\pm1\}^3$, which stand for local assignments. Two
vertices are adjacent if they belong to the same triple, or if their triples share a variable to which they assign different signs. A vertex is adjacent to the seven others on the same triple.
Each of its three variables occurs in five further triples, and exactly
four assignments on each of those give that variable the opposite sign.
Thus the maximum degree is at most $7+3\cdot5\cdot4=67<128$. An independent set contains at most one local assignment for each
triple, and all its members are restrictions of one assignment $z\in\{\pm1\}^{3t}$.

\begin{lemma}[Placing the local assignments]\label{lem:place}
There is an injective map from the vertices of the conflict graph to $\mathcal U$ such that adjacent vertices lie in different blocks and different edges of the graph correspond to different pairs of blocks.
\end{lemma}

\begin{proof}
Choose the images one after another. We ensure in addition that two vertices with a common neighbor lie in different blocks. For a new vertex $v$ we exclude the blocks of the vertices at distance at most two from $v$. For each neighbor $v'$ of $v$ that is already
placed we also exclude all blocks that are joined with the block of $v'$ by an earlier edge. A block contains $\ell|\mathcal L|$ addresses, so altogether $O(\ell|\mathcal L|)$ blocks and $O(\ell^2|\mathcal L|^2)=o(K)$ addresses are excluded. At most $8r\le\frac12|\mathcal U|$ addresses are already used, if $c'$ is small. Hence
a choice is always possible.
\end{proof}

We identify the vertices $(e,a)$ with their addresses.

\paragraph{Records.}
Recall the shared vector in \cref{fig:conflict}(b). We need that vector to
appear in both lists without changing the mean of either list.
Every address $i$ takes part in $J$ \emph{records}, which are vectors in the span of the $X_i$.
\begin{itemize}
\item {\bf Bonus record.} One record $X_i$.
\item {\bf Conflict records.} For each edge $\{i,i'\}$ of the conflict graph the three records $X_i+X_{i'}$, $X_i-X_{i'}$ and $X_{i'}-X_i$. The first belongs to both $i$ and $i'$, the second to $i$ and the third to $i'$.
\item {\bf Neutral records.} Further records $X_i$, namely two for every edge that is missing to the degree $128$.
\end{itemize}
Thus each address has exactly $J=1+2\cdot128$ records, and their sum is $JX_i$. If $i$ and $i'$ are adjacent, the record $X_i+X_{i'}$ belongs to both, and this is the only case in which two addresses share a record. All records have norm at most $2$. Their number is between $\frac12J\ell M$ and $J\ell M$.

\subsection{Extra coordinates and pins}\label{sec:extras}

If a center does not serve a record as part of an edge, the record should have a fallback whose cost does not depend on which other records use it. For this purpose we divide the records into colors and add coordinates.

\begin{lemma}[Colors]\label{lem:colors}
The records can be divided into $g$ colors of at most $S\ell$ records, such that every block occurs in at most one record of each color. The signs of the blocks can be chosen such that for every color the matrix with the records as rows has operator norm at most an absolute constant $K_1$.
\end{lemma}

\begin{proof}
Assign the records greedily. At most $J\ell M/(S\ell)\le g/2$ colors are full. A record involves at most two blocks, and a block occurs in at most $C\ell|\mathcal L|$ records, so at most $C\ell|\mathcal L|=o(K)$ further colors are forbidden. A free color remains.

Choose all signs independently and uniformly. Consider a color with records $Y_1,Y_2,\ldots$, a unit vector $\alpha$ of coefficients and a unit vector $v$. All blocks that occur are different. So $\langle v,\sum_\nu\alpha_\nu Y_\nu\rangle$ is a sum of independent signed terms, one for each block and position. The
position $j$ of a block contributes at most $\frac1{\sqrt m}|\alpha_\nu||v_{(j)}|$, where $v_{(j)}$ is the part of $v$ in the coordinates of the position $j$. The squares add up to at most $\frac2m$. By Hoeffding's inequality
\[
 \P\Big\{\Big|\Big\langle v,\sum_\nu\alpha_\nu Y_\nu\Big\rangle\Big|>u\Big\}\le2e^{-mu^2/4}.
\]
Take the union over $\frac14$-nets of the two unit spheres, which have at most $e^{C(\ell+m)}\leq e^{Cm}$ elements, and over all $g\le K\le e^{Cm}$ colors. For a large constant $u$ all these values are at most $u$ with positive probability, and then all operator norms are at most $2u$.
\end{proof}

Fix the constant $G_*=K_1^2+3$. Let
\begin{equation}\label{eq:tau}
 \delta=\frac\gamma3,\qquad\tau=\theta-\delta .
\end{equation}
Two weights remain to be chosen, the weight $w$ of a data point and the weight $W$ of a pin. Put $\eps_0=wG_*/W$. We will have $\eps_0\le1$.

\begin{lemma}[Extra coordinates]\label{lem:extra}
In dimension $O(\log K)$ there are vectors $E_\nu$ for all records $Y_\nu$ and vectors $D_\alpha$ for all colors $\alpha$ such that the following hold.
\begin{itemize}
\item {\bf Part 1.} Within a color the vectors $(Y_\nu,E_\nu)$ have the inner products
$\langle Y_\nu,Y_{\nu'}\rangle+\langle E_\nu,E_{\nu'}\rangle=G_*\ind_{\{\nu=\nu'\}}+\eps_0 .$
\item {\bf Part 2.} We have $|D_\alpha|^2=\tau$. For different colors $|\langle E_\nu,E_{\nu'}\rangle|\le\frac\gamma{1000}$ and $|\langle D_\alpha,D_{\alpha'}\rangle|\le\frac\gamma{1000}$.
\end{itemize}
\end{lemma}

\begin{proof}
Let $\mathbf Y$ be the matrix of a color with the records as rows. The matrix $G_*\,\mathrm{Id}+\eps_0\mathbf1\mathbf1^\top-\mathbf Y\mathbf Y^\top$ is positive semidefinite by \cref{lem:colors}, so it is the Gram matrix of vectors $E_\nu$ in dimension at most $S\ell$. Embed the configurations of all colors into a common space of dimension $C\log K$ by independent random rotations. For two fixed vectors
of different colors, the inner product divided by the norms is distributed like a coordinate of a random unit vector, and it exceeds a given constant with probability at most $e^{-cC\log K}$ \cite[Section~3.4]{vershynin18}. For large $C$ all pairs satisfy the bound in Part~2 with positive probability. The vectors $D_\alpha$ are obtained in the same way.
\end{proof}

\paragraph{The points of the instance.}
All points lie in the sum of four orthogonal spaces, for the vectors $X_i$, the private vectors, the $E_\nu$ and the $D_\alpha$.
\begin{itemize}
\item {\bf Anchors.} The point $y=(X_s(L),\sqrt\eta V_s(L),0,0)$ with weight $1$ for each of the $qh$ anchors in $\mathcal Q$.
\item {\bf Data.} The two points $x_{\nu,\pm}=(Y_\nu,0,\pm E_\nu,\pm D_\alpha)$ with weight $w$ for each record $\nu$, where $\alpha$ is its color.
\item {\bf Pins.} The two points $(0,0,0,\pm D_\alpha)$ with weight $W$ for each color $\alpha$.
\end{itemize}
The indices $(e,a,\pm)$ in \cref{prop:instance} are the data points of the bonus record of the address $(e,a)$. By \cref{lem:extra} every data point has the same squared norm,
\[
 |x_{\nu,\pm}|^2=|Y_\nu|^2+|E_\nu|^2+|D_\alpha|^2=G_*+\eps_0+\tau.
\]
In particular, changing which bonus records receive extra weight preserves the
second moment $q_\beta$ of \cref{sec:inst-statement}.

We call the records of one color with one sign a \emph{signed color}. If the $2J$ data points of the $J$ records of an address are added up, the extra coordinates cancel and the sum is $(2JX_i,0,0,0)$. This is the reason for the two signs. All
points have norm at most a constant $R\ge1$ that depends only on $G_*$.

\begin{lemma}[Scores at a pin]\label{lem:pin}
Consider a pin together with $u$ data points of its signed color. For every center $z$ the weighted sum of their scores is at most
\begin{equation}\label{eq:pin}
 W\tau+uw\tau',\qquad\tau'=\tau+\eps_0,
\end{equation}
and there is a center for which equality holds. At this center each of the $u$ points has a score of at least $\tau$.
\end{lemma}

\begin{proof}
Let $\sum_\nu$ denote the sum over the $u$ points, $\rho_\nu=(Y_\nu,0,\pm E_\nu,0)$ and $t=(0,0,0,\pm D_\alpha)$. The maximum over $z$ is attained at the weighted mean
\[
 z=t+\frac w{W+uw}\sum_\nu\rho_\nu .
\]
By \cref{lem:extra} and $\eps_0=wG_*/W$, the maximum is
\[
 \frac{|(W+uw)t+w\sum_\nu\rho_\nu|^2}{W+uw}=(W+uw)\tau+\frac{w^2(uG_*+u^2\eps_0)}{W+uw}
 =W\tau+uw(\tau+\eps_0),
\]
because $w(G_*+u\eps_0)=\eps_0(W+uw)$. The score of the point $t+\rho_\nu$ at this $z$ is
\[
 2\tau+\frac{2w(G_*+u\eps_0)}{W+uw}-\tau-\frac{w^2(uG_*+u^2\eps_0)}{(W+uw)^2}=\tau+2\eps_0-\frac{uw}{W+uw}\eps_0\ge\tau.\qedhere
\]
\end{proof}

The next lemma limits what one center can achieve with data points alone.

\begin{lemma}[No large clusters]\label{lem:mean}
There is a constant $C_0$, depending only on $q$ and $G_*$, such that every set $\mathcal D$ of data points and every center $z$ satisfy
\[
 \sum_{x\in\mathcal D}\big(L_z(x)-\tau\big)\le C_0\ell .
\]
\end{lemma}

\begin{proof}
The empty set is immediate. Let $\mathcal D$ have $u>0$ elements with mean $\overline x$. Then $\sum_{x\in\mathcal D}L_z(x)\le u|\overline x|^2$, and we show
\begin{equation}\label{eq:mean}
 u^2|\overline x|^2\le\Big(\theta-\frac7{10}\gamma\Big)u^2+C_0\ell u .
\end{equation}
This suffices, since $\tau>\theta-\frac7{10}\gamma$.

{\bf Main parts.} The main part of $u\overline x$ is a sum of at most $2u$ vectors $\pm X_i$. Let $\Sigma_{\mathfrak b}$ be the sum of those in the block $\mathfrak b$, and let $u_{\mathfrak b}$ be their number. By~\eqref{eq:cross},
\begin{equation}\label{eq:blocks}
 \Big|\sum_{\mathfrak b}\Sigma_{\mathfrak b}\Big|^2\le\sum_{\mathfrak b}|\Sigma_{\mathfrak b}|^2+\frac\gamma{1000}(2u)^2 .
\end{equation}
Within a block, let $\Sigma_{\mathfrak b,s}$ be the part of the role $s$, with $u_{\mathfrak b,s}$ terms. Two different addresses of the same role have signed inner product at most $\max(\theta-\frac8{10}\gamma,\frac1q)=\theta-\frac8{10}\gamma$ by Property~2, and each address occurs at most $C$ times. Omitting empty roles, convexity of the squared norm gives
\[
 |\Sigma_{\mathfrak b}|^2\le u_{\mathfrak b}\sum_s\frac{|\Sigma_{\mathfrak b,s}|^2}{u_{\mathfrak b,s}}\le u_{\mathfrak b}\sum_s\Big(\Big(\theta-\frac8{10}\gamma\Big)u_{\mathfrak b,s}+C\Big)\le\Big(\theta-\frac8{10}\gamma\Big)u_{\mathfrak b}^2+C\ell u_{\mathfrak b} .
\]
We have $\sum_{\mathfrak b}u_{\mathfrak b}\le2u$. The sum $\sum_{\mathfrak b}u_{\mathfrak b}^2$ counts the ordered pairs of points of $\mathcal D$, each with the number of blocks that they have in common. Two points have two blocks in common only if their records belong to the same edge of the conflict graph, by
\cref{lem:place}. For a given point there are at most six such points. Hence
\[
 \sum_{\mathfrak b}u_{\mathfrak b}^2\le u^2+6u .
\]

{\bf Extra coordinates.} Two points of the same color have a bounded inner product of their extra coordinates, and there are at most $2S\ell$ points of each color. For points of different colors the inner product is at most $\frac{2\gamma}{1000}$ by \cref{lem:extra}. So the extra coordinates of $u\overline x$ have squared norm at most $C\ell u+\frac{2\gamma}{1000}u^2$. Together,
\[
 u^2|\overline x|^2\le\Big(\theta-\frac8{10}\gamma+\frac{6\gamma}{1000}\Big)u^2+C\ell u .\qedhere
\]
\end{proof}

\subsection{Prices}\label{sec:prices}

The pin calculation in \cref{lem:pin} already determines the price of
a data point. Assigning one more point to its signed color increases the
best total score there by exactly $w\tau'$. The price of a center is determined by
the analogous equality for a complete edge. The remaining
freedom is in the price of an anchor. We leave a small advantage $\xi$
for each anchor that a center serves and show that collecting more than $q$
such advantages costs too much in lost pairwise agreement.

\paragraph{The parameters.}
The numbers $q,\gamma,\theta,\delta,\tau,J,S,G_*,R$ and $C_0$ are absolute constants. Recall that $\omega=\frac1{32}$, and let
\[
 \zeta=\frac{\omega\delta}{64}.
\]
Choose the constants in this order.
\begin{itemize}
\item {\bf Closeness.} Let $\eta,a_0,a_1>0$ be so small that $\eta\le\frac\gamma4$ and $\eta+5R\max(a_0,a_1)\le\frac12\min(\frac\gamma{20},\zeta)$.
\item {\bf Small advantage of an anchor.} Let $\xi=\frac{b_*}{3q}$ with $b_*=b_*(\eta)$ from \cref{prop:code}.
\item {\bf Pins.} Let $W=\frac2{a_0^2}$.
\item {\bf Data.} Let $\mu>0$ be small in terms of all numbers above, and let $w=\frac\mu{2J\ell}$.
\end{itemize}
Then the $2J\ell$ data points of $\ell$ addresses have total weight $\mu$. For small $\mu$ we have
\begin{equation}\label{eq:small}
 \eps_0+\eta+5R\max(a_0,a_1)\le\min\Big(\frac\gamma{20},\zeta\Big),\qquad C_0\ell w=\frac{C_0\mu}{2J}\le\frac{s_0}2,\qquad s_0:=\frac12\min(\xi,qa_1^2).
\end{equation}

\paragraph{The prices.}
Let $\alpha_0=2\theta+\eta-\iota=\frac12+\eta(1-\kappa)$ and
\begin{equation}\label{eq:Cstar}
 B_0=\mu(\theta-\tau')-\frac{q\mu}{q+\mu}\,\eta\chi,\qquad C_*=\alpha_0+B_0+q\xi .
\end{equation}
We have $\theta-\tau'=\frac\gamma3-\eps_0>\eta$, so $B_0>0$, and $\frac12\le C_*\le2$. The price of an anchor is $\iota-\xi$, that of a data point is $w\tau'$, and that of a pin is $W\tau-C_*$. All prices are positive. Let $U$ be the sum of all prices plus $KC_*$. The following lemmas say that a center
cannot collect more than $C_*$ in addition to the prices of the points that it serves.

For a center $z$ and a set $\mathcal D$ of points with weights $w(x)$ let
\[
 \mathrm{slack}(z,\mathcal D)=C_*+\sum_{x\in\mathcal D}\mathrm{price}(x)-\sum_{x\in\mathcal D}w(x)L_z(x) .
\]
We show that the slack is never negative if $\mathcal D$ consists of points that have a positive score at $z$. For such a pair $(z,\mathcal D)$ we distinguish three kinds of centers.
\begin{itemize}
\item $z$ is a {\bf pin center} if $|z-t|\le a_0$ for a pin $t$.
\item $z$ is an {\bf edge center} if it is not a pin center, $\mathcal D$ contains exactly $q$ anchors, they are pairwise good, and $|z-\overline y|\le a_1$ for their mean $\overline y$.
\item $z$ is {\bf exceptional} in all other cases.
\end{itemize}
We often compare the scores at two close centers. If $|z-z'|=a\le1$ and $|z'|\le R$, then for every point $x$ of the instance
\begin{equation}\label{eq:close}
 |L_z(x)-L_{z'}(x)|\le2Ra+(2R+a)a\le5Ra .
\end{equation}

\begin{lemma}[Pin centers]\label{lem:pin-center}
Let $z$ be a pin center with the pin $t$. Then $\mathcal D$ contains only $t$ and points of the signed color of $t$. The scores of these points at $z$ are at most $\tau+\zeta$, and $\mathrm{slack}(z,\mathcal D)\ge0$.
\end{lemma}

\begin{proof}
At the center $t$, the pin $t$ and the points of its signed color have the score $\tau$. By \cref{lem:extra} all other points have a score of at most $-\tau+\frac{2\gamma}{1000}$. By~\eqref{eq:close} the scores at $z$ differ from these by at most $5Ra_0\le\zeta$. This proves the first two claims.

If $t\in\mathcal D$, then \cref{lem:pin} gives a slack of at least $C_*+(W\tau-C_*)-W\tau=0$. If $t\notin\mathcal D$, then \cref{lem:mean} and~\eqref{eq:small} give $\mathrm{slack}(z,\mathcal D)\ge C_*-wC_0\ell\ge0$.
\end{proof}

\begin{lemma}[Exceptional centers]\label{lem:exceptional}
If $z$ is exceptional, then $\mathrm{slack}(z,\mathcal D)\ge s_0$.
\end{lemma}

\begin{proof}
All pins have distance more than $a_0$ from $z$. The weighted score of a pin is thus at most $W(\tau-a_0^2)=W\tau-2\le W\tau-C_*$, which is its price. By \cref{lem:mean} and~\eqref{eq:small}, the weighted scores of the data points in $\mathcal D$ exceed their prices by at most $wC_0\ell\le s_0$ in total. So pins and data points reduce the slack by at most $s_0$.

Let $\mathcal A$ be the anchors in $\mathcal D$ and put $l=|\mathcal A|$. If $l=0$, the slack is at least $C_*-s_0\ge s_0$. Let $l\ge1$, and let $\Gamma$ be the number of ordered pairs of different anchors in $\mathcal D$ that are not good. By Property~3 the total score of the anchors is at most
\begin{equation}\label{eq:anchors}
 \frac1l\Big|\sum_{y\in\mathcal A}y\Big|^2\le\frac{l(2\theta+\eta)+l(l-1)\iota-b_*\Gamma}l=l\iota+\alpha_0-\frac{b_*\Gamma}l .
\end{equation}
With the prices $\iota-\xi$ of the anchors and the definition~\eqref{eq:Cstar} of $C_*$ we get
\begin{equation}\label{eq:slack-l}
 \mathrm{slack}(z,\mathcal D)\ge(q-l)\xi+\frac{b_*\Gamma}l+B_0-s_0 .
\end{equation}
Recall that $B_0>0$, $b_*=3q\xi$ and $\xi\ge2s_0$.

{\bf Case 1.} If $l<q$, the slack is at least $\xi-s_0\ge s_0$.

{\bf Case 2.} If $l>q$, then at least $l^2/q-l$ ordered pairs of different anchors have the same role. They are not good, so
\[
 \frac{b_*\Gamma}l\ge3q\xi\Big(\frac lq-1\Big)=3(l-q)\xi ,
\]
and the slack is at least $2\xi-s_0\ge s_0$.

{\bf Case 3.} If $l=q$ and some pair is not good, then $\Gamma\ge2$. So $b_*\Gamma/l\ge6\xi$, and the slack is at least $s_0$.

{\bf Case 4.} If $l=q$ and all pairs are good, then $|z-\overline y|>a_1$, since $z$ is not an edge center. The total score of the anchors is smaller than its maximum~\eqref{eq:anchors} by $q|z-\overline y|^2>qa_1^2\ge2s_0$, and the slack is at least $s_0$.
\end{proof}

Let $z$ be an edge center with the anchors $y_1,\ldots,y_q$ in $\mathcal D$. The anchors lie in one block. We use $P_0$, $\overline V$ and the vectors $X_s^*$ of Property~4 and put $\theta'=|P_0|^2$, so that
\[
 \overline y=(P_0,\sqrt\eta\,\overline V,0,0),\qquad\theta-\frac\gamma{50}\le\theta'\le\theta .
\]
For each data role at most one address of the block is a hit, and we call these addresses the hits of $z$. A data point \emph{is claimed} by $z$ if its record belongs to a hit of $z$.

\begin{lemma}[Scores at an edge center]\label{lem:edge-scores}
At an edge center $z$ the scores of the claimed data points are at least $\tau'+\frac\gamma5$, and those of all other data points are less than $\tau$. If the claimed point comes from a bonus record, its score is at most $\theta+\zeta$.
\end{lemma}

\begin{proof}
A data point with the record $Y$ has at $\overline y$ the score
\begin{equation}\label{eq:score-edge}
 2\langle Y,P_0\rangle-\theta'-\eta\chi .
\end{equation}
The record is a sum of one or two vectors $\pm X_i$ from different blocks. Since $P_0$ is an average of anchor vectors in the first space, each term from
another block contributes at most $\gamma/1000$ in absolute value
by~\eqref{eq:cross}. If both terms are from other blocks then
$\langle Y,P_0\rangle\le 2\gamma/1000<\theta'-7\gamma/10$.

If the point is claimed, then $Y$ contains $+X_i$ for a hit $i$, and $\langle X_i,P_0\rangle=\theta'$. So~\eqref{eq:score-edge} is at least
\[
 \theta'-\frac{2\gamma}{1000}-\eta\ge\theta-\frac\gamma{50}-\frac{2\gamma}{1000}-\eta
 =\tau'+\frac\gamma3-\frac\gamma{50}-\frac{2\gamma}{1000}-\eta-\eps_0 .
\]
By~\eqref{eq:close} and~\eqref{eq:small} the score at $z$ is at least $\tau'+\frac\gamma5$. For a bonus record $Y=X_i$, and~\eqref{eq:score-edge} is at most $\theta'\le\theta$.

If the point is not claimed, then $\langle Y,P_0\rangle\le\theta'-\frac7{10}\gamma+\frac\gamma{1000}$ by Property~4, where we also use $\langle-X_i,P_0\rangle\le\frac1q$. By~\eqref{eq:close} its score at $z$ is at most $\theta-\frac{14}{10}\gamma+\frac{2\gamma}{1000}+\frac\gamma{20}<\tau$.
\end{proof}

\begin{lemma}[Slack of an edge center]\label{lem:edge-slack}
For an edge center $z$
\[
 \mathrm{slack}(z,\mathcal D)\ge\frac{w\gamma}5\,\#\{\text{claimed data points outside }\mathcal D\} .
\]
\end{lemma}

\begin{proof}
{\bf Reduction to all claimed points.} The weighted scores of pins are at most their prices, as in the proof of \cref{lem:exceptional}. By \cref{lem:edge-scores}, data points that are not claimed have scores below $\tau'$, and claimed points have scores of at least $\tau'+\frac\gamma5$. If we remove the first two kinds of points from $\mathcal D$, the slack does not increase. If we add a missing claimed point, the slack decreases by at least $\frac{w\gamma}5$. So it suffices to show that the slack is not negative if $\mathcal D$ consists of the $q$ anchors and of all claimed data points.

{\bf Completing the data roles.} The $2J$ claimed points of a hit $i$ have the sum $(2JX_i,0,0,0)$. Let $s$ be a data role without a hit. We add $2J$ copies of the point $(X_s^*,0,0,0)$, each with weight $w$ and price $w\tau'$. As $\langle X_s^*,P_0\rangle=\theta'$, their scores at $z$ are at least $\tau'$ by the same calculation as for claimed points. This does not increase the slack.

{\bf The complete configuration.} Now the data points have the total weight $2J\ell w=\mu$ and the mean $(P_0,0,0,0)$ by Property~4. The $q$ anchors have the sum $q\overline y$. The total weighted score is at most
\begin{align}
 \frac{(q+\mu)^2|P_0|^2+q^2\eta\chi}{q+\mu}
 &=(q\theta'+q\eta\chi)+\mu\theta'-\frac{q\mu}{q+\mu}\,\eta\chi\notag\\
 &\le(q\iota+\alpha_0)+\mu\theta-\frac{q\mu}{q+\mu}\,\eta\chi\label{eq:complete}\\
 &=q(\iota-\xi)+\mu\tau'+C_* .\notag
\end{align}
The inequality is~\eqref{eq:anchors} for the $q$ anchors, whose total score at their mean is $q|\overline y|^2=q\theta'+q\eta\chi$. The last line follows from~\eqref{eq:Cstar}. It is $C_*$ plus the sum of all prices.
\end{proof}

\subsection{Proof of \texorpdfstring{\cref{prop:instance}}{the proposition}}\label{sec:proof-instance}

We first check the sizes in the statement. The dimension is $O(\log K)$. The numbers of anchors, colors and records show that
\[
 \sum_iw_i=qh+2gW+2w\cdot\Theta(J\ell M)=\Theta(K),\qquad r=6t\asymp\ell M\asymp K\log K,\qquad wr\asymp\frac{\ell M}\ell\asymp K .
\]

For Part~1 let $c$ be a finite set of centers. We assign every point with $L_c(x)>0$ to a center with the maximal score, breaking ties lexicographically. For $z\in c$ let $\mathcal D_z$ be the set of points assigned to $z$. All prices are positive, so for $\beta=0$ the definition of the slack gives
\begin{equation}\label{eq:Delta}
 \sum_iw_iL_c(x_i)=U+C_*(|c|-K)-\Delta,\qquad\Delta\ge\sum_{z\in c}\mathrm{slack}(z,\mathcal D_z)\ge0 .
\end{equation}
The quantity $\Delta$ is what $c$ has lost before the tilt. We show that it controls the number of contradictory choices.
Let $H$ be the set of all vertices of the conflict graph whose addresses are hits of an edge center of $c$.

\begin{lemma}[Contradictory selections are expensive]\label{lem:conflicts}
The conflict graph has at most $\frac{5\Delta}{w\gamma}$ edges inside $H$, and at most $\Delta/s_0$ centers of $c$ are exceptional. There is an assignment $z_c\in\{\pm1\}^{3t}$, which depends only on $c$, such that for every $b$
\[
 \#\big\{(e,a)\in H:\ a_1a_2a_3=b_e\big\}\le\Sat_b(z_c)+\frac{5\Delta}{w\gamma} .
\]
\end{lemma}

\begin{proof}
Let $\{i,i'\}$ be an edge with $i,i'\in H$. The two addresses are in different blocks, so they are hits of two different edge centers, and both centers claim the data points of the record $X_i+X_{i'}$. A data point is assigned to one center only. So at least one claimed point is missing at one of the two centers. Different edges have different records, and \cref{lem:edge-slack} and~\eqref{eq:Delta} give the first bound. The second one follows from \cref{lem:exceptional}.

Delete one endpoint of every such edge from $H$, by a fixed rule. The remaining set $H'$ is independent. Hence there is an assignment $z_c$ (set unused signs to $+1$) whose restriction to $e$ is $a$ for all $(e,a)\in H'$. Each triple $e$ has at most one vertex $(e,a)$ in $H'$. If $a_1a_2a_3=b_e$ for this vertex, then $z_c$ satisfies the constraint $e$. So at most $\Sat_b(z_c)$ vertices of $H'$ are counted, and $H$ has at most $\frac{5\Delta}{w\gamma}$ further vertices.
\end{proof}

\begin{proof}[Proof of Part~1]
There are $4r$ vertices $(e,a)$ with $a_1a_2a_3=b_e$. The tilt increases the total score by $\beta w\sum L_c(x)$, where the sum is over the $8r$ data points of their bonus records. If such a point is assigned to a pin center or an edge center, or if it is not assigned, then by \cref{lem:pin-center,lem:edge-scores} its score is at most
\[
 \tau+\zeta+\delta\,\ind\{\text{its address belongs to }H\},
\]
as $\theta=\tau+\delta$. The points assigned to one exceptional center have, by \cref{lem:mean}, a total score of at most $\tau$ per point plus $C_0\ell$. With \cref{lem:conflicts} and $8r\zeta=\frac{\omega\delta}8r$ we get
\begin{align*}
 \sum L_c(x)&\le8r(\tau+\zeta)+2\delta\,\#\big\{(e,a)\in H:\ a_1a_2a_3=b_e\big\}+C_0\ell\,\frac\Delta{s_0}\\
 &\le8r\tau+\frac{\omega\delta}8r+2\delta\,\Sat_b(z_c)+\Big(\frac{10\delta}{w\gamma}+\frac{C_0\ell}{s_0}\Big)\Delta .
\end{align*}
The unperturbed score has already lost $\Delta$. By $\delta=\gamma/3$
and~\eqref{eq:small}, the net contribution of all terms involving $\Delta$ is
\[
 \Big[-1+\beta\Big(\frac{10\delta}{\gamma}+\frac{C_0\ell w}{s_0}\Big)\Big]\Delta
 \le\Big[-1+\frac14\Big(\frac{10}3+\frac12\Big)\Big]\Delta
 =-\frac{\Delta}{24}\le0 .
\]
Combining the remaining terms with~\eqref{eq:Delta} proves Part~1.
\end{proof}

\begin{proof}[Proof of Part~2]
{\bf The centers.} Let $z^*$ satisfy all constraints of $b$. The $r$ vertices $(e,a)$ with $e\in\mathcal T$ and $a=z^*|_e$ satisfy $a_1a_2a_3=b_e$ and form an independent set $H^*$. By the choice of $\mathcal U$ and \cref{lem:place} there is a matching of $h$ edges which covers exactly the anchors $\mathcal Q$ and whose addresses in the conflict graph are exactly those of $H^*$.

We use the following $h+2g=K$ centers. For every edge of the matching take the $q$ anchors and the $2J\ell$ data points of its $\ell$ addresses, and place a center at their weighted mean. No data point is used twice, since the only records that belong to two addresses are the records $X_i+X_{i'}$ for adjacent $i,i'$, and $H^*$ is independent. For every signed color take the pin and all data points of the color
that remain, and place the center given by \cref{lem:pin}. All points are now assigned.

{\bf The score before the tilt.} By Property~5 we have equality in~\eqref{eq:complete} for each edge of the matching. The total weighted score is $C_*$ plus the prices. By \cref{lem:pin} the same is true for each signed color. Thus the specified assignment gives score $U$ at $\beta=0$. If $c$ is the set
of distinct means, assigning each point to its best center gives
\[
 U\le\sum_iw_i M_c(x_i)\le\sum_iw_i L_c(x_i)\le U+C_*(|c|-K)\le U
\]
by Part~1. In particular all $K$ means are distinct, and this assignment is optimal.

{\bf The tilt.} It remains to bound the scores of the tilted data points. There are $2r$ such points with addresses in $H^*$. Their center is $(P_0,\frac q{q+\mu}\sqrt\eta\,\overline V,0,0)$, and their score is
\[
 2\theta-\theta-\Big(\frac q{q+\mu}\Big)^2\eta\chi\ge\theta-\eta\ge\tau+\delta-\zeta .
\]
The other $6r$ tilted points belong to pins and have scores of at least $\tau$ by \cref{lem:pin}. The tilt thus adds at least
\[
 \beta w\big[8r\tau+2r(\delta-\zeta)\big]\ge\beta w\Big[8r\tau+2\delta r-\frac{\omega\delta}8r\Big].\qedhere
\]
\end{proof}

\section{The optimal cost in fixed dimension}\label{sec:value}

We prove Parts~2 and~3 of \cref{thm:value}. Let $\rho=k^{-1/d}$. For Part~2 the dimension $d$ is fixed, $C_d$ denotes constants
that depend only on $d$, and we may assume that $k$ is large in terms of $d$ and of
the precision. The constants in Part~3 do not depend on $d$. The proof of Part~2 also gives a rate.

\begin{proposition}[A rate in fixed dimension]\label{prop:quant}
Let $a=\frac1{2(d^2+3d+1)}$. For all large $k$ and $\frac k{\log k}\le n\le k(\log k)^a$ there is an estimator $\widehat V$ from $n$ samples with
\[
 \sup_P\E|\widehat V-V_k(P)|\le C_d\,k^{-2/d}\Big(\frac k{n\log k}\Big)^a .
\]
\end{proposition}

In this range the bound is smaller than the risk $k^{-2/d}\min(1,\sqrt{k/n})$ of finding centers by a factor that tends to infinity with $k$ if $n\log k/k\to\infty$. Indeed the ratio to $\sqrt{k/n}$ is
\[
 \Big(\frac nk\Big)^{\frac12-a}(\log k)^{-a}\le(\log k)^{a(\frac12-a)-a}\qquad(n\geq k),
\]
and the exponent is negative.

\subsection{Cutting the ball into cubes}

We first replace $V_k(P)$ by the optimum $S(P)$ of a discrete problem, in which different cubes interact only through the total number of centers.

Let $\eta\in(0,\frac1{16}]$ and $b=C_d\eta^{-d}$. Divide $[-1,1]^d$ into $N$ equal cubes $Q$ of side $\ell\in[\frac12b\rho,b\rho]$. Divide
each cube into $m$ equal cells of side $h\in[\frac12\eta\rho,\eta\rho]$. Use half-open cubes and cells,
closing the outer faces at $1$, so that even atoms on the grid have a
unique cell. Then
\begin{equation}\label{eq:Nm}
 N\le\frac{4^dk}{b^d},\qquad m\le\Big(\frac{2b}\eta\Big)^d .
\end{equation}
Let $X_Q$ be the set of the centers of the cells in $Q$, and let $A_Q\subset X_Q$ consist of the centers of those cells whose closures meet the boundary of $Q$. We use these
points as free centers. For a suitable $C_d$ in the definition of $b$ they are few,
\begin{equation}\label{eq:free}
 \sum_Q|A_Q|\le N\cdot2d\Big(\frac{2b}\eta\Big)^{d-1}\le\frac{C_d\,k}{b\eta^{d-1}}\le\eta k .
\end{equation}
Let $p_x$ be the $P$-mass of the cell with center $x$, and let
\[
 S(P)=\min\Big\{\sum_Q\sum_{x\in X_Q}p_x\dist(x,c_Q\cup A_Q)^2:\ c_Q\subset X_Q,\ \sum_Q|c_Q|\le k\Big\}.
\]

\begin{lemma}[Discretization]\label{lem:grid}
We have $|S(P)-V_k(P)|\le C_d\,\eta\rho^2$.
\end{lemma}

\begin{proof}
{\bf Upper bound on $S$.} Let $c$ be optimal for $V_k(P)$. Round every center to the center of its cell and let $c_Q$ be the set of rounded centers in $Q$. Let $y\in B$ lie in the cell with center $x\in X_Q$, and let $z$ be its nearest center in $c$. If $z\in Q$, its rounding belongs to $c_Q$. If $z\notin Q$, the segment from $y$ to $z$ meets the
boundary of $Q$ in the closure of a cell whose center belongs to $A_Q$. In both cases
\[
 \dist(x,c_Q\cup A_Q)\le|y-z|+\sqrt d\,h .
\]
Hence $S(P)\le P(\sqrt{f_c}+\sqrt d\,h)^2\le V_k(P)+C_d\,\eta\rho^2$, since $V_k(P)\le9\rho^2$.

{\bf Upper bound on $V_k$.} Let $c$ be the union of the optimal sets $c_Q$ and of all $A_Q$, projected to $B$. By~\eqref{eq:free} it has at most $(1+\eta)k$ points, and in the same way as above $Pf_c\le S(P)+C_d\,\eta\rho^2\le C_d\rho^2$. If $c$ has more than $k$ points,
\cref{lem:delete} with $A'=\emptyset$ removes the excess at a cost of at most $C_d\,\eta\rho^2$.
\end{proof}

\subsection{One price for all cubes}

A price for each center removes the common budget. For $\lambda\ge0$ let
\[
 W_Q(\lambda)=\min_{c\subset X_Q}\Big[\sum_{x\in X_Q}p_x\dist(x,c\cup A_Q)^2+\lambda|c|\Big],\qquad
 D(\lambda)=\sum_QW_Q(\lambda)-\lambda k .
\]

\begin{lemma}[Loss of the price relaxation]\label{lem:price-cubes}
Let $\Lambda=C_d\rho^2/k$ with a suitable $C_d$. Then
$\displaystyle 0\le S(P)-\max_{0\le\lambda\le\Lambda}D(\lambda)\le\Lambda m.$
\end{lemma}

\begin{proof}
The optimal sets in the definition of $S(P)$ show that $D(\lambda)\le S(P)$ for all $\lambda\ge0$. If we use instead a cover by $\lfloor k/2\rfloor$ points, rounded as in \cref{lem:grid}, we get
$D(\lambda)\le C_d\rho^2-\frac12\lambda k$. As $D(0)=0$, the concave function $D$ has a maximizer $\lambda^*\le\Lambda$.

{\bf Case 1.} Let $\lambda^*>0$. The numbers $\sum_Q|c_Q|$ for the minimizers at $\lambda^*$ have a smallest value $t_-$ and a largest value $t_+$, and $t_--k$ and $t_+-k$ are the one-sided derivatives of $D$ at $\lambda^*$. So $t_-\le k\le t_+$. We pass from a minimizer with the
value $t_-$ to one with the value $t_+$ by changing one cube at a time. Each step changes the number of centers by at most $m$, so there is a minimizer with $k-m\le t\le k$ centers. Therefore
\[
 S(P)\le\sum_QW_Q(\lambda^*)-\lambda^*t=D(\lambda^*)+\lambda^*(k-t)\le D(\lambda^*)+\Lambda m .
\]

{\bf Case 2.} Let $\lambda^*=0$. Then $D(\lambda)\le0$ for all $\lambda$. For small $\lambda>0$ the minimizers have zero distortion, since every grid point can be selected and there are only finitely many sets. If they have $t$ centers in total, then
$\lambda t-\lambda k=D(\lambda)\le0$. So $t\le k$ and $S(P)=0$.
\end{proof}

The function $D$ is Lipschitz with constant $k+Nm\le C(\eta,d)k$. Hence there is a set of $J\le C(\eta,d)$ prices in $(0,\Lambda]$ such that the maximum of $D$ over these prices and $0$ differs from the maximum over $[0,\Lambda]$ by at most $\eta\rho^2$.

\subsection{Polynomial approximation in one cube}

It remains to estimate $\sum_QW_Q(\lambda)$ for finitely many prices $\lambda$. Fix a cube $Q$ and a price $\lambda\in(0,\Lambda]$, and consider $w(p)=W_Q(\lambda)$ as a function of $p\in[0,\infty)^{X_Q}$. Let
\begin{equation}\label{eq:pbar}
 \kappa_0=d\ell^2,\qquad\overline p=\overline p(\lambda)=\frac\lambda{h^2}\le\frac{C_d}{\eta^2k} .
\end{equation}

\begin{lemma}[Dependence on the cell masses]\label{lem:lip}
The function $w$ depends only on the numbers $\min(p_x,\overline p)$. We have $0\le w\le\lambda m$, and at almost every $p$
\[
 0\le\frac{\partial w}{\partial p_x}\le\min\Big(\kappa_0,\frac\lambda{p_x}\Big).
\]
\end{lemma}

\begin{proof}
Let $c$ be optimal for $p$. If $p_x\dist(x,c\cup A_Q)^2>\lambda$, then adding $x$ to $c$ would reduce the total. So this product is at most $\lambda$, and
$\partial w/\partial p_x=\dist(x,c\cup A_Q)^2$ satisfies the bounds. If $p_x>\overline p$, then $\dist(x,c\cup A_Q)<h$. Different points of $X_Q$ have distance at least $h$, so $x\in c\cup A_Q$ for every optimal $c$. Hence $w$ is constant in $p_x$ on $[\overline p,\infty)$. The choice $c=X_Q$ gives $w\le\lambda m$.
\end{proof}

\begin{lemma}[Approximation]\label{lem:jackson}
For $M'>0$ and $L\ge1$ there is a polynomial $q$ on $[0,M']^{X_Q}$, of degree at most $L$ in each variable, with $0\le q\le\lambda m$ and
\[
 |q-w|\le\frac{Cm}L\sqrt{\kappa_0\lambda M'} .
\]
\end{lemma}

\begin{proof}
Substitute $p_x=\frac12M'(1-\cos\varphi_x)$. By \cref{lem:lip}
\[
 \Big|\frac{\partial w}{\partial\varphi_x}\Big|\le\min\Big(\kappa_0,\frac\lambda{p_x}\Big)\sqrt{p_x(M'-p_x)}
 \le\sqrt{\frac{\kappa_0\lambda}{p_x}}\,\sqrt{p_xM'}=\sqrt{\kappa_0\lambda M'} .
\]
To approximate this Lipschitz function, put $\nu=\lfloor L/2\rfloor+1$ and
convolve in each coordinate with the Jackson kernel
\[
 J_\nu(u)=c_\nu\Big(\frac{\sin(\nu u/2)}{\sin(u/2)}\Big)^4,\qquad
 \int_{-\pi}^{\pi}J_\nu(u)\,du=1 .
\]
The unnormalized kernel is bounded by $C\min(\nu^4,|u|^{-4})$ and is of
order $\nu^4$ on $|u|\le 1/\nu$. Thus $c_\nu\asymp \nu^{-3}$ and
$\int_{-\pi}^{\pi}|u|J_\nu(u)\,du\le C/\nu$. The kernel is even, nonnegative
and has degree $2(\nu-1)\le L$, so convolution also preserves the range bounds.
The result is an even trigonometric polynomial of degree at most $L$ in each $\varphi_x$, which is a polynomial in $p$. The error is at most $C/L$ times the sum of the $m$ Lipschitz constants.
\end{proof}

\subsection{The estimator}

We may assume $n\le k$ in Part~2, since additional samples can be ignored. In \cref{prop:quant} we have $n\le k(\log k)^a$. Let
\[
 n_1=\frac n4,\qquad M'=\frac{A_0\log k}n,\qquad L=\Big\lfloor\frac{a_0\log k}m\Big\rfloor
\]
with a large absolute constant $A_0$ and a small absolute constant $a_0$. We assume for the moment that
\begin{equation}\label{eq:cond}
 L\ge1,\qquad n_1\overline p(\Lambda)\le\frac{A_0\log k}{64} .
\end{equation}
For fixed $\eta$ and $n\le k$ this is true for large $k$ by~\eqref{eq:pbar}. The second condition implies $\overline p(\Lambda)\le M'$.

For the analysis take an infinite i.i.d.\ sequence and two independent
$\mathrm{Poisson}(n_1)$ group sizes, independent of the sequence. Use two
successive disjoint groups. By Poisson splitting their cell counts $N_x,N_x'$
are mutually independent with means $n_1p_x$. The estimator with $n$ observations
uses these same groups if their total size is at most $n$ and returns $0$
otherwise. This last event has probability at most $e^{-cn}$. We analyze the
unrestricted groups and account for this error after truncating the estimate.

The first group estimates small masses, and the second one finds the cells of large mass.
We call $x$ \emph{heavy} if $N_x'\ge\frac18A_0\log k$. The mean of $N'_x$ is above $A_0\log k/4$ if $p_x>M'$, and at most $A_0\log k/64$
if $p_x\le\overline p(\Lambda)$, by~\eqref{eq:cond}. The Poisson tail bounds and a union bound over
$Nm=O_d(k\eta^{-d})$ cells give, for large enough $A_0$, with probability
at least $1-k^{-5}$
\begin{equation}\label{eq:heavy}
 \text{every $x$ with $p_x>M'$ is heavy, and no $x$ with $p_x\le\overline p(\Lambda)$ is heavy.}
\end{equation}
On this event we can replace $p_x$ by $\overline p(\lambda)\le M'$ for all heavy $x$ without changing $w$, by \cref{lem:lip}. The new vector lies in $[0,M']^{X_Q}$. In the polynomial $q$ of \cref{lem:jackson} we insert $\overline p(\lambda)$ for the heavy variables and replace the powers of the other variables by their unbiased estimators,
\begin{equation}\label{eq:unbiased}
 p_x^l\ \longrightarrow\ \frac{N_x(N_x-1)\cdots(N_x-l+1)}{n_1^l} .
\end{equation}
Let $\widehat W_Q(\lambda)$ be the result. The estimate $\widehat V$ is the maximum of $0$ and of the numbers $\sum_Q\widehat W_Q(\lambda)-\lambda k$ for the $J$ prices, truncated at $9\rho^2$.

\begin{lemma}[Bias and variance]\label{lem:biasvar}
Given the second group and~\eqref{eq:heavy}, for every price $\lambda\in(0,\Lambda]$
\begin{align*}
 \sum_Q\big|\E\widehat W_Q(\lambda)-W_Q(\lambda)\big|&\le C_d\,\eta^{-(d^2+3d)}\rho^2\sqrt{\frac k{n\log k}},\\
 \Var\Big(\sum_Q\widehat W_Q(\lambda)\Big)&\le\frac{C_d\,Nm^2}{k^2}\,\rho^4k^{1/4}.
\end{align*}
\end{lemma}

\begin{proof}
{\bf Bias.} The estimators in~\eqref{eq:unbiased} are unbiased, so the bias in each cube is the error of \cref{lem:jackson}. We insert
\[
 L\ge\frac{a_0\log k}{2m},\qquad\kappa_0\le db^2\rho^2,\qquad\lambda\le\frac{C_d\rho^2}k,\qquad M'=\frac{A_0\log k}n,
\]
and then~\eqref{eq:Nm} and $b=C_d\eta^{-d}$. The sum of the biases is at most
\begin{align*}
 \frac{CNm}L\sqrt{\kappa_0\lambda M'}
 &\le C_d\,\frac{Nm^2b\rho^2}{\sqrt{kn\log k}}
 \le C_d\,m^2b^{1-d}\rho^2\sqrt{\frac k{n\log k}}\\
 &\le C_d\,\eta^{-(2d^2+2d)+(d^2-d)}\rho^2\sqrt{\frac k{n\log k}}
 =C_d\,\eta^{-(d^2+3d)}\rho^2\sqrt{\frac k{n\log k}} .
\end{align*}

{\bf Variance.} Expand $q$ in products of Chebyshev polynomials $T_l(\frac{2p_x}{M'}-1)$. The coefficients are at most $2^m\sup|q|\le2^m\lambda m$, and there are at most $(L+1)^m$ of them. For $l\le L$ the coefficients of $T_l(2t-1)$ alternate in sign
(all its roots lie in $(0,1)$), so their absolute values sum to
$|T_l(-3)|\le6^L$. So the coefficients of $q$ as a polynomial in the variables $p_x/M'$ add up to at most $\lambda m\,C^{mL}$. For a Poisson variable $N_x$ of mean $n_1p_x\le n_1M'$ and $l\le L\le n_1M'$,
\[
 \E\bigg[\Big(\frac{N_x(N_x-1)\cdots(N_x-l+1)}{(n_1M')^l}\Big)^2\bigg]\le\sum_{j=0}^l\binom lj^2\frac{j!}{(n_1M')^j}\le4^l .
\]
Hence $\widehat W_Q(\lambda)$ has $L^2$-norm at most $\lambda m\,C^{mL}\le\lambda m\,k^{1/8}$ if $a_0$ is small. The variables for different $Q$ are independent, so the variance of the sum is at most $N(\lambda mk^{1/8})^2$.
\end{proof}

\begin{proof}[Proof of Part~2 of \cref{thm:value} and of \cref{prop:quant}]
The standard deviation in \cref{lem:biasvar} is at most $C(\eta,d)\rho^2k^{-3/8}$. We add the errors of \cref{lem:grid,lem:price-cubes}, of the choice of $J$ prices, and of \cref{lem:biasvar}, where the maximum over the prices costs at most a factor $J$ in the standard deviation. The exceptional events contribute at most $9\rho^2(k^{-5}+e^{-cn})$, because $\widehat V$ and $V_k(P)$ lie in $[0,9\rho^2]$. Altogether
\begin{equation}\label{eq:total}
 \E|\widehat V-V_k(P)|\le\rho^2\Big[C_d\,\eta+C_d\,\eta^{-(d^2+3d)}\sqrt{\frac k{n\log k}}+C(\eta,d)\,k^{-3/8}\Big].
\end{equation}
For Part~2 choose first $\eta=\frac\eps{3C_d}$ and then $C(\eps,d)$ and $k(\eps,d)$ large enough.

For \cref{prop:quant} let $t=\frac k{n\log k}$ and $\eta=\frac1{16}t^a$. The first two terms in~\eqref{eq:total} are then at most $C_dt^a$, as $\frac12-a(d^2+3d)=a$. The proofs above give $C(\eta,d)\le C_d\eta^{-C_d}$. So $m$, $J$ and $C(\eta,d)$ are at most powers of $\log k$, because $t\ge(\log k)^{-1-a}$, so the last term is smaller. It remains to check~\eqref{eq:cond}. Up to factors that depend on $d$,
\[
 m\le\eta^{-(d^2+d)}\le(\log k)^{a(1+a)(d^2+d)},\qquad n\,\overline p(\Lambda)\le\eta^{-2}\frac nk\le(\log k)^{2a(1+a)+a} .
\]
Since $a(d^2+d)<\frac12$ and $a\le\frac1{10}$, both exponents are less than $1$. So~\eqref{eq:cond} holds for large $k$. Also $b\rho\to0$, because $b$ is at most a power of $\log k$, and the cubes and cells exist.
\end{proof}

\subsection{The lower bound}

We derive Part~3 of \cref{thm:value} from the lower bound of Wu and Yang for the support size of a discrete law. The link is that
$V_k(P)=0$ if and only if $P$ has at most $k$ atoms, and that the cost grows linearly in the number of additional atoms if these are separated.

\begin{lemma}[Separated atoms]\label{lem:support-gap}
Let $P$ be a law on $s$ points of $B$ that have mutual distances greater than $(2k)^{-1/d}$ and masses at least $\frac1{2k}$.
If $s\le k$, then $V_k(P)=0$. If $s>k$, then
\[
 V_k(P)\ge\frac{s-k}{32k}\,k^{-2/d} .
\]
\end{lemma}

\begin{proof}
The first claim is clear. Let $\sigma=(2k)^{-1/d}$. The open balls of radius $\sigma/2$ around the points are disjoint, so for every set of $k$ centers at least $s-k$ of the points have distance at least $\sigma/2$ from it. Hence
\[
 V_k(P)\ge(s-k)\cdot\frac1{2k}\cdot\frac{\sigma^2}4\ge\frac{s-k}{32k}\,k^{-2/d},
\]
because $\sigma^2=2^{-2/d}k^{-2/d}\ge\frac14k^{-2/d}$.
\end{proof}

\begin{proof}[Proof of Part~3 of \cref{thm:value}]
By a theorem of Wu and Yang~\cite[Theorem~2]{wuyang19}, there are absolute constants $\delta_0,c_0>0$ such that for large $k$ and $n\le c_0k/\log k$ no estimator determines the support size $s(\mu)$ of every discrete law $\mu$ with masses at least $\frac1k$ up to an error of $\delta_0k$ with probability $0.9$. Suppose that for some integer $1\le n\le c\,k/\log k$ there is an estimator $\widehat V$ with
\begin{equation}\label{eq:contra}
 \sup_P\E|\widehat V-V_k(P)|\le c'k^{-2/d} .
\end{equation}
We derive a contradiction if $c$ and $c'$ are small.

{\bf The laws.} Choose $2k$ points in $B$ with mutual distances greater than $(2k)^{-1/d}$. They exist by the volume bound for a maximal packing. Let $\mu$ be a law with masses at least $\frac1k$. It has at most $k$ atoms. We assign to its atoms different random points among the first $k$. To simulate the assignment we only need to choose a new point whenever a new symbol appears in the sample. For $0\le j<k$ let $P_j$ be the mixture, with weights $\frac12$, of the image of $\mu$ and of the uniform law on $k-j$ of the last $k$ points. It has $s(\mu)+k-j$ atoms, each of mass at least $\frac1{2k}$. By \cref{lem:support-gap}
\begin{align*}
 s(\mu)\le j\quad&\Longrightarrow\quad V_k(P_j)=0,\\
 s(\mu)\ge j+\tfrac14\delta_0k\quad&\Longrightarrow\quad V_k(P_j)\ge\frac{\delta_0}{128}\,k^{-2/d}.
\end{align*}

{\bf The test.} Consider the multiples $j<k$ of $\lfloor\frac14\delta_0k\rfloor$. There are at most $C/\delta_0$ of them. Use the same $n$ observations of $\mu$ for every $j$.
For each observation toss an independent fair coin to keep its image
or to replace it by a draw from the uniform part of $P_j$. Conditional on
the assignment of the atoms, the resulting sample for each $j$ has the law $P_j^n$.

We compute $\widehat V$ on each of these samples. By~\eqref{eq:contra} and Markov's inequality, each of the estimates has an error of at least $\frac{\delta_0}{256}k^{-2/d}$ with probability at most $256c'/\delta_0$. By a union bound, which requires no independence across $j$, all errors are smaller than this with probability at least
$0.96$ if $c'$ is sufficiently small. Let $\widehat j$ be the least $j$ on the grid whose estimate is below $\frac{\delta_0}{256}k^{-2/d}$, and $\widehat j=k$ if there is none. If all errors are small, then
\[
 s(\mu)-\tfrac14\delta_0k\le\widehat j\le s(\mu)+\tfrac14\delta_0k .
\]
Indeed, all grid points below the left endpoint fail the test, and the
first one at or above $s(\mu)$ passes, with $k$ as a final default.

{\bf Removing the auxiliary randomness.} Take the lower conditional median of $\widehat j$ over all auxiliary
randomness given the $n$ observations of $\mu$. This is an integer statistic
of those observations. If the median falls outside the displayed interval,
at least half of the conditional mass does too. The median therefore misses
the interval with probability at most $2\cdot0.04=0.08$, contradicting
\cite[Theorem~2]{wuyang19} for $c\le c_0$.
\end{proof}

\section{The optimal cost for larger samples}\label{sec:large}

We prove \cref{thm:large}. Let $\rho=k^{-1/d}$. All constants in this section are absolute.

\subsection{Estimating the cost is not harder than finding centers}

We find centers with one half of the sample and evaluate their cost with the other half. The evaluation has a small variance only if few points are far from the centers. For the estimator of \cref{sec:estimator} we know this from \cref{lem:local}.

\begin{proof}[Proof of Part~1 of \cref{thm:large}]
Let $m=\lfloor n/2\rfloor$. By \cref{thm:main}, $R(k,d,m)\le C\,R(k,d,n)$ if $n\ge2$. We compute centers $\widehat c$ from the first $m$ samples, let $P'$ be the empirical law of the other samples, and put $\widehat V=P'f_{\widehat c}$. Then
\begin{equation}\label{eq:split}
 \widehat V-V_k(P)=\Exc_P(\widehat c)+(P'-P)f_{\widehat c},\qquad
 \E|(P'-P)f_{\widehat c}|\le\Big(\frac{\E Pf_{\widehat c}^2}m\Big)^{1/2},
\end{equation}
because $P'$ and $\widehat c$ are independent.

{\bf Case 1.} Let $d\ge\log k$ or $k<16$. Then $k^{-2/d}\ge\frac1{256}$, so that $R(k,d,n)\ge c\,n^{-1/2}$. For $n=1$ use the estimate $0$. For $n\ge2$ take $\widehat c$ with a worst-case risk of at most $2R(k,d,m)$. The second term in~\eqref{eq:split} is at most $4m^{-1/2}$, as $f_{\widehat c}\le4$.

{\bf Case 2.} Let $d<\log k$ and $k\ge16$. For $n<2kd$ the estimate $0$ has error at most $9\rho^2\le C\,R(k,d,n)$. Let $n\ge2kd$, so that $m\ge kd$, and let $\widehat c$ be the estimator of \cref{sec:estimator} for $m$ samples. Its excess risk $X$ satisfies
\begin{equation}\label{eq:EX}
 \E X\le C\rho^2\sqrt{\frac{kd}m}\le C'R(k,d,n),
\end{equation}
as shown at the end of \cref{sec:upper} for $d\ge2$ and at the end of \cref{sec:line} for $d=1$.

It remains to bound the second moment in~\eqref{eq:split}. Let $u$ run through the levels $T,2T,4T,\ldots$ that are at most $u_0$, where $u_0$ is defined with $m$ in place of $n$. By~\eqref{eq:u0} all distances to $\widehat c$ are at most $u_0\rho$. So if $\dist(x,\widehat c)\ge T\rho$, there is a level $u$ with
\[
 u\rho\le\dist(x,\widehat c)\le2u\rho,\qquad\text{and then}\qquad x\in S_{\widehat\pi_u}
\]
by~\eqref{eq:Spi}. We sum over the levels and use \cref{lem:local}, which gives
\begin{align*}
 \E Pf_{\widehat c}^2
 &\le(T\rho)^4+\sum_u(2u\rho)^4\,\E\,P(S_{\widehat\pi_u})\\
 &\le C\rho^4\Big[1+\sum_uu^2\Big(\frac{C_2}u\Big)^d\Big].
\end{align*}
As $u_0\le2/\rho=2k^{1/d}$, the last sum is bounded by
\[
 \sum_uu^2\Big(\frac{C_2}u\Big)^d\le
 \begin{cases}
  Cu_0\le C'k&(d=1),\\
  C(1+\log u_0)\le C'k&(d=2),\\
  C&(d\ge3),
 \end{cases}
\]
since $T\ge C_2$. Therefore $\E Pf_{\widehat c}^2\le Ck\rho^4$, and by~\eqref{eq:split} the evaluation adds at most $C\rho^2\sqrt{k/m}\le C\,R(k,d,n)$.
\end{proof}

\subsection{An instance whose cost is a sum}

For the lower bounds we need laws whose optimal cost can be computed exactly. For a finite measure $\mu$ on $B$ put $V_k(\mu)=\min_{|c|\le k}\mu f_c$. This is homogeneous, $V_k(\lambda\mu)=\lambda V_k(\mu)$ for $\lambda>0$.

Fix $b,s>0$. A \emph{gadget} with the middle $z$ consists of three atoms on a line, at $z-se$, $z$ and $z+se$ for a unit vector $e$, with the masses $a$, $b$ and $b$. We assume $\frac12b\le a\le\frac32b$. Merging a mass $x$ with a mass $b$ at distance $s$ costs
\[
 s^2h(x),\qquad h(x)=\frac{xb}{x+b} .
\]
The function $h$ is increasing, $h(x)\le x$, and $h(b)=\frac b2$. An outer atom of the gadget has to be merged with the middle one if there are only two centers, and one would choose the lighter one.

Let $1\le J<k/2$. The measure $\mu_a$, where $a=(a_1,\ldots,a_J)$, consists of $J$ gadgets with the middles $z_1,\ldots,z_J$ and the masses $a_1,\ldots,a_J$, and of a measure $\nu$ on $k-2J$ points of $B$. We assume that the $z_i$ have distance at least $20s$ from each other and from the support of $\nu$, and that for every finite set $c$ of centers
\begin{equation}\label{eq:rest}
 \int\min\big(\dist(y,c),15s\big)^2\,d\nu(y)\ \ge\ \big(k-2J-|c|\big)\,s^2h(b),
\end{equation}
where $\dist(y,\emptyset)=\infty$. So every center that is missing in $\nu$ costs at least $s^2h(b)$.

\begin{lemma}[The cost of the instance]\label{lem:exact}
Under these assumptions
$\displaystyle V_k(\mu_a)=s^2\sum_{i=1}^J\min\big(h(a_i),h(b)\big).$
\end{lemma}

\begin{proof}
{\bf One gadget.} Let $s^2g(t)$ be the smallest cost of a gadget with $t$ centers. Then $g(3)=0$. With two centers two atoms are merged, and the two outer ones are not the best choice since $\frac{4ab}{a+b}\ge2\min(a,b)$. With one center the cost is the sum of the products of two masses and their squared distance, divided by the total mass. Hence
\begin{equation}\label{eq:gadget}
 g(2)=\min\big(h(a),h(b)\big),\qquad
 g(1)=\frac{ab+b^2+4ab}{a+2b}\ge h(a)+h(b).
\end{equation}
The inequality is the sum of
\[
 \frac{a\,(b+2b)}{a+2b}\ge\frac{ab}{a+b}\qquad\text{and}\qquad\frac{b\,(b+2a)}{a+2b}\ge\frac b2 .
\]

{\bf Assigning the centers.} Two centers in every gadget and one at every atom of $\nu$ give the upper bound. For the lower bound let $c$ be a set of at most $k$ centers. We assign a center to the gadget $i$ if its distance to $z_i$ is at most $5s$, and to $\nu$ if there is no such $i$. Let $t_i$ and $t_0$ be the numbers of assigned centers. An atom of a gadget that is served by a center assigned elsewhere has distance at least $4s$ from it. We claim that the cost $s^2G_i$ of the gadget $i$ satisfies
\begin{equation}\label{eq:gprice}
 G_i\ge\min\big(h(a_i),h(b)\big)+(2-t_i)\,h(b).
\end{equation}
If one of its atoms is served from elsewhere, then $G_i\ge16\cdot\frac b2$, while the right side is at most $3h(b)=\frac32b$. Otherwise $t_i\ge1$, and~\eqref{eq:gprice} follows from~\eqref{eq:gadget} for $t_i=1$ and $t_i=2$, and from $\min(h(a_i),h(b))\le h(b)$ for $t_i\ge3$.

{\bf Summation.} The points of $\nu$ have distance at least $15s$ from all centers assigned to gadgets. We apply~\eqref{eq:rest} to the $t_0$ centers assigned to $\nu$. The cost of $\nu$ is at least $(k-2J-t_0)s^2h(b)$. We add~\eqref{eq:gprice} for all gadgets. The terms with the price $h(b)$ add up to
\[
 \Big(\sum_{i=1}^J(2-t_i)+k-2J-t_0\Big)h(b)=(k-|c|)\,h(b)\ge0 .\qedhere
\]
\end{proof}

\subsection{Matching moments}

The cost in \cref{lem:exact} has a kink where $a_i=b$. If the masses $a_i$ are close to $b$, the data determine only their low moments well, and these do not determine the mean of a function with a kink. This is the method by which Cai and Low~\cite{cailow11} treat the $\ell_1$ norm of a Gaussian mean, and Wu and Yang~\cite{wuyang19} the support size.

\begin{proposition}[Lower bound from gadgets]\label{prop:gadgets}
Let $J\ge C$, and let the assumptions of \cref{lem:exact} hold for all $a\in[\frac12b,\frac32b]^J$. Suppose that $\frac12\le\nu(B)\le1$, $Jb\le\frac18$ and $nb\ge2\log J$. Then
\[
 R_{\rm val}(k,d,n)\ge c\,s^2J\sqrt{\frac b{n\log J}} .
\]
\end{proposition}

\begin{proof}
Put
\[
 L=\log J,\qquad\lambda=4nb\ge8L,\qquad\delta=\sqrt{\frac L\lambda}\le\frac12,\qquad D=\lceil8L\rceil,
\]
and write $a_i=b(1+u_i)$ with $|u_i|\le\delta$. By \cref{lem:exact} the cost is $s^2\sum_i\phi(u_i)$, where
\[
 \phi(u)=\min\big(h(b(1+u)),h(b)\big)=\frac b2+\frac{b\min(u,0)}{2(2+u)} .
\]

{\bf Two priors.} Let $q$ be a polynomial of degree at most $D$ with $|\phi-\frac b2-q|\le\eps$ on $[-\delta,\delta]$. Then the polynomial $\frac{2(2+u)}bq(u)$ of degree $D+1$ approximates $\min(u,0)=\frac12(u-|u|)$ up to $5\eps/b$. By a theorem of Bernstein~\cite{bernstein14}, polynomials of degree $D+1$ approximate $|u|$ on $[-\delta,\delta]$ no better than up to $c\delta/D$. So $\eps\ge c'b\delta/D$. By duality, as in~\cite[Lemma~1]{cailow11}, twice the smallest possible $\eps$ is the largest difference of the means of $\phi$ under two laws with equal moments up to the order $D$. Hence there are laws $\pi_0$ and $\pi_1$ on $[-\delta,\delta]$ with
\begin{equation}\label{eq:priors}
 \int u^j\,d\pi_0=\int u^j\,d\pi_1\quad(0\le j\le D),\qquad
 \int\phi\,d\pi_1-\int\phi\,d\pi_0\ge\frac{c\,b\delta}D .
\end{equation}
Under the prior $\theta\in\{0,1\}$ let $u_1,\ldots,u_J$ be independent with the law $\pi_\theta$.

{\bf The data.} Let every atom of $\mu_a$ with mass $w$ have an independent Poisson count with mean $4nw$. Only the counts of the atoms with the masses $a_i$ depend on $u$. They have the mean $\lambda(1+u_i)$. The likelihood ratio $g_u$ of $\mathrm{Poisson}(\lambda(1+u))$ to $\mathrm{Poisson}(\lambda)$ satisfies
\[
 \E\,g_ug_v=e^{\lambda uv}=\sum_{j\ge0}\frac{\lambda^j}{j!}\,u^jv^j ,
\]
where the expectation is under $\mathrm{Poisson}(\lambda)$. Hence the $\chi^2$ distance of the two mixtures is
\begin{align*}
 \E\Big(\int g_u\,d\pi_1(u)-\int g_u\,d\pi_0(u)\Big)^2
 &=\sum_{j>D}\frac{\lambda^j}{j!}\Big(\int u^j\,d\pi_1-\int u^j\,d\pi_0\Big)^2\\
 &\le4\sum_{j>D}\frac{(\lambda\delta^2)^j}{j!}
 \le4\sum_{j>8L}\Big(\frac{eL}j\Big)^j\le4\sum_{j>8L}\Big(\frac e8\Big)^j\le CJ^{-8}.
\end{align*}
The total variation distance of the counts of all $J$ atoms under the two priors is therefore at most $CJ\cdot J^{-4}$.

{\bf From counts to samples.} The total mass $Z=\mu_a(B)$ lies in $[\frac12,\frac32]$, because $Jb\le\frac18$. Given $a$ and the total count, the counts come from independent samples of the law $P_a=\mu_a/Z$. The total count is Poisson with mean at least $2n$, so it is at least $n$ except with probability $e^{-cn}$. An estimator for $n$ samples can therefore be applied to the counts.

{\bf The gap.} By homogeneity $V_k(P_a)=V_k(\mu_a)/Z$. The mean of $Z$ is the same number $\overline Z$ under both priors, since the first moments agree. By~\eqref{eq:priors} the means of $V_k(\mu_a)/\overline Z$ under the two priors differ by at least
\[
 \Delta=c\,s^2J\cdot\frac{b\delta}D\ge c'\,s^2J\cdot\frac b{\sqrt{\lambda L}}=\frac{c'}2\,s^2J\sqrt{\frac b{nL}} .
\]
The fluctuations are smaller. We have $|\phi(u)-\frac b2|\le b\delta$, and $Z-\overline Z$ is $b$ times the sum of the centered variables $u_i$. As $V_k(\mu_a)\le s^2Jb\le s^2$,
\begin{align*}
 \Var\big(V_k(\mu_a)\big)^{1/2}&\le s^2\sqrt J\,b\delta,\\
 \E\Big|\frac{V_k(\mu_a)}Z-\frac{V_k(\mu_a)}{\overline Z}\Big|&\le4s^2\,\E|Z-\overline Z|\le4s^2\sqrt J\,b\delta .
\end{align*}
Both are at most $C\Delta\cdot L/\sqrt J$, which is a small multiple of $\Delta$ for $J\ge C$. So with probability at least $0.9$ under each prior, $V_k(P_a)$ is within $\Delta/8$ of one of two numbers at distance at least $\Delta$. An estimator with worst-case error at most $\Delta/80$ is within $\Delta/8$ of $V_k(P_a)$ with probability at least $0.9$. It would distinguish the two priors with error probabilities of at most $0.2+e^{-cn}$. Here $n\ge\frac2b\log J\ge16J\log J$ is large for $J\ge C$, so this contradicts the bound on the total variation distance.
\end{proof}

\subsection{Two choices of the gadgets}

\begin{proof}[Proof of Part~2 of \cref{thm:large}]
For bounded $k$ the right side is at most $Cn^{-1/2}$, and the bound follows from \cref{lem:bounded-k}. So we may assume that $k$ is large. We use as many gadgets as possible,
\[
 J=\Big\lfloor\frac{k-1}2\Big\rfloor,\qquad b=\frac1{8J},\qquad s=\frac\rho{24} .
\]
A maximal set of points in the ball of radius $1-s$ with mutual distances at least $22s$ has at least
\[
 \Big(\frac{1-s}{22s}\Big)^d\ge\Big(\frac{23}{22\rho}\Big)^d\ge k
\]
elements. Choose $J$ of them as middles of the gadgets. Put $\nu$ on one or two others, so that there are $k-2J$ of them, with the mass $\frac12$ at each. A center has distance less than $10s$ from at most one point of $\nu$. Hence at least $k-2J-|c|$ points of $\nu$ pay at least $\frac12(10s)^2\ge s^2h(b)$, which is~\eqref{eq:rest}. For $n\ge8k\log k$ we have $nb\ge\frac n{4k}\ge2\log J$, and \cref{prop:gadgets} gives
\[
 R_{\rm val}(k,d,n)\ge c\,s^2J\sqrt{\frac1{8Jn\log J}}\ge c'\,k^{-2/d}\sqrt{\frac k{n\log k}} .\qedhere
\]
\end{proof}

On the line a gadget can be much longer than the distance $1/k$ of typical centers. Its mass is then smaller, since a gadget should not deserve a third center.

\begin{proof}[Proof of Part~3 of \cref{thm:large}]
Let $d=1$, and with a large constant $C_1$ let
\[
 \Lambda=\log\Big(2+\frac{k^3}n\Big),\qquad
 J=\bigg\lceil C_1\sqrt{\Big(1+\frac{k^3}n\Big)\Lambda}\,\bigg\rceil,\qquad
 s=\frac1{80J},\qquad s^2b=\frac1{2k^3} .
\]
If $n\ge Ck\log k$ and $k\ge C$ with $C$ large in terms of $C_1$, then $J\le k/80$.

{\bf The instance.} The middles of the gadgets are $z_i=\frac12+\frac i{4J}$ for $1\le i\le J$. Their mutual distances are at least $\frac1{4J}=20s$. The measure $\nu$ has $K=k-2J$ atoms of mass $\frac1{2K}$ at the points $-\frac jK$ for $0\le j<K$. They have distance at least $\frac12\ge20s$ from the middles. We have
\[
 b=\frac{3200J^2}{k^3}\le\frac1{2k}\le\frac1{2K},\qquad Jb\le\frac{3200}{80^3}\le\frac18 .
\]

{\bf Missing centers.} We check~\eqref{eq:rest}. Suppose that $r$ of the atoms of $\nu$ have distance at least $15s$ from $c$. The others are served by $|c|$ centers. A center that serves $l\ge1$ atoms of mass $\frac1{2K}$ with distances at least $\frac1K$ pays at least
\[
 \frac1{2K}\cdot\frac1{K^2}\cdot\frac{l^3-l}{12}\ge\frac{l-1}{4K^3} .
\]
So the left side of~\eqref{eq:rest} is at least
\[
 r\cdot\frac{225\,s^2}{2K}+\big(K-r-|c|\big)\frac1{4K^3}\ge\big(K-|c|\big)\frac{s^2b}2\qquad(|c|\le K),
\]
since $\frac1{2K}\ge b$ and $\frac1{4K^3}\ge\frac1{4k^3}=\frac12s^2b$. If $K-r-|c|<0$, we omit the second term on the left. For $|c|>K$ there is nothing to prove.

{\bf The bound.} From $(1+x)\log(2+x)\le(2+x)^2$ with $x=k^3/n$ we get $J\le2C_1e^{\Lambda}$, and
\[
 \log J\le\Lambda+\log(2C_1),\qquad
 nb=\frac{3200\,nJ^2}{k^3}\ge3200\,C_1^2\Lambda\ge2\log J .
\]
Since $sJ=\frac1{80}$, \cref{prop:gadgets} gives
\[
 R_{\rm val}(k,1,n)\ge c\,sJ\sqrt{\frac{s^2b}{n\log J}}=\frac c{80}\cdot\frac1{\sqrt{2k^3n\log J}}\ge\frac{c'}{k^{3/2}\sqrt{n\Lambda}} .
\]
For $n\ge k^3$ we have $\Lambda\le\log3$, and Part~1 gives the matching upper bound.
\end{proof}

\section{Open questions}\label{sec:open}

In a fixed dimension and for $n\ge Ck\log k$, \cref{thm:large} determines the error $R_{\rm val}(k,d,n)$ of estimating $V_k(P)$ up to a factor of order $\sqrt{\log k}$. On the line the remaining factor is $\sqrt{\log(2+k^3/n)}$.

\begin{openquestion}[The optimal cost for larger samples]\label{q:value}
Let $d\ge1$ be fixed and $n\ge Ck\log k$. What is the order of $R_{\rm val}(k,d,n)$? For $d\ge2$, is it smaller than $k^{-2/d}\sqrt{k/n}$ by a power of $\log k$? For $d=1$ the order is open if $n=o(k^3)$.
\end{openquestion}

Our reduction to separate cubes does not help here. The
number of cells in a cube would have to exceed the degree of the polynomials that can be estimated. The gadgets of \cref{sec:large} do not interact, and an instance with interactions between many centers might give a larger lower bound.

The second question concerns computation. The estimator of \cref{sec:upper} minimizes the empirical cost over all sets of centers that contain a given net. Even without the net, finding the best $k$ centers for a finite set of points
is NP-hard~\cite{adhp09}.

\begin{openquestion}[Computation]\label{q:computation}
What is the smallest excess risk that can be guaranteed in time polynomial in $n$, $k$ and $d$, and how much larger than $R(k,d,n)$ is it?
\end{openquestion}

We also do not know the optimal rates for other costs, such as the $k$-median cost $\dist(x,c)$. The upper bound of \cref{sec:upper} is based on an exchange argument that is not special to the square, but the construction of \cref{sec:instance} uses the exponent $2$ in many places.

\phantomsection
\addcontentsline{toc}{section}{References}
\PaperPrintBibliography

\section*{AI methodology}

We used GPT~6.3 Astra (OpenAI) and Claude Opus~5.6 (Anthropic) for this paper.
We used them to review the literature, develop and check proofs, and prepare the
manuscript. The authors take full responsibility for the contents of this paper.

\PaperEndMatter

\end{document}